\documentclass[11pt]{article}
\PassOptionsToPackage{dvipsnames,svgnames}{xcolor}

\usepackage[utf8]{inputenc}
\usepackage[T1]{fontenc}
\usepackage{lmodern}
\usepackage[margin=1in]{geometry}
\usepackage[authoryear,round]{natbib}
\usepackage{xcolor}
\usepackage{amsmath,amsfonts,amssymb,amsthm,mathtools}
\usepackage{booktabs,array,graphicx,microtype,placeins,longtable}
\usepackage{tikz}
\usetikzlibrary{arrows.meta,positioning,fit,calc}
\usepackage{xurl}
\usepackage{multicol}
\usepackage{etoc}
\usepackage{hyperref}

\pdftrailerid{}
\definecolor{darkblue}{rgb}{0.0,0.0,0.65}
\definecolor{darkgreen}{rgb}{0.0,0.29,0.29}
\definecolor{darkpurple}{rgb}{0.47,0.09,0.29}
\hypersetup{
   colorlinks = true,
   citecolor  = darkblue,
   linkcolor  = darkblue,
   filecolor  = darkblue,
   urlcolor   = darkblue,
   pdftitle={}, pdfauthor={}, pdfsubject={}, pdfkeywords={}, pdfcreator={}
}

\newtheorem{theorem}{Theorem}[section]
\newtheorem{proposition}[theorem]{Proposition}
\newtheorem{lemma}[theorem]{Lemma}

\theoremstyle{remark}
\newtheorem{remark}[theorem]{Remark}

\newcommand{\R}{\mathbb{R}}
\newcommand{\N}{\mathbb{N}}
\newcommand{\model}{\textnormal{\textsc{RicciMP}}}
\newcommand{\WL}{\textnormal{\textsc{WL}}}
\newcommand{\FWL}{\textnormal{\textsc{FWL}}}
\newcommand{\Profile}{\mathfrak{F}}
\newcommand{\multiset}[1]{\left\{\!\left\{#1\right\}\!\right\}}
\newcommand{\slog}{\operatorname{slog}}
\newcommand{\clip}{\operatorname{clip}}
\newcommand{\softplus}{\operatorname{softplus}}

\newcommand{\cyclecount}[1]{{\mathrm{cyc}_{#1}}}
\newcommand{\cyclecutoff}[1]{{R_\star(#1)}}
\newcommand{\sigmoidrev}{{\operatorname{sigmoid}}}
\newcommand{\signrev}{{\zeta}}

\title{The Role of Edge Geometry in Graph Neural Networks
}

\author{%
Thien Le\\
Harvard University\\
SEAS\\
\texttt{thien\_le@seas.harvard.edu}
\and
Melanie Weber\\
Harvard University\\
SEAS\\
\texttt{mweber@g.harvard.edu}
}
\date{}

\begin{document}
\etocdepthtag.toc{main}

\raggedbottom

\maketitle

\begin{abstract}
Graph neural networks can exploit edge geometry both to enrich their input features through encodings and to guide message propagation. The former is a model-agnostic data augmentation step; the latter incorporates this structure into the network architecture. We investigate how these mechanisms compare and complement one another. Drawing on the higher-order structures characterized by augmented Forman curvature, we construct edge curvature profiles combining per-edge cycle counts with endpoint degrees to augment graph inputs. We also introduce a new \model{} layer to enable theoretical and empirical comparisons of the two mechanisms. On a growing family of connected graphs with fixed degree, we show that weighting edges using triangle counts enables a two-hop filter to reduce within-community noise while preserving the community signal. Any scalar polynomial filter of the unit walk that preserves this signal, however, must leave at least one noise component unchanged. We further characterize the layer through edge-labeled refinement and identify how increasing the cycle cutoff changes expressivity. Empirically, on ZINC, where bond and cycle structure are central to molecular property prediction, per-edge cycle counts improve GINE and GatedGCN alongside endpoint degrees and random-walk encodings. Cycles also improve GatedGCN on GraphBench Bridges. On two targets from ECHO, a benchmark designed to stress information propagation over many hops, including across structural bottlenecks, static and adaptive \model{} improve over anti-symmetric deep graph networks (A-DGN) augmented with the same edge curvature profiles at matched maximum propagation reach. On LRGB, a benchmark designed to probe long-range interactions, augmentation effects are mixed, and \model{} trails the strongest tested baselines without curvature profiles. Together, these results characterize the utility of edge geometry, its role in learned propagation, and the settings in which it improves prediction.
\end{abstract}

\section{Introduction}
Graph neural networks (GNNs) \citep{gilmer2017neural,kipf2017gcn,hamilton2017graphsage} learn from graph-structured data in molecular
property prediction and social and biological networks. Many build vertex
representations by repeatedly exchanging and aggregating neighbors' messages. Standard message passing has limits
on the structural patterns it can distinguish
\citep{xu2019powerful,morris2019weisfeiler}, while
over-smoothing \citep{li2018deeper} and over-squashing \citep{alon2021bottleneck} restrict information flow.
These limitations motivate using edge geometry both to enrich input features through structural encodings \citep{rampasek2022gps,bouritsas2023subgraph,fesser2024profiles} and to reroute message propagation via graph rewiring~\citep{topping2022oversquashing,karhadkar2022fosr,fesser2023augmentations}. The former is a model-agnostic data augmentation step; the latter incorporates this structure into the network architecture.
Which of these mechanisms helps depends on the architecture and task: A molecular predictor may need to identify rings containing a bond, which is aided by access to explicit substructure statistics via encodings~\citep{bouritsas2023subgraph,fesser2024profiles}. On the other hand, node classification in social networks may require combining evidence from many vertices while preserving community distinctions. The predictor therefore depends both on the information
supplied and on how the architecture propagates it.

Edge curvature offers a way to characterize edge geometry locally~\citep{weber2017characterizing,sreejith2016forman}. Existing methods supply curvature as a feature~\citep{fesser2024profiles}, use it to weight
messages~\citep{ye2020curvature}, or add and remove edges to change the routes along which
information flows
\citep{topping2022oversquashing,fesser2023augmentations}.
To separate curvature's contribution as structural information from its
role in propagation, we supply the same structural object to mechanisms
whose inputs and propagation choices we can vary independently.

{In this paper, we focus on \emph{Forman-Ricci curvature} \citep{forman2003bochner} to characterize edge geometry. We call $F_{ij}=4-d_i-d_j$ the \emph{base Forman curvature} \citep{forman2003bochner}, where $d_i$ and $d_j$ are the endpoint degrees. Augmented variants incorporate short-cycle contributions \citep{extendedforman2021}, characterizing higher-order structures around each edge. Our \emph{curvature profile} keeps the base term and per-edge cycle counts as separate coordinates. Its maximum cycle length controls which structural information we supply. We use the same curvature profiles to augment the inputs of the edge-aware graph isomorphism network GINE \citep{hu2020strategies} and gated graph convolutions (GatedGCN) \citep{bresson2017residual}.}
We also introduce \model{}, a layer in which the curvature profile guides positive edge weights and a learned combination of repeated propagation steps controls how far messages travel. We can then vary the curvature profile, edge weighting, and propagation range separately.\\

\textbf{Main contributions.} We characterize feature and propagation effects through three linked comparisons.
\begin{itemize}
    \item  \textbf{Make encoding and propagation effects separately testable.} Common edge curvature profiles hold the supplied structural information fixed across architectures. Within \model{}, positive edge weights and polynomial propagation range are parameterized separately, allowing controlled comparisons of input augmentation, edge weighting, and propagation range.

    \item \textbf{Study representation powers of these mechanisms.}
    We show that a triangle-conditioned two-hop filter preserves the community signal and suppresses noise on a connected fixed-degree family whereas every signal-preserving scalar polynomial of the unit walk has noise gain at least one. In our construction, one shared layer parameter setting is enough to realize the filter locally on a scalar channel at every size. Furthermore, edge-labeled refinement characterizes attainable distinctions on finite graph collections, and increasing the cycle cutoff gives a strict hierarchy with explicit higher-order Weisfeiler--Leman (\WL{}) comparison thresholds.

    \item \textbf{Identify predictive benefits and their limits.}
    Cycle encodings improve standard backbones on tasks sensitive to local edge structure, complementing degree and random-walk features. On tasks that stress propagation across many hops and bottlenecks, static and adaptive \model{} improve over A-DGN equipped with curvature profiles at matched reach, while conductance ablations show that relative edge weighting matters beyond the positive incoming coefficient sum. On other long-range benchmarks, augmentation effects are mixed, and \model{} trails the strongest tested baselines without curvature profiles.
\end{itemize}

\subsection{Related Work}
\label{sec:related-main}

\textbf{{Curvature and structural features.}} Previous uses local curvature profiles \citep{fesser2024profiles,pellegrin2025higher} to summarize incident edge curvature
as node features, while CurvGN \citep{ye2020curvature}
uses edge curvature to weight messages, and curvature-based rewiring
changes communication routes \citep{topping2022oversquashing,nguyen2023revisiting,fesser2023augmentations}.
{GSN-e \citep{bouritsas2023subgraph} supplies edge-rooted counts to messages. The GSN study also explores count-informed aggregation. Our cycle coordinates follow this approach. We study their interaction with propagation through controlled comparisons and implementation-specific constructions.}

\textbf{{Message passing beyond immediate neighbors.}} APPNP \citep{klicpera2019predict}, GPR-GNN \citep{chien2021gprgnn}, and
BernNet \citep{he2021bernnet} use fixed or learned propagation polynomials.
GPS \citep{rampasek2022gps} combines local message passing with global attention. We combine supplied curvature profiles,
positive edge weights, and learned combinations of propagation steps.

\textbf{{Distinguishing non-isomorphic graphs.}} In graph learning expressivity literature, the Weisfeiler--Leman perspective characterizes message-passing expressivity
\citep{xu2019powerful,morris2019weisfeiler}.
\citet{barcelo2021local} supply rooted homomorphism counts, whose cycle
hierarchy remains bounded by higher-dimensional \WL. Loopy \WL{} \citep{paolino2024loopy} instead
aggregates colored paths during refinement and establishes incomparability
with fixed-dimensional \WL{} at sufficiently large path cutoffs. For coordinate-wise $d$-\WL{} with $d\ge3$,
we establish incomparability for static simple-cycle counts on edges
followed by message passing.
Graph-transformer analyses likewise isolate supplied structural encodings
\citep{zhang2023biconnectivity,zhu2023structural,stoll2025generalizable}. More details can be found in
Appendix~\ref{sec:related}.

\section{{Warm-up: Curvature Profiles and Propagation}}
\label{sec:warmup}

A curvature profile and a propagation rule can capture different aspects of
geometry. We present two exact finite constructions to demonstrate: (1)
neighboring context can reveal curvature missing from one edge's curvature profile,
and (2) a curvature profile can select a better filtering walk.

\textbf{{From cycles to an edge curvature profile.}} Let $G=(V,E)$ be a finite simple undirected graph, $N(i)$ the neighbors of
vertex $i$, and $d_i=|N(i)|$ its degree.  Let $\cyclecount{r}(ij)$ count simple
cycles of length $r$ containing edge $ij$. A simple cycle visits no vertex
twice before closing.  For maximum cycle order $R\ge2$, define
\begin{equation}
 \Profile_R(ij)=\bigl(F_{ij},\cyclecount{3}(ij),\ldots,\cyclecount{R}(ij)\bigr),
 \qquad F_{ij}=4-d_i-d_j.
 \label{eq:profile}
\end{equation}
The first coordinate is {base Forman} curvature
\citep{forman2003bochner}. {The remaining coordinates retain cycle information that motivates enhanced Forman curvature \citep{weber2018coarse,extendedforman2021,fesser2024augmentations}.}
At $R=2$ the cycle list is empty.  Keeping lengths separate preserves motif
scales, but does not record how the routes overlap.

\textbf{{From a curvature profile to a walk.}} A symmetric positive edge weight, or \emph{conductance}, $c_{ij}=c_{ji}>0$
defines a neighbor average of a scalar signal $x\in\R^V$:
\begin{equation}
 (P_cx)_i=\frac{\sum_{j\in N(i)}c_{ij}x_j}
                 {\sum_{j\in N(i)}c_{ij}}.
 \label{eq:warmup-walk}
\end{equation}
{For the connected graphs below, the row $P_c(i,\cdot)$ is a probability
distribution, and $P_c^q$ describes $q$ walk steps for a positive integer $q$.}  The idleness-zero
Ollivier--Ricci curvature \citep{ollivier2009markov} $\kappa_c(i,j)$ is one minus the minimum
transport cost between $P_c(i,\cdot)$ and $P_c(j,\cdot)$, divided by the
endpoints' distance. Costs use unweighted graph
shortest paths. Idleness zero means the walk always moves to a neighbor.  Positive curvature means that the distributions
are closer than the endpoints.  Conductances change the walk, while the
unweighted shortest-path distance stays fixed. {We write $\kappa_1$
for the curvature of the unit-conductance walk.} Appendix~\ref{app:warmup}
defines the transport problem and gives exact certificates.

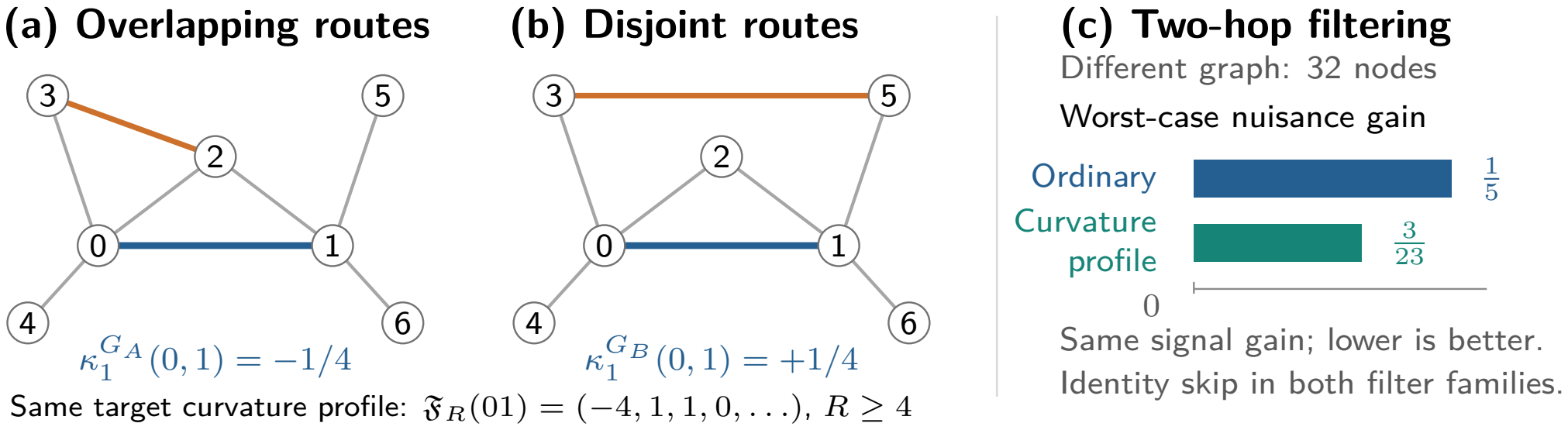
\begin{figure}[!ht]
 \centering
 \resizebox{13.3cm}{!}{%
\begin{tikzpicture}[x=1cm,y=1cm,font=\sffamily\scriptsize,
  vertex/.style={circle,draw=black!55,fill=white,line width=.45pt,
    minimum size=3.5mm,inner sep=0pt,font=\sffamily\scriptsize},
  common/.style={draw=black!35,line width=.8pt},
  target/.style={draw=warmblue,line width=1.65pt},
  changed/.style={draw=warmorange,line width=1.35pt}]
\definecolor{warmblue}{HTML}{255F91}
\definecolor{warmteal}{HTML}{168578}
\definecolor{warmorange}{HTML}{CC702C}
\path[use as bounding box] (0,0) rectangle (13.3,3.6);
\node[anchor=west,font=\sffamily\bfseries\small] at (.10,3.35) {(a) Overlapping routes};
\node[anchor=west,font=\sffamily\bfseries\small] at (4.42,3.35) {(b) Disjoint routes};
\node[anchor=west,font=\sffamily\bfseries\small] at (9.12,3.35) {(c) Two-hop filtering};
\draw[black!15,line width=.5pt] (8.72,.20) -- (8.72,3.45);
\foreach \tag/\offset in {a/0,b/4.32}{
  \begin{scope}[xshift=\offset cm]
    \coordinate (\tag0) at (1.05,1.49);
    \coordinate (\tag1) at (3.05,1.49);
    \coordinate (\tag2) at (2.05,2.25);
    \coordinate (\tag3) at (.62,2.77);
    \coordinate (\tag4) at (.45,.83);
    \coordinate (\tag5) at (3.48,2.77);
    \coordinate (\tag6) at (3.65,.83);
    \foreach \u/\v in {0/2,0/3,0/4,1/2,1/5,1/6}
      \draw[common] (\tag\u) -- (\tag\v);
    \draw[target] (\tag0) -- (\tag1);
  \end{scope}
}
\draw[changed] (a2) -- (a3);
\draw[changed] (b3) -- (b5);
\foreach \tag in {a,b}{
  \foreach \v in {0,...,6} \node[vertex] at (\tag\v) {\v};
}
\node[text=warmblue,font=\fontsize{8}{9}\selectfont] at (2.05,.53) {$\kappa_1^{G_A}(0,1)=-1/4$};
\node[text=warmblue,font=\fontsize{8}{9}\selectfont] at (6.37,.53) {$\kappa_1^{G_B}(0,1)=+1/4$};
\node[anchor=base,font=\sffamily\fontsize{7.3}{8}\selectfont] at (4.15,.035)
  {Same target curvature profile: $\Profile_R(01)=(-4,1,1,0,\ldots)$, $R\ge4$};
\node[anchor=west,text=black!65] at (9.12,2.99) {Different graph: 32 nodes};
\node[anchor=west] at (9.12,2.57) {Worst-case nuisance gain};
\node[anchor=east,text=warmblue] at (10.22,2.06) {Ordinary};
\node[anchor=east,text=warmteal,align=right] at (10.22,1.51) {Curvature\\profile};
\fill[warmblue] (10.40,1.90) rectangle (12.60,2.22);
\fill[warmteal] (10.40,1.35) rectangle ({10.40+33/23},1.67);
\node[anchor=west,text=warmblue] at (12.70,2.06) {$\tfrac15$};
\node[anchor=west,text=warmteal] at ({10.50+33/23},1.51) {$\tfrac3{23}$};
\draw[black!45,line width=.45pt] (10.40,1.12) -- (12.90,1.12);
\draw[black!45,line width=.45pt] (10.40,1.08) -- (10.40,1.18);
\node[anchor=east,text=black!65] at (10.25,.98) {$0$};
\node[anchor=west,text=black!65] at (9.12,.67) {Same signal gain; lower is better.};
\node[anchor=west,text=black!65] at (9.12,.30) {Identity skip in both filter families.};
\end{tikzpicture}%
}
 \caption{Two complementary roles of curvature profiles and propagation.
 (a,b) The blue edges $01$ have identical curvature profiles at every cycle order,
 but different unit-walk Ollivier curvatures because their routes overlap
 differently.  (c) On a separate 32-node graph, curvature profile-conditioned
 propagation lowers the optimal nuisance gain at the same two-hop budget.
More general families are also demonstrated.}
 \label{fig:warmup}
\end{figure}

\begin{proposition}[Context missing from an edge curvature profile]
\label{prop:profile-context}
For the graphs $G_A,G_B$ in Figure~\ref{fig:warmup}, the target curvature profiles
agree for every $R\ge4$: $\Profile_R(01)=(-4,1,1,0,\ldots)$.
With unit conductances, $\kappa_1^{G_A}(0,1)=-1/4$ and
$\kappa_1^{G_B}(0,1)=1/4$.
\end{proposition}
As an immediate result, no function of the isolated curvature profile recovers curvature on both graphs,
but their neighboring curvature profiles differ. A shared layer can therefore expose
the missing context through curvature profile-labeled message passing
(Appendix~\ref{app:warmup-context}).

\textbf{{Curvature profiles can also improve propagation.}} {To see how a curvature profile can improve a walk, take two $4\times4$ rook's graphs and match
corresponding vertices across the two copies. A rook's graph connects distinct
grid cells sharing a row or column.}  Each internal
edge lies in two triangles and each matching edge between the copies in none. All vertices
have degree seven. By construction, a triangle-based conductance doubles the internal
weights while leaving the matching weights at one.  Let $P_1$ and $P_2$
be the unit and reweighted walks, respectively, and $I$ the identity.
We want to retain the difference between community (each copy is a community) means while suppressing
fluctuations within each community. {We measure nuisance gain by the
largest ratio of output to input Euclidean norm over fluctuations that sum
to zero within each community. To compare reweighting at a fixed two-hop
budget, consider the following families of signed linear filters:}
\[
 \mathcal T_{\rm ord}=\operatorname{span}\{I,P_1,P_1^2\},\qquad
 \mathcal T_{\rm prof}=\operatorname{span}\{I,P_1,P_2P_1\}.
\]
\begin{proposition}[Curvature profile-assisted filtering; informal]
\label{prop:profile-filter}
On this 32-node graph, among filters in these families that preserve
the centered community signal, curvature profile reweighting reduces the smallest
worst-case within-community nuisance gain from $1/5$ to $3/23$.
Internal-edge curvature increases from $2/7$ to $4/13$, whereas matching-edge
curvature stays zero.
\end{proposition}
Appendix~\ref{app:warmup-filter-setup} gives the minimax formulation, and Appendix~\ref{app:warmup-jacobian} realizes the minimizing filters in the full residual layer's local Jacobian. The comparison identifies an advantage from changing the second walk while holding the two-hop reach, coefficient count and signal gain fixed. Motif-based clustering \citep{benson2016higher} and diffusion curvature \citep{gosztolai2021unfolding} already link local structure to propagation.

\textbf{The separation also holds at fixed degree and growing diameter.} On a connected degree-eleven family, every signal-preserving scalar polynomial of the unit walk has noise gain at least one. A fixed triangle-conditioned two-hop filter preserves the signal and has noise gain below $3/4$. The worst-case noise gain remains at least one for signal-preserving scalar filters whose first neighbor average uses triangle-based weights: $1/3$ within communities and $1$ on crossing edges. Subsequent steps still use the unit-conductance walk. In particular, there is a shared layer parameter setting that realizes this filter in its local Jacobian on a scalar channel at every size (Appendix~\ref{app:filter-fixed-degree}).

\section{\model}
\label{sec:model}

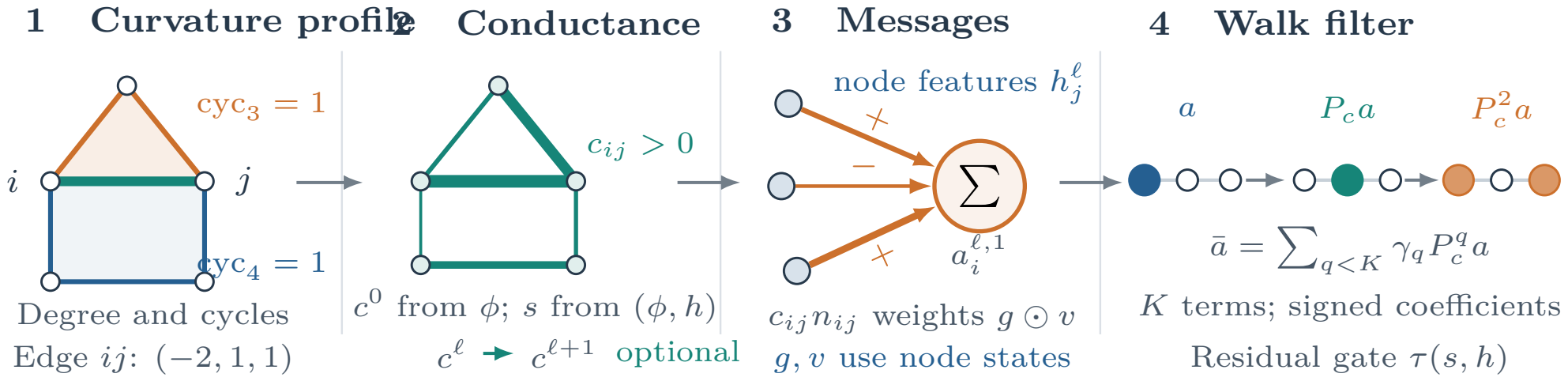
\begin{figure}[!ht]
    \centering
    \begingroup
\definecolor{rcblue}{HTML}{255F91}
\definecolor{rcteal}{HTML}{168578}
\definecolor{rcorange}{HTML}{CC702C}
\definecolor{rcink}{HTML}{26384A}
\definecolor{rcgray}{HTML}{C7D0D8}
\resizebox{13.3cm}{!}{%
\begin{tikzpicture}[
 x=1cm,y=1cm,
 font=\fontsize{8}{9.4}\selectfont,
 vertex/.style={circle,draw=rcink,fill=white,inner sep=0pt,minimum size=4.3pt,line width=.55pt},
 edge/.style={draw=rcgray,line width=.8pt},
 forward/.style={-{Latex[length=1.65mm,width=1.25mm]},draw=rcink!65,line width=.75pt},
 message/.style={-{Latex[length=1.9mm,width=1.35mm]},draw=rcorange,line width=1.25pt},
 heading/.style={font=\fontsize{8.4}{10}\selectfont\bfseries,text=rcink,anchor=west},
 note/.style={font=\fontsize{7.3}{8.5}\selectfont,text=rcink!85,align=center}
]
\path[use as bounding box] (0,0) rectangle (13.3,3.2);

\node[heading] at (.08,3.01) {1\quad Curvature profile};
\node[heading] at (3.15,3.01) {2\quad Conductance};
\node[heading] at (6.33,3.01) {3\quad Messages};
\node[heading] at (9.49,3.01) {4\quad Walk filter};
\draw[rcgray!65,line width=.45pt] (2.87,.40)--(2.87,2.77);
\draw[rcgray!65,line width=.45pt] (6.04,.40)--(6.04,2.77);
\draw[rcgray!65,line width=.45pt] (9.22,.40)--(9.22,2.77);

\coordinate (a) at (.43,1.68);
\coordinate (b) at (1.72,1.68);
\coordinate (t) at (1.07,2.48);
\coordinate (c) at (1.72,.84);
\coordinate (d) at (.43,.84);
\fill[rcblue!7] (a)--(b)--(c)--(d)--cycle;
\fill[rcorange!12] (a)--(t)--(b)--cycle;
\draw[rcblue,line width=1.15pt] (a)--(d)--(c)--(b);
\draw[rcorange,line width=1.25pt] (a)--(t)--(b);
\draw[rcteal,line width=2.3pt] (a)--(b);
\foreach \v in {a,b,t,c,d} {\node[vertex] at (\v) {};}
\node[anchor=east,text=rcink] at (.30,1.68) {$i$};
\node[anchor=west,text=rcink] at (1.85,1.68) {$j$};
\node[note,text=rcorange] at (2.20,2.31) {$\cyclecount{3}=1$};
\node[note,text=rcblue] at (2.20,.97) {$\cyclecount{4}=1$};
\node[note] at (1.29,.55) {Degree and cycles};
\node[note] at (1.29,.19) {Edge $ij$: $(-2,1,1)$};
\draw[forward] (2.49,1.67)--(3.05,1.67);

\begin{scope}[shift={(3.18,0)}]
\coordinate (wa) at (.35,1.68); \coordinate (wb) at (1.65,1.68);
\coordinate (wt) at (1.00,2.48); \coordinate (wc) at (1.65,.98);
\coordinate (wd) at (.35,.98);
\draw[rcteal,line width=1.1pt] (wa)--(wt);
\draw[rcteal,line width=2.5pt] (wt)--(wb);
\draw[rcteal,line width=3.0pt] (wa)--(wb);
\draw[rcteal,line width=.7pt] (wa)--(wd);
\draw[rcteal,line width=1.8pt] (wd)--(wc);
\draw[rcteal,line width=1.0pt] (wc)--(wb);
\foreach \v in {wa,wb,wt,wc,wd} {\node[vertex,fill=rcteal!13] at (\v) {};}
\node[note,text=rcteal] at (2.19,1.97) {$c_{ij}>0$};
\node[note] at (1.31,.63) {$c^0$ from $\phi$; $s$ from $(\phi,h)$};
\node[note] (cprev) at (.61,.24) {$c^\ell$};
\node[note] (cnext) at (1.55,.24) {$c^{\ell+1}$};
\draw[forward,dashed,draw=rcteal] (cprev.east)--(cnext.west);
\node[note,anchor=west,text=rcteal] at (1.85,.24) {optional};
\end{scope}
\draw[forward] (5.68,1.67)--(6.21,1.67);

\node[vertex,minimum size=6.2pt,fill=rcblue!18] (m1) at (6.61,2.33) {};
\node[vertex,minimum size=6.2pt,fill=rcblue!18] (m2) at (6.55,1.64) {};
\node[vertex,minimum size=6.2pt,fill=rcblue!18] (m3) at (6.68,.93) {};
\node[circle,draw=rcorange,line width=1pt,fill=rcorange!9,inner sep=2.5pt] (sum) at (8.21,1.64) {$\sum$};
\draw[message] (m1)--node[above,sloped,text=rcorange,inner sep=1.5pt] {$+$} (sum);
\draw[message,line width=.85pt] (m2)--node[above,text=rcorange,inner sep=1.5pt] {$-$} (sum);
\draw[message,line width=1.65pt] (m3)--node[below,sloped,text=rcorange,inner sep=1.5pt] {$+$} (sum);
\node[note,text=rcblue,anchor=west] at (6.85,2.50) {node features $h_j^\ell$};
\node[note] at (8.21,1.07) {$a_i^{\ell,1}$};
\node[note] at (7.73,.53) {$c_{ij}n_{ij}$ weights $g\odot v$};
\node[note,text=rcblue] at (7.73,.19) {$g,v$ use node states};
\draw[forward] (8.88,1.67)--(9.41,1.67);

\foreach \x/\name in {9.59/pzero,10.93/pone,12.22/ptwo} {
  \coordinate (\name a) at (\x,1.69);
  \coordinate (\name b) at (\x+.36,1.69);
  \coordinate (\name c) at (\x+.72,1.69);
  \draw[edge] (\name a)--(\name b)--(\name c);
  \foreach \v in {a,b,c} {\node[vertex,minimum size=5pt] at (\name\v) {};}
}
\node[vertex,minimum size=7.2pt,fill=rcblue,draw=rcblue] at (pzeroa) {};
\node[vertex,minimum size=7.2pt,fill=rcteal,draw=rcteal] at (poneb) {};
\node[vertex,minimum size=7.2pt,fill=rcorange!72,draw=rcorange] at (ptwoa) {};
\node[vertex,minimum size=7.2pt,fill=rcorange!72,draw=rcorange] at (ptwoc) {};
\node[note,text=rcblue] at (9.95,2.28) {$a$};
\node[note,text=rcteal] at (11.29,2.28) {$P_ca$};
\node[note,text=rcorange] at (12.58,2.28) {$P_c^2a$};
\draw[forward] (10.44,1.69)--(10.77,1.69);
\draw[forward] (11.77,1.69)--(12.06,1.69);
\node[note] at (11.31,1.10) {$\bar a=\sum_{q<K}\gamma_qP_c^qa$};
\node[note] at (11.31,.62) {$K$ terms; signed coefficients};
\node[note] at (11.31,.19) {Residual gate $\tau(s,h)$};
\end{tikzpicture}%
}
\endgroup
    \caption{One \model{} layer, illustrated for one conductance channel.
    Cycle curvature profiles initialize positive conductances (edge width), and optional
    updates use a learned edge score.  Node features supply signed messages,
    weighted by conductance and curvature profile-based redundancy.  Repeated
    conductance-walk steps form a signed polynomial filter before the gated
    residual update.  The rightmost paths illustrate impulse propagation.}
    \label{fig:layer}
\end{figure}

The warm-up motivates using the curvature profile both as a feature and to
choose the weights of a multistep walk. Curvature-profile GINE and
{curvature-profile GatedGCN} augment edge features, while \model{} uses a
positive conductance state and a signed polynomial filter
(Figure~\ref{fig:layer}).  We give its computation here and detail the expanded maps,
all variants, and numerical conventions in Appendix~\ref{app:full-layer}, which also contains motivations for specific design choices of the layer.

\textbf{{Structural input.}} For a network with $L$ layers and hidden width $d$, let $h_i^\ell\in\R^d$
be the state of node $i$ at layer $\ell$.  The input $\phi_{ij}\in\R^{R-1}$
applies the signed logarithm $\slog x=\operatorname{sign}(x)\log(1+|x|)$
to $F_{ij}$ and $\log(1+x)$ to each cycle count in Eq.~\eqref{eq:profile}.
We cache exact counts up to $R=6$, with node runs allowed to lower the order
at a counting cutoff (Appendix~\ref{app:preprocessing-audit}) and graph
collections enforcing a fixed exact order. Our graph-separation results use the same cycle cutoff $R$ and the same injective curvature profile encoding for every graph. Graph-specific standardization or different counting cutoffs can break this common encoding, so these results do not automatically extend to comparisons using those preprocessing choices. We can
also append symmetric task edge attributes.
{For instance, ZINC, Peptides, and PascalVOC-SP \citep{dwivedi2023benchmarking,dwivedi2022lrgb} add eight encoded native edge coordinates
to the five structural coordinates at $R=6$. We continue to write $\phi_{ij}$
for this augmented vector (Appendix~\ref{app:native-inputs}).}

\textbf{{Positive weights, signed messages.}} {Each edge carries $Q$ positive conductance channels $c_{ij}^{\ell}\in\R_{>0}^{Q}$.
We take $d$ to be a multiple of $Q$, share conductances between both edge
orientations, and repeat each conductance over its group of $d/Q$ features.}
A shared affine map initializes $\log c^0$ from $\phi$.
A learned symmetric edge score {$s_{ij}^\ell\in\R^Q$} combines $h_i^\ell+h_j^\ell$,
$|h_i^\ell-h_j^\ell|$, and $\phi_{ij}$.  With learned signed step
$\epsilon_\ell\in\R^Q$ and clipping bound $B=4$, the optional update is
\[
 \log c_{ij}^{\ell+1}=\clip\bigl(\log c_{ij}^{\ell}
       +\epsilon_\ell\odot\tanh s_{ij}^\ell,-B,B\bigr).
\]
The symbol $\odot$ denotes componentwise multiplication.
{Let $v_{j\to i}^\ell\in\R^d$ be a message value computed from the sender
state and $g_{j\to i}^\ell\in(-1,1)^d$ a signed gate computed from both
endpoints. A scalar weight $n_{ij}^\ell$ downweights cycle-rich edges, using
learned scalars $\theta_{\ell r}$ and $\softplus(x)=\log(1+e^x)$. The first
aggregate and this weight are}
\[
 a_i^{\ell,1}=\sum_{j\in N(i)}c_{ij}^{\ell+1}\odot n_{ij}^\ell
                     g_{j\to i}^\ell\odot v_{j\to i}^\ell,
 \qquad
 n_{ij}^\ell=\left[1+\frac{\cyclecount{3}(ij)}2+
 \sum_{r=4}^{R}\softplus(\theta_{\ell r})\frac{\cyclecount{r}(ij)}{r-1}\right]^{-1}.
\]
{We set $n_{ij}^\ell=1$ at $R=2$.}
{An ablation additionally supplies $\phi$ directly to the message value
and gate, rather than using it only for edge weights and the residual step.}

\textbf{{Propagation order.}} {Choose a positive integer $K$ as the propagation order and use the walk
$P_c$ of Eq.~\eqref{eq:warmup-walk} in each conductance channel.}  Learned signed coefficients
$\gamma_{\ell q}\in\R$ combine $K$ propagation terms, and a nodewise sigmoid
gate $\tau_i^\ell\in(0,1)^d$ scales the residual update \citep{he2016residual}. {Writing $[u;v]$
for vector concatenation, we obtain}
\begin{equation}
 \bar a_i^\ell=\sum_{q=0}^{K-1}\gamma_{\ell q}
          (P_{c^{\ell+1}}^q a^{\ell,1})_i,
 \qquad
 h_i^{\ell+1}=h_i^\ell+\tau_i^\ell\odot
 \operatorname{Drop}\bigl(\operatorname{MLP}_\ell(
       \operatorname{LN}[h_i^\ell;\bar a_i^\ell])\bigr).
 \label{eq:layer-summary}
\end{equation}
LayerNorm (LN) \citep{ba2016layer}, dropout (Drop)
\citep{srivastava2014dropout}, and the multilayer perceptron (MLP) act nodewise. $\tau$ uses $h_i$ and incident mean, minimum, and maximum edge scores.
The first aggregate crosses one edge, so $K$ terms reach at most $K$ hops.
At $K=1$ the implementation fixes $\gamma_{\ell0}=1$, which larger $K$ recovers
by setting the remaining coefficients to zero.
Isolates have zero walk rows and zero incident summaries. {Appendix~\ref{app:full-layer}
specifies the numerical degree floor and when the resulting walk rows
remain probability distributions.}
{For $R=3,K=2$, the derivative of this residual layer at a specified input
realizes the warm-up filters under constructed weights
(Appendix~\ref{app:warmup-jacobian}).}

\textbf{Symmetry and propagation range.} With symmetric edge labels and deterministic evaluation, relabeling vertices relabels the outputs while conductances remain positive and symmetric. After cycle preprocessing, information travels at most $K$ labeled hops per layer and $LK$ hops across $L$ layers. For degree-normalized variants, the input labels include vertex degrees. Proposition~\ref{prop:architecture} in Appendix~\ref{app:wl-proof} gives the precise conditions and walk properties.

\textbf{{Cost and interventions.}} {With supplied edge inputs of dimension $p$, a layer whose message values
and gates depend only on node states costs}
$O(|V|d^2+|E|(dQ+pQ+Kd))$ time and carries
$O(|V|d+|E|(Q+p))$ state, excluding activations and preprocessing. We use $Q=16$
in the implementation. Section~\ref{sec:experiments} tests structural input,
conductance, and propagation order separately. Removing the complete
structural input also switches to sum aggregation (Appendix~\ref{app:full-layer}).
The learned score need not equal an exact curvature, the conductance
update does not discretize Ricci flow, and $n_{ij}^\ell$ heuristically
downweights cycle-rich edges. The geometric terminology motivates these
choices, while our theory concerns the supplied curvature profile and propagation range.

\section{What the Architecture Can Distinguish}
\label{sec:theory}

To distinguish the roles of cycle order $R$ and propagation order $K$, we
first fix the supplied edge labels and then enrich them with longer cycles.
Comparison with edge-labeled neighborhood refinement shows which choices
change the graph distinctions available to the model family. This focus on
supplied encodings also guides graph-transformer analyses
\citep{stoll2025generalizable}.

\textbf{{Expressivity with fixed structural input.}} Color refinement, or 1-\WL{} \citep{weisfeiler1968reduction}, repeatedly describes each vertex through its
current label and the multiset of its neighbors' labels. Reading the edge
labels as well gives the comparison appropriate to \model{}.
{We compare graphs through their histograms of stable colors.}

{
\begin{theorem}[\model{} and labeled 1-\WL; informal]
\label{thm:riccimp-wl}
At deterministic evaluation, \model{} cannot distinguish graphs that
1-\WL{} with the supplied edge labels leaves indistinguishable.
On any fixed finite graph collection, a sufficiently wide and deep
subfamily with a shared injective edge encoding, sum aggregation, and an
injective graph readout can attain all stable labeled-\WL{} distinctions.

\end{theorem}
}

Appendix~\ref{app:wl-proof} states the precise assumptions and gives the
proof. {The upper bound is shared by edge-labeled MPNNs. The architecture-specific construction shows how \model{} preserves the supplied structural distinctions through LayerNorm, residual connections and GELU \citep{hendrycks2016gelu}. Under the theorem's assumptions, the layer therefore attains labeled refinement on each fixed finite collection.} Although larger $K$ gathers more labeled hops at fixed depth, new
stable distinctions within this family require richer labels because
propagation cannot split a stable labeled-\WL{} class.

\textbf{{Longer cycles supply new distinctions.}} Consider two disjoint triangles and one six-cycle, with constant node labels.
Ordinary 1-\WL{} gives both graphs the same signature at any depth because
every vertex has degree two, but their edge triangle counts differ. We
extend this construction to every cycle order.
Write $\WL_{\Profile_R}$ for stable curvature profile-labeled 1-\WL,
$\equiv$ for equal separation power, and $\prec$ for strictly weaker power.
Let $C_m$ denote an $m$-cycle graph and $2C_m$ two disjoint copies,
distinct from the edge count $\cyclecount{r}(ij)$.

\begin{theorem}[Strict curvature profile hierarchy]
\label{thm:hierarchy}
On finite unlabeled simple graphs with exact counts, let
$\Profile_R(ij)=(4-d_i-d_j,\cyclecount{3}(ij),\ldots,\cyclecount{R}(ij))$.  Then
\[
 \WL_{\Profile_2}\equiv 1\text{-}\WL,
 \qquad
 \WL_{\Profile_R}\prec\WL_{\Profile_{R+1}}
 \quad\text{for every }R\ge2 .
\]
We may take $2C_{R+1}$ versus $C_{2(R+1)}$ as the strict witness.
\end{theorem}

Appendix~\ref{app:hierarchy-proof} proves the hierarchy, and
Figure~\ref{fig:profile-separation} illustrates its first strict separation.

\textbf{Cycle counts and higher-dimensional refinement.} The cycle hierarchy and higher-dimensional \WL{} are incomparable above explicit sufficient cycle cutoffs (Appendix~\ref{app:hierarchy-proof}). The forward direction adapts the cycle-count and Euler-tour arguments of \citet{neuen2024homomorphism} and Loopy \WL{} \citep{paolino2024loopy} to static edge labels. The reverse direction uses component structure that labeled message passing can miss. The first sufficient forward cutoff is $R=8$, so this guarantee does not apply at the implemented $R=6$. The strict hierarchy does apply at those implemented orders. The layer-specific contribution is attainment under the assumptions of Theorem~\ref{thm:riccimp-wl}.

{\textbf{More propagation cannot always compensate for a fixed curvature profile cutoff.} Increasing depth or walk order extends how far the supplied information travels, but does not necessarily fix the representation limitation proven above. For example, two non-isomorphic connected cubic graphs with 48 vertices and girth seven have identical $R=6$ curvature profiles. With constant node inputs and identical native edge labels, every vertex receives three identically labeled messages at every refinement round. Their labeled-1-\WL{} histograms therefore remain identical, so \model{} cannot distinguish them at any depth or propagation order. This example separates the roles of structural encoding and propagation: greater reach alone cannot guarantee the distinguishing power of richer inputs. Appendix~\ref{app:revision-limits} gives the construction.\par}

\textbf{{Scope of the theory.}} These results characterize the layer's representational capacity for supplied structural inputs. Cycle counting precedes message passing, and a $K$-hop layer combines walk steps within one node-state update. The theory predicts the existence of suitable parameters on a fixed finite graph collection. To test these in practice,  we directly vary structural input
and propagation separately and compare learned conductances with unit and
learned-static controls. Also guided by the warm-up's filtering construction in Section~\ref{sec:warmup}, we also design denoising and topology-transfer experiments to test when these propagation choices improve prediction and how well their benefits transfer.

\section{Experiments}
\label{sec:experiments}

To test when the structural information identified by the theory helps
{prediction, we first supply curvature profiles to established networks, then
compare propagation choices within the new layer.}

\textbf{{Comparison protocol.}} {The original ZINC and Long Range Graph Benchmark (LRGB) \citep{dwivedi2022lrgb} comparisons in Tables~\ref{tab:h200-main-zinc} and~\ref{tab:h200-main-lrgb} use their
standard splits} \citep{dwivedi2023benchmarking,dwivedi2022lrgb}. {Each of these comparisons gives models the same validation-search
budget and a 500,000-parameter cap.} GPS and GatedGCN use adapted reference architectures
and training recipes \citep{rampasek2022gps,tonshoff2024gap}.
{The corresponding tables report test means and sample standard deviations
over ten seeds (five for Peptides-struct \citep{dwivedi2022lrgb}).} Appendix~\ref{app:h200-protocol} gives selected
settings, actual sizes, and paired intervals (Table~\ref{tab:h200-contrasts}).
Node, TU \citep{morris2020tudataset}, community, and cycle-order studies use separate protocols
(Appendix~\ref{app:experiments}).

\FloatBarrier
\subsection{Curvature profiles help in specific regimes}

\begin{table}[!ht]
\centering
\caption{\textbf{Validation-selected ZINC prediction results.} ZINC test mean absolute error (MAE; lower is better), mean $\pm$ sample SD over ten seeds.
All arms have a common 500k cap and equal validation-search budget.
Curvature-profile augmentations and \model{} appear below the rule.
Bold and underline mark the best and second-best means; neither indicates significance.}
\label{tab:h200-main-zinc}
\small
\setlength{\tabcolsep}{7pt}
\begin{tabular}{@{}lrr@{}}
\toprule
Model & Parameters & MAE $\downarrow$ \\
\midrule
GINE & 486,619 & $0.15671{\pm}0.01308$ \\
GINE + cycle counts & 487,211 & $0.10183{\pm}0.00464$ \\
General edge MPNN & 467,477 & $0.13108{\pm}0.00742$ \\
GSN-e + cycle counts & 470,069 & $\underline{0.08899}{\pm}0.00365$ \\
\midrule
GINE + curvature profile & 487,359 & $0.09035{\pm}0.00340$ \\
GSN-e + curvature profile & 470,717 & $\mathbf{0.08833}{\pm}0.00429$ \\
\model{} & 459,365 & $0.09490{\pm}0.00544$ \\
\bottomrule
\end{tabular}
\end{table}

\FloatBarrier

\textbf{{When is additional structure useful?}} ZINC provides a natural test of cycle information because its molecular
score combines lipophilicity, synthetic accessibility, and a penalty for large rings. We compare GINE, a Graph Isomorphism Network
with edge features \citep{xu2019powerful,hu2020strategies}, with cycle-only
and full curvature-profile inputs.
GSN-e, the edge-count version of Graph Substructure Networks, provides a
second message architecture consuming the same edge-rooted cycle counts
\citep{bouritsas2023subgraph}, allowing us to test whether useful structural
input requires our particular propagation rule. The full curvature profile reduces mean absolute error (MAE) by $42.3\%$
relative to plain GINE and by $11.3\%$ relative to cycle-only GINE, improving
all ten paired seeds in both comparisons (Table~\ref{tab:h200-main-zinc}).
GSN-e is competitive with curvature-profile GINE, and both have better
means than \model{}. {For GSN-e, the paired interval for adding {base Forman}
curvature {to the cycle coordinates} includes zero.}

The strict hierarchy (Theorem~\ref{thm:hierarchy}) motivates a fixed-recipe
cycle-order sweep. Error drops sharply at six-cycles
(Figure~\ref{fig:resolution-reach}), as previously observed for GSN
\citep[Section~5.5.1]{bouritsas2023subgraph}.

\textbf{Cycles beyond degrees and random-walk encodings.} Fixed-recipe GINE controls retain the curvature profile advantage at both tested learning rates. With endpoint degrees and nodewise random-walk return probabilities at steps 1--20 (RWSE20) supplied, adding cycles improves all ten paired runs (Appendix~\ref{app:revision-feature}). On a second backbone, adding cycles lowers GatedGCN's ZINC MAE from $.10205$ to $.09028$. RicciMP with the same supplied information reaches $.07496$ (Table~\ref{tab:generality-main}). Both improvements occur in all ten paired runs and pass paired-$t$ tests \citep{student1908probable} and exact sign-flip tests \citep{hemerik2018exact}, each with Holm correction \citep{holm1979simple}. On Peptides-func \citep{dwivedi2022lrgb}, neither contrast is resolved, and RicciMP has the lower mean. These controls use common degrees and RWSE under a fixed recipe, with a different implementation and recipe from the original tuned benchmark rows (Appendix~\ref{app:generality-round2}).
{\color{black}
\begin{table}[!ht]\centering\small
\setlength{\tabcolsep}{5pt}
\caption{\textbf{Fixed-recipe molecular feature and architecture comparisons.} Mean $\pm$ sample SD over ten seeds (AP on $[0,1]$). All models receive native attributes and RWSE20. Structural edge inputs are signed-log {base Forman}, the log-transformed absolute endpoint-degree gap, and log-transformed cycle counts of lengths $3$--$6$. The degree control masks the four cycle coordinates. Models use six layers, with $K=1$ and sum aggregation for RicciMP. Appendix~\ref{app:generality-round2} gives train-only standardization, recipes, counts and costs.}\label{tab:generality-main}
\begin{tabular}{lrr}\toprule
Model & ZINC MAE $\downarrow$ & Peptides-func AP $\uparrow$ \\ \midrule
GatedGCN, degrees & $.102046\pm.003261$ & $.641233\pm.008434$ \\
GatedGCN, cycles & $.090282\pm.003066$ & $.642745\pm.008019$ \\
RicciMP, cycles & $.074955\pm.004117$ & $.636476\pm.009443$ \\
\bottomrule\end{tabular}
\end{table}
}

\begin{samepage}
{\textbf{Feature utility beyond molecules.} On the Bridges, minimum spanning tree (MST) and Steiner tree tasks in GraphBench \citep{stoll2025graphbench}, controls fix native inputs, degrees, RWSE20 and training recipes. Adding cycle counts for lengths 3--5 raises GatedGCN's Bridges F1 from $92.86\%$ to $95.67\%$, with 10/10 paired wins (Holm paired-$t$ $p=.01181$). MST means rise from $49.74\%$ to $52.79\%$ for GINE and $70.51\%$ to $72.67\%$ for GatedGCN. More details are in Appendix~\ref{app:graphbench-profile-controls}. Thus useful cycle features extend beyond ZINC with task and backbone dependence.\par}
\end{samepage}

\begin{table}[t]
\centering
\caption{\textbf{Validation-selected LRGB prediction results.} LRGB comparison using adapted authors' architectures and training recipes, reporting mean $\pm$ sample SD over
ten seeds for Pascal and Peptides-func, five for Peptides-struct.
F1 and average precision (AP) are percentages. MAE is mean absolute error.  Each arm selects its own recipe under a common
500k cap. Appendix~\ref{app:h200-protocol} reports actual sizes and selections.
Bold and underline mark the best and second-best means. Proposed augmentations and \model{} are below the rule.}
\label{tab:h200-main-lrgb}
\small
\setlength{\tabcolsep}{4pt}
\begin{tabular}{@{}lrrr@{}}
\toprule
Model & \shortstack[r]{Pascal\\F1 $\uparrow$} & \shortstack[r]{Peptides-func\\AP $\uparrow$} & \shortstack[r]{Peptides-struct\\MAE $\downarrow$} \\
\midrule
GPS & $\underline{44.48}{\pm}1.97$ & $66.11{\pm}0.84$ & $0.25064{\pm}0.00157$ \\
GatedGCN & $38.58{\pm}0.51$ & $\mathbf{68.35}{\pm}0.65$ & $\underline{0.24730}{\pm}0.00204$ \\
\midrule
GPS + curvature profile & $\mathbf{45.02}{\pm}0.83$ & $66.04{\pm}0.55$ & $0.25255{\pm}0.00187$ \\
GatedGCN + curvature profile & $37.72{\pm}0.51$ & $\underline{67.45}{\pm}0.27$ & $\mathbf{0.24638}{\pm}0.00157$ \\
\model{} $K=3$ & $38.33{\pm}0.46$ & $66.07{\pm}0.78$ & $0.25413{\pm}0.00193$ \\
\bottomrule
\end{tabular}
\end{table}

\textbf{{Long-range prediction.}} {We also evaluate curvature-profile augmentation on three benchmarks
designed to probe long-range prediction.} PascalVOC-SP labels image regions represented as graph nodes,
Peptides-func predicts peptide functions, and Peptides-struct predicts
properties of their three-dimensional shape. The GPS baseline combines message passing
and global attention, while GatedGCN learns edge gates for aggregation.
{Among the tested models, curvature-profile GPS has the best Pascal mean,
curvature-profile GatedGCN has the best Peptides-struct mean, and plain
GatedGCN has the best Peptides-func mean.} The \model{} layer trails the strongest baseline without
curvature profiles on all three tasks
(Table~\ref{tab:h200-main-lrgb}). {After separate validation selection, curvature-profile GPS exceeds plain
GPS's Pascal F1 by $0.54$ percentage points, and curvature-profile GatedGCN
lowers Peptides-struct MAE by $0.00092$ relative to its plain counterpart.
Both paired intervals include zero, while the remaining augmentations have
worse means.} Thus the molecular result does not extend consistently to these
strong long-range predictors.

{\textbf{Other tasks.} Curvature-profile GINE improves the mean on all four TU datasets. The full table and node/community protocols are in Appendices~\ref{app:exp-node}--\ref{app:exp-community}. \par}

\subsection{What the layer contributes}
\label{sec:resolution-reach}

\textbf{{Can longer walks substitute for more layers?}} After curvature profiles are computed, one layer reaches at most $K$ labeled graph hops and $L$ layers reach at most $LK$. This simple fact motivates varying
propagation order $K$, the maximum graph steps per layer, at fixed structural
input. At fixed width and settings, Pascal F1 rises from $31.67$ to $37.74$
to $40.26$ for $K=1,3,8$. Peptides-func average precision (AP) rises from
$63.57$ at $K=1$ to $66.63$ at $K=3$, whereas Peptides-struct changes little
(Table~\ref{tab:h200-order}; Figure~\ref{fig:h200-layer-evidence}a).
To separate longer walks from nonlinear depth, we compare $K=3$ with three
times as many $K=1$ layers at equal maximum reach. Pascal F1 is similar
($37.74$ versus $37.60$), but runtime is $25.7$ versus $55.4$ minutes and
model size is 484k versus 1.42M parameters. Under a common 500k cap, $K=3$
has better means on all three datasets, although actual sizes differ
(Appendix~\ref{app:h200-depth}). {Under these training settings, increasing propagation order offers a cheaper
alternative to adding nonlinear layers within \model{}.}

\textbf{{Comparison with simpler propagation.}} We add unweighted polynomial propagation to curvature-profile GINE, which
also benefits from higher order. At $K=3$ under the common cap, \model{}
leads this control on Pascal by $0.90$ F1 points, with paired interval
$[0.39,1.50]$, winning eight of ten seeds. It loses on both Peptides tasks
and costs more (Tables~\ref{tab:h200-depth} and~\ref{tab:h200-polynomial}).

\begin{figure}[t]
\centering
\includegraphics[width=\linewidth]{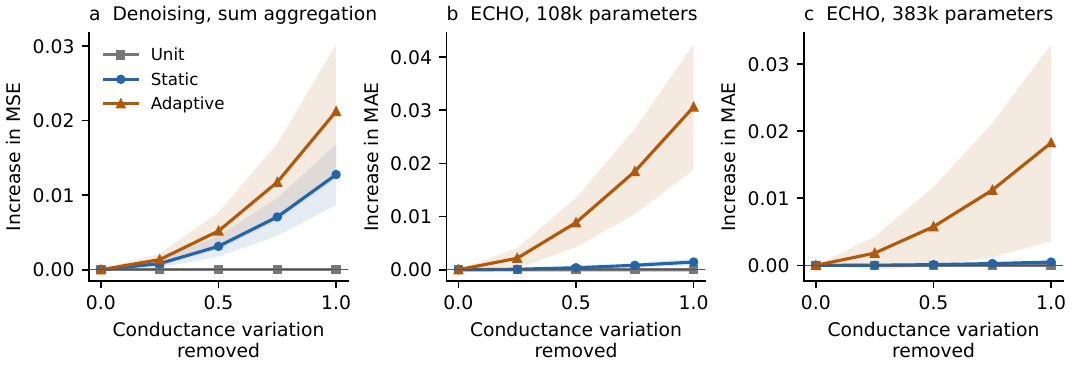}
\caption{Trained models use relative edge conductances. We remove conductance variation from the first aggregate while preserving its positive incoming coefficient mass. Curves and shading show mean paired error increases and sample SD across ten seeds. Gates and the higher-hop walk retain their native values. Denoising uses sum aggregation at $\sigma=1$ on new 32-node graphs. ECHO uses the full shortest-path test split. Appendix~\ref{app:trained-sensitivity} gives the intervention and transfer tests.}
\label{fig:trained-sensitivity}
\end{figure}

\textbf{Denoising and transfer.} On the rook graph, triangles identify within-community edges. The filtering distinction in Proposition~\ref{prop:profile-filter} motivates training models to recover a community-constant signal from noise. At $\sigma=1$, adaptive conductance lowers \model{}'s MSE from $1.934\times10^{-2}$ with unit conductance to $5.83\times10^{-5}$. Static conductance reaches $6.59\times10^{-5}$. Curvature-profile GINE also fits well, and curvature-profile GatedGCN has still lower error. However, four degree-preserving edge swaps per community reverse the learned-conductance advantage over unit weights. The original comparison and planted-community results are retained in Appendices~\ref{app:h200-warmup} and~\ref{app:exp-community}.

{\textbf{Adaptive denoising gains persist across topology and normalization controls.} On independent topology pools with training seeds 11--20, adaptive conductances reduce MSE from $.010806$ to $.009653$, a $10.67\%$ improvement over static conductances with 10/10 paired wins (Holm $p=3.40\!\times\!10^{-7}$). A separate study with fresh seeds 21--30 removes the first-aggregate redundancy factor and retains a $6.94\%$ improvement ($p=.000426$, Table~\ref{tab:revision-conductance}). Thus the adaptive gain persists under both normalization choices. The scale controls show that gains survive fixing the first aggregate's coefficient mass, while node-scale-only adaptation also helps. Without supplied curvature profiles, the adaptive-versus-unit gain falls to $0.27\%$. {Base Forman} is constant in this family, so cycles supply the varying structural information. These results support adaptation informed by curvature profiles on unseen graphs within the tested family. Residual step gates remain trainable in every arm, and Appendix~\ref{app:revision-denoise} specifies the separate training constraints.\par}{\begin{table}[!htbp]
\centering
\caption{\textbf{Normalizer and curvature profile controls on independent denoising graphs.} Denoising test MSE $\times10^3$ ($\downarrow$), mean $\pm$ sample SD over ten paired seeds with independent train/validation/test topology pools. ``Sum'' sets the first-aggregate redundancy factor to one; higher walk terms remain. All rows use paired training seeds 21--30. Dash: not run.}
\label{tab:revision-conductance}
\small
\begin{tabular}{@{}lrrr@{}}
\toprule
Normalizer / curvature profiles & Unit & Static & Adaptive \\
\midrule
Original / full & $19.20\pm0.85$ & $10.81\pm0.76$ & $9.81\pm0.66$ \\
Sum / full & $13.88\pm0.69$ & $10.60\pm0.76$ & $9.86\pm0.97$ \\
Sum / removed & $16.31\pm0.86$ & --- & $16.26\pm0.86$ \\
\bottomrule
\end{tabular}
\end{table}
}

\textbf{Propagation sensitivity after training.} The full input--output Jacobian exhibits local signal--noise selectivity on new 32-node graphs (Appendix~\ref{app:trained-jacobian}). Mean worst-case gains for within-community zero-mean noise are $.407/.307/.286$ for unit/static/adaptive conductances under the original normalizer, with signal gains near one. Adaptive conductance has lower noise gain than static conductance in all ten seeds under both normalizers. To isolate relative edge allocation, we then flatten first-aggregate conductance while preserving its positive incoming coefficient mass and fixing the reference gates and higher-hop walk (Figure~\ref{fig:trained-sensitivity}). Adaptive sum-aggregation MSE rises from $.009631$ to $.030875$, worsening all ten seeds. ECHO MAE increases by $.030628/.018278$ at the two budgets, also in all ten seeds. These analyses identify filtering and useful edge allocation in fitted models. Larger-graph and higher-noise tests locate their transfer boundary (Appendix~\ref{app:trained-sensitivity}).

\textbf{{Runtime.}} ZINC curvature-profile GINE takes $6.43$ minutes per run versus
$6.31$ for GINE and $15.15$ for \model{}, corresponding to about $2\%$ overhead for the
{input augmentation and a full-layer runtime $2.35\times$ that of
curvature-profile GINE.} These times include
startup and evaluation with cached features. Fresh counting is separate
(Appendix~\ref{app:h200-runtime}).

\subsection{{Controlled long-range comparison}}
\label{sec:revision-echo}
\textbf{Two targets and published-model references.} On ECHO shortest paths and eccentricity \citep{miglior2026echo}, static and adaptive RicciMP improve over A-DGN supplied with full curvature profiles \citep{gravina2023adgn} in all ten seed pairs (Table~\ref{tab:echo-round2-results}). This architecture comparison fixes curvature profiles, approximately 108k parameters and maximum 64-hop reach. Nonlinear depth, parameter sharing and computation differ. Adaptation lowers shortest-path MAE from $.023007$ to $.020250$ (Holm paired-$t$/exact-sign-flip $p=.03716/.04297$). Eccentricity favors static weights in mean, with an inconclusive contrast. Four fits in each RicciMP shortest-path cell reach the 1,000-epoch cap. The paired A-DGN ablation with zeroed curvature profiles leaves the curvature profile increments unresolved on both targets.

The descriptive GRIT \citep{ma2023grit} row uses released sparse benchmark code \citep{miglior2026echo}, native inputs and no relative random-walk encodings. Appendix~\ref{app:echo-round2-complete} gives the protocol and both contrast families. The earlier two-budget comparison retains its architecture advantage over polynomial GINE with a 3,000-epoch allowance, while adaptation was unresolved and the larger budget favored static weights (Appendix~\ref{app:revision-echo}). These cohorts remain separate.
{\color{black}
\begin{table}[!ht]\centering\small
\setlength{\tabcolsep}{4pt}
\caption{\textbf{Two-target ECHO predictions with A-DGN and GRIT references.} ECHO-Synth \citep{miglior2026echo} test MAE in original distance units, mean $\pm$ sample SD across ten training seeds on shared graph splits. A dash denotes an unevaluated task. The first two rows are descriptive references. A-DGN and RicciMP receive the same full curvature profiles and have 64-hop reach. A-DGN with zeroed curvature profiles masks all five curvature profile inputs in the same architecture. Table~\ref{tab:echo-round2-models} gives parameter counts.}\label{tab:echo-round2-results}
\begin{tabular}{lll}\toprule
Model & SSSP MAE & Eccentricity MAE \\ \midrule
A-DGN, reference config. & $1.452998\pm0.462328$ & $4.822599\pm0.109597$ \\
GRIT, ECHO reference code & $0.117654\pm0.058407$ & --- \\
\midrule
A-DGN, full curvature profile & $1.220275\pm0.465870$ & $4.712032\pm0.080776$ \\
RicciMP, static & $0.023007\pm0.004715$ & $3.226951\pm0.264742$ \\
RicciMP, adaptive & $0.020250\pm0.005095$ & $3.296721\pm0.216832$ \\
\midrule
A-DGN, zero curvature profile & $1.404068\pm0.779478$ & $4.706195\pm0.093054$ \\
\bottomrule\end{tabular}
\end{table}
\par}

\FloatBarrier

\section{Discussion}

We studied curvature profiles as structural features and as inputs to a
layer that separately controls edge weights and propagation range. Our theory
connects the curvature profiles to filtering, characterizes the layer through labeled
refinement, and establishes a strict cycle-order hierarchy and incomparability
with coordinate-wise $d$-\WL{}, $d\ge3$, above explicit cycle-length thresholds.

On ZINC, cycles improve GINE and GatedGCN alongside degrees and RWSE. The  Bridges comparison extends this feature benefit to an algorithmic task. With supplied information held fixed, \model{} improves over GatedGCN on ZINC and over A-DGN equipped with curvature profiles on both ECHO targets. These comparisons separate benefits from structural inputs and propagation while locating their task dependence.

\section*{Acknowledgments}
TL and MW were partially supported by NSF award DMS-2406905. This research was further developed with funding from the Defense Advanced Research Projects Agency (DARPA) under agreement no. HR0011-25-3-0205. The views, opinions, and/or findings expressed are those of the authors and should not be interpreted as representing the official views or policies of the Department of Defense or the U.S. Government. MW acknowledges partial support from an Alfred P. Sloan
Research Fellowship in Mathematics and the AI2050 program at Schmidt Sciences (Grant G-25-
69786).

\section*{Reproducibility statement}
Proofs and representational limitations are in
Appendices~\ref{app:warmup}--\ref{app:hierarchy-proof}, and model definitions
are in Appendices~\ref{app:full-layer}--\ref{app:implementation}.
Experimental protocols, paired comparisons, negative findings and
incomplete-run coverage are organized by benchmark and mechanism in
Appendices~\ref{app:experiments}--\ref{app:echo-propagation}.
Appendix~\ref{app:trained-sensitivity} gives the trained-model sensitivity
and transfer analyses. Software and hardware declarations are collected
at the end in Appendix~\ref{app:experimental-setup}.
The implementation has not been publicly released.

\section*{AI Use Statement}
Claude and OpenAI Codex assisted architecture and hypothesis development,
proof formulation and checking, experiment design and implementation,
result auditing, literature discovery, and writing. The authors take
responsibility for all claims, proofs, code, and results.

{\small
\bibliographystyle{plainnat}
\bibliography{references}
}

\clearpage
\appendix
\etocdepthtag.toc{appendix}
\begingroup
  \hypersetup{linktoc=all}
  \etocsettagdepth{main}{none}
  \etocsettagdepth{appendix}{subsection}
  \etocstandardlines
  \setlength{\columnsep}{1.6em}
  \etocsettocstyle{%
    \pdfbookmark[0]{Appendix contents}{appendix-contents}%
    \section*{Appendix contents}%
    \begin{multicols}{2}\small
  }{\end{multicols}}
  \tableofcontents
\endgroup
\clearpage

\section{Complete Layer Specification}
\label{app:full-layer}

{The layer separates supplied structural information, edge conductance and
propagation range. To make these controls reproducible, we specify the maps,
normalization conventions and initialization behind the computation in
Section~\ref{sec:model} and Figure~\ref{fig:layer}. These details also determine
which pathways each ablation changes and what the layer costs.}

\subsection{{Structural input}}

The structural input has two representations: a transformed curvature profile for
learned maps and count-based coordinates for the redundancy weight. We store
both edge orientations for the graph and curvature profile of Section~\ref{sec:warmup}.
Let $d$ be the hidden width and $L$ the number of neural layers. Node $i$ has
state $h_i^\ell\in\R^d$ at layer $\ell$. Write
$\slog x=\operatorname{sign}(x)\log(1+|x|)$ for the signed logarithm.
The transformed curvature profile $\phi_{ij}\in\R^{R-1}$ compresses the count scale.
The redundancy coordinates $\rho_{ij,r}$ keep their count dependence:

\begin{align}
 \phi_{ij}
 &=\bigl(\slog F_{ij},\log(1+\cyclecount{3}(ij)),\ldots,
       \log(1+\cyclecount{R}(ij))\bigr), \label{eq:phi}\\
 \rho_{ij,r}&=\frac{\cyclecount{r}(ij)}{r-1},\qquad r=3,\ldots,R, \label{eq:red}
\end{align}
{The preprocessing convention determines how labels can be compared across
graphs. Both orientations receive identical values. In the node experiments,
we standardize each coordinate of $\phi$ across a transductive graph and leave
$\rho_{ij,r}$ unstandardized. This graph-dependent standardization falls
outside the cross-graph theorem, which uses the exact label
$\lambda_{ij}=\Profile_R(ij)$ or a shared injective transform. The logarithms
in Eq.~\eqref{eq:phi} are injective and therefore preserve label equality.
A fixed affine scaling with nonzero coordinate scales preserves it as well.
These shared transformations consequently leave the labeled-\WL{} partition
unchanged.}

Cycle counting is a preprocessing cost: we compute exact counts once and
cache them. The implementation supports $R\le6$. Node preprocessing lowers
the realized order when its work estimate exceeds the budget. Graph
collections instead require a fixed order, so validation rejects a cache
that lacks the requested counts. The theory allows arbitrary exact $R$.
Appendix~\ref{app:preprocessing-audit} reports the realized $R_{\rm eff}$ and
validation rule. Unavailable orders are never zero-filled, because an
uncomputed count must remain distinct from a count of zero.
{For the fixed-order theorem, compared models must use the same exact
cycle order.}

{Task edge attributes enlarge the information supplied to the layer.
In molecular and superpixel experiments, we concatenate their symmetric
encodings with the transformed curvature profile and continue to write $\phi_{ij}$
for the resulting vector (Appendix~\ref{app:native-inputs}). For PascalVOC-SP,
eight learned native-edge coordinates join the five curvature profile coordinates at
$R=6$. All 13 coordinates enter the initial conductance and symmetric edge
score. The default value and message gate use node states only. Accordingly,
the labeled-\WL{} upper bound reads the combined supplied edge label. The
strict cycle-order hierarchy concerns the exact curvature profile coordinates alone.}

\subsection{Positive conductance and signed messages}

\textbf{{{Symmetric edge score and conductance state.}}} Conductances give
the curvature profile a direct role in propagation. The model carries $Q$ positive
channels $c_{ij}^\ell\in\R_{>0}^{Q}$, {with hidden width $d$ divisible by
$Q$. Each conductance acts on a group of $d/Q$ hidden coordinates.}
The curvature profile initializes these channels, and endpoint states contribute to
the learned symmetric score $s_{ij}^{\ell}\in\R^Q$. Shared learned maps
$A_0,W_h,W_\Delta,W_\phi$ and biases $b_0,b_s$ define both quantities:

\begin{align}
 \log c_{ij}^{0}&=A_0\phi_{ij}+b_0, \label{eq:c0}\\
 s_{ij}^{\ell}
 &=W_h^\ell h_i^\ell+W_h^\ell h_j^\ell
   +W_\Delta^\ell|h_i^\ell-h_j^\ell|
   +W_\phi^\ell\phi_{ij}+b_s^\ell. \label{eq:score}
\end{align}
Let $\epsilon_\ell\in\R^Q$ be a learned signed step vector and let $B>0$
be a log-conductance bound ($B=4$ in the experiments).  We denote componentwise
multiplication by $\odot$ {and let $\clip(x,-B,B)$ project each
coordinate of $x$ onto $[-B,B]$. The adaptive variant updates conductance as}
\begin{equation}
 \log c_{ij}^{\ell+1}
 =\clip\!\left(\log c_{ij}^{\ell}
 +\epsilon_\ell\odot\tanh s_{ij}^{\ell},-B,B\right),
 \qquad c_{ij}^{\ell+1}=\exp(\log c_{ij}^{\ell+1}).
 \label{eq:conductance}
\end{equation}
{The static variant learns $c^0$ and then keeps it fixed across neural layers.
The bounded static control additionally projects $\log c^0$ onto $[-B,B]$.
The unrestricted static variant uses Eq.~\eqref{eq:c0} without this
projection. The unit-conductance control sets every $c_{ij}$ to one.}
These variants preserve the same geometric constraint: Eq.~\eqref{eq:score}
is symmetric in $i,j$, so symmetric curvature profiles preserve $c_{ij}=c_{ji}>0$.
The quantity $s_{ij}$ is a learned edge score, and the carried $c$ determines
conductance. Training can use curvature and motif inputs without making the
score an exact curvature or Eq.~\eqref{eq:conductance} a Ricci-flow
discretization. Thus the name ``RicciMP'' describes the motivation and input.
The displayed equations specify the learned propagation rule.

\textbf{{Message and redundancy weight.}} {By default, the value and gate for a directed message $j\to i$ depend
only on the endpoint node states:}
\begin{align}
 v_{j\to i}^\ell &=W_v^\ell h_j^\ell,\\
 g_{j\to i}^\ell
 &=\tanh\!\left(W_i^\ell h_i^\ell+W_j^\ell h_j^\ell+b_g^\ell\right).
 \label{eq:message-gate}
\end{align}
{The ablation that supplies curvature profiles directly to messages
adds separate maps of $\phi_{ij}$ to the value and gate. A scalar redundancy
weight downweights edges with more counted cycles:}
\begin{equation}
 n_{ij}^{\ell}=
 \left[
 1+\frac{\cyclecount{3}(ij)}2+
 \sum_{r=4}^{R}\softplus(\theta_{\ell r})
     \frac{\cyclecount{r}(ij)}{r-1}
 \right]^{-1}.
 \label{eq:resistance}
\end{equation}
{We learn the scalars $\theta_{\ell r}\in\R$ and use
$\softplus(x)=\log(1+e^x)$ to keep their coefficients positive. For $R=2$,
there are no cycle coordinates and we set $n_{ij}^{\ell}=1$. This count-based
weight is a heuristic and does not equal effective resistance in general.}
The first aggregate, with conductance channels broadcast to the corresponding
feature groups, is
\begin{equation}
 a_i^{\ell,1}=\sum_{j\in N(i)}
 c_{ij}^{\ell+1}\odot n_{ij}^{\ell}\,
 g_{j\to i}^{\ell}\odot v_{j\to i}^{\ell}.
 \label{eq:first-aggregate}
\end{equation}
The conductance and redundancy factors remain positive. However, the signed
gate can change the sign of a message coefficient. Neighbor-softmax
attention uses nonnegative coefficients. This comparison concerns the
weighting coefficients. The message values themselves may have either sign.

Aggregation controls change the normalization of the first message sum.
They replace $n_{ij}^{\ell}$ in Eq.~\eqref{eq:first-aggregate} by $1$ (sum),
$1/\max(d_i,1)$ (mean), or
$1/\sqrt{\max(d_i,1)\max(d_j,1)}$ (symmetric-degree normalization), while
retaining conductance and message gates. The reported RicciMP families use
the resistance-inspired weight above by default. {At $R=2$, its redundancy
weight is one, giving the sum convention.} These interventions change the
first aggregate only. Subsequent walk steps therefore retain their
conductance-degree normalization.

\subsection{A learned multistep conductance filter}

To extend the first aggregate beyond one edge, each channel uses the
conductance walk $P_c$ from Eq.~\eqref{eq:warmup-walk}, with weighted degree
$D_{c,i}=\sum_{j\in N(i)}c_{ij}$.
For an isolated node, the implementation defines this row of $P_c$ to be
zero and fills each empty incident mean, minimum, and maximum below with the
zero vector.  On every component containing an edge, symmetric positive
conductances make the exact $P_c$ a reversible random walk.
The implementation divides by $\max(D_{c,i},10^{-6})$ for numerical safety.
{This agrees with $P_c$ on nonisolated vertices when the log-conductances
used for propagation lie in $[-4,4]$, as in the adaptive and bounded static
variants. Unrestricted static conductances can activate the floor, in which
case the implemented operator need not be stochastic.}

Choose a positive integer $K$ for the number of propagation terms.
Starting from
\eqref{eq:first-aggregate}, let $\gamma_{\ell q}\in\R$ be learned filter
coefficients for $q=0,\ldots,K-1$.  The filtered aggregate is
\begin{equation}
 \bar a_i^\ell
 =\sum_{q=0}^{K-1}\gamma_{\ell q}
   \bigl(P_{c^{\ell+1}}^q a^{\ell,1}\bigr)_i .
 \label{eq:polynomial}
\end{equation}
The propagation order bounds total reach, including the first aggregate.
Because that aggregate already crosses one edge, the largest term reaches at most
$K$ graph hops in one neural layer. We learn the signed coefficients
$\gamma_{\ell q}$ for $K>1$. At $K=1$, the implementation uses
$\bar a^{\ell}=a^{\ell,1}$ directly, fixing $\gamma_{\ell0}=1$.
Setting this coefficient to one and $\gamma_{\ell q}=0$ for $q>0$ recovers
that same operation within any larger $K$.

The filtered aggregate enters a nodewise residual step, where a sigmoid
gate $\tau_i^\ell\in(0,1)^d$ scales the learned increment.  Write $\sigmoidrev$ for the logistic sigmoid,
$\operatorname{LN}$ for LayerNorm, and $\operatorname{Drop}$ for dropout.
{Square brackets with semicolons denote concatenation. The gate
summarizes edge scores over neighbors $j\in N(i)$, taking each statistic
coordinatewise:}
\begin{align}
 \tau_i^\ell
 &=\sigmoidrev\!\left(
 W_\tau^\ell[
 h_i^\ell;\operatorname{mean}_{j}s_{ij}^\ell;
 \min_js_{ij}^\ell;\max_js_{ij}^\ell]+b_\tau^\ell\right),\\
 h_i^{\ell+1}
 &=h_i^\ell+\tau_i^\ell\odot
 \operatorname{Drop}\!\left(
 \operatorname{MLP}_\ell(
 \operatorname{LN}[h_i^\ell;\bar a_i^\ell])\right).
 \label{eq:update}
\end{align}
The residual update connects the implemented layer to the warm-up's linear
filtering comparison. At $R=3$ and $K=2$, the first aggregate and one additional
walk supply its propagation terms. Appendix~\ref{app:warmup-jacobian} proves
that fixed parameter choices make the local Jacobian realize both scalar
filter families, including the identity term. The comparison therefore
concerns a response attainable by the full residual layer.

The cost separates dense node transformations from edge computation and
repeated walks. The implementation uses $Q=16$ conductance channels. With
supplied curvature profiles and $p=\dim\phi$, {one layer that supplies the curvature profile
only to conductance initialization and edge scores costs}
$O(|V|d^2+|E|(dQ+pQ+Kd))$ time. Supplying it directly to $d$-wide message
values and gates adds $O(|E|pd)$. Carried and cached state uses
$O(|V|d+|E|(Q+p))$ memory, excluding activations and one-time cycle
preprocessing. The time bound includes the dense node maps and the $K-1$
extra sparse propagations, so increasing propagation order adds walk cost
without adding neural layers.

\textbf{{{Ablation controls.}}} {Three controls isolate different parts of the residual backbone. (i) \emph{No structure}
removes the structural input $\phi$ and redundancy coordinates $\rho$ and
uses sum aggregation.} (ii) \emph{Unit conductance} sets $c_{ij}\equiv1$.
This control retains the edge score, its nodewise step gate, and the
redundancy normalizer. (iii) $K$ changes only the number of polynomial terms. The first control
therefore tests the complete supplied structural pathway. The second tests
learned conductance while retaining the other uses of curvature-profile
information.

The factorial control distinguishes the use of curvature profiles in learned maps
from their use in redundancy normalization. It masks these pathways
independently while retaining parameter dimensions
(Appendix~\ref{app:h200-components}).
{This intervention retains the cost of computing the masked coordinates.
It therefore tests their use by the model. Savings from omitting
preprocessing fall outside this comparison.}

\subsection{Neural parameterization and initialization}
The affine conventions specify the trainable maps used in the computation
above. The input encoder is a two-layer MLP with GELU
\citep{hendrycks2016gelu}.
For the displayed linear maps,
$b_0,b_s,b_g$, and $b_\tau$ in
Eqs.~\eqref{eq:c0}, \eqref{eq:score}, \eqref{eq:message-gate}, and
\eqref{eq:update} collect the corresponding trainable biases.  The difference,
curvature profile-to-score, sender-value, and sender-gate maps are bias-free.  The
curvature profile-to-gate map is also bias-free. The optional curvature
profile-to-value map is affine.
The update block is
$\operatorname{Linear}(2d,2d)$--GELU--$\operatorname{Linear}(2d,d)$ after
LayerNorm of $[h;\bar a]$, with a residual connection and dropout.  The output
of the final \model{} layer receives one additional LayerNorm before any task
head.  The node head is
$\operatorname{Linear}(d,d)$--GELU--dropout--
$\operatorname{Linear}(d,C_{\mathrm{out}})$, where $C_{\mathrm{out}}$ is the
number of task outputs.
{We initialize the step-gate weights to zero and its bias
$b_\tau$ to 2, so each gate starts at $\sigmoidrev(2)\approx0.88$.
The conductance initializer starts at $\log c^0=0$, so all initial
conductances equal one, and the update rates start at $0.05$.
We initialize the higher-cycle normalizer parameters at
$\theta_{\ell r}=-4$, giving $\softplus(-4)\approx0.01815$.}

The initial filter includes the first aggregate and the available longer
walks. For $K>1$, we initialize $\gamma_{\ell0}=1$ and
$\gamma_{\ell q}=0.5$ for $q>0$. At $K=1$ the sole coefficient remains
fixed at one.

\section{Baseline Definitions}
\label{app:implementation}

The baseline comparisons distinguish the information supplied to a model
from the architecture that processes it. We first specify the backbones
and their curvature profile inputs, then define the node-curvature comparator.

\textbf{{Ordinary and structural baselines.}} GCN \citep{kipf2017gcn}, GAT \citep{velickovic2018gat}, and GraphSAGE \citep{hamilton2017graphsage} follow their published definitions.  GINE is the edge-aware GIN operator
\citep{xu2019powerful,hu2020strategies}. Curvature-profile GINE linearly embeds the
same standardized $\phi$ used by \model{} into its edge inputs.
Curvature-profile GatedGCN is the residual gated graph convolution of
\citet{bresson2017residual}, again with the same curvature profile. These
augmentations let existing backbones use the structural information supplied
to \model{}.

The comparison suite also includes GPS \citep{rampasek2022gps}, with positional encodings
absent or validation-selected according to the study, and GPR-GNN \citep{chien2021gprgnn} with a task-specific readout
(Appendix~\ref{app:exp-common}).  Curvature-profile GPS augments the GPS edge input with
our curvature profile.  We specify the adapted native GPS/GatedGCN stacks and matched
GSN-e controls in the ZINC and LRGB study separately in
Appendix~\ref{app:h200-protocol}.

\textbf{{Matched ORC-LCP comparator}} \citep{fesser2024profiles}. To compare edge curvature profiles with curvature summarized at nodes,
we solve the exact optimal-transport problem for every undirected edge to obtain
idleness-zero Ollivier--Ricci curvature.  For each node, we append the
minimum, maximum, mean, population standard deviation, and median of its
incident edge curvatures to the original node features.  {Our implementation of Fesser--Weber local curvature profiles with GAT
(FW--GAT--LCP) \citep{fesser2024profiles} uses width 512 and four attention heads on Roman-empire \citep{platonov2023critical},
with the same depth, dropout, and learning-rate grid as the other models
in Table~\ref{tab:heterophily}. The complementary node and TU experiments
use their task-specific widths and training settings
(Appendices~\ref{app:exp-node} and~\ref{app:exp-tu-zinc}).
We evaluate this comparator under our shared protocol, so its scores and
those of the other models use the same evaluation procedure. Thus we report
fresh evaluations of the method in \citet{fesser2024profiles}.}

\section{Further Comparisons with Related Work}
\label{sec:related}

{The comparisons in Section~\ref{sec:related-main} depend on what
structural information each model receives and how it uses that information.
We make these distinctions precise through the curvature and counting
conventions, then compare the scope of the expressivity results.}

\textbf{{Curvature as an input or operator.}} {Curvature-based methods differ in what geometry they compute and where
they use it, as illustrated by
\citet{li2021curvature,fesser2023augmentations,southern2023expressive}.
Fesser--Weber local curvature profiles summarize incident Ollivier--Ricci
curvatures by five node statistics \citep{fesser2024profiles}. Their curvature
uses uniform probability measures on the two endpoint neighborhoods, with
each measure assigning zero mass to its own center vertex. Our curvature profiles
change both the curvature definition and its placement in the network,
retaining {base Forman} curvature and each cycle length as separate
edge coordinates. This separation lets the experiments vary which
structural contributions are supplied.}

{CGNN \citep{li2021curvature} studies positive transformations and normalization of curvature weights. Related randomization studies test whether learned weighting retains the supplied structural information \citep{he2024graphinformation}. \citet{tori2026probing} examine trained attention by pruning edges selected through activation magnitude and balanced Forman curvature \citep{topping2022oversquashing}. Our first-aggregate intervention preserves the sum of positive incoming coefficients and retains recorded gates and later walks. The complementary native-Jacobian analysis measures signal retention and noise attenuation with all conductance and gate responses active.\par}

{Edge-varying filters \citep{isufi2022edgenets} already generalize scalar polynomial propagation. The fixed-degree construction in Appendix~\ref{app:filter-fixed-degree} gives a uniform signal--noise certificate for one triangle-defined two-hop filter and realizes it through one shared layer parameter setting.\par}

\textbf{{Long-range graph propagation.}} Propagation provides another way to use geometry. Diffusion and graph-PDE
networks change how information moves through a graph
\citep{chamberlain2021grand,digiovanni2022gradient,eliasof2024transport}.
{Beltrami flow \citep{chamberlain2021beltrami} and neural sheaf diffusion \citep{bodnar2022sheaf} learn diffusion geometries. DeepRicci \citep{sun2024deepricci} jointly refines graph
structure and features, while Graph Neural Ricci Flow \citep{chen2025gnrf}
evolves features using a learned curvature.
These approaches motivate using geometry to control propagation. Our
layer makes three choices available to ablation: the
supplied curvature profile, positive conductance updates, and polynomial
order, which specifies the maximum propagation range. The resulting
comparisons ask which of these choices improves prediction under the
tested protocols.}

\textbf{{Structural expressivity and transformers.}} The closest counting comparison is GSN-e, which supplies edge-rooted
substructure counts to each neighbor's message before aggregation into
node representations, whereas GSN-v \citep[Equations~(4)--(5)]{bouritsas2023subgraph} supplies vertex-rooted counts.
{Our cycle coordinates are an instance of edge-count augmentation.
The GSN paper's Proposition~3.4 gives graph pairs that suitable fixed-size
substructures distinguish but 2-\FWL{} does not.
Theorem~\ref{prop:incomparability} treats every fixed $k$-\FWL{} dimension
$k\ge2$ and proves both directions of incomparability for a specified cycle
family. The distinction is therefore the scope of the cycle-family characterization.
However, the result does not separate \model{} from the general GSN-e family.}

{Transformer analyses also distinguish the supplied structure from the
architecture that consumes it. Generalized-distance refinement (GD-\WL{}) \citep{zhang2023biconnectivity} and structural
encoding enhanced global refinement (SEG-\WL{}) \citep{zhu2023structural} express bounds in terms of
the supplied pair encodings.
\citet{stoll2025generalizable} give simulation and upper-bound results for
generalized-distance transformers under stated encoding and architectural
conditions. We ask the analogous question for supplied edge labels and the
residual architecture of Eq.~\eqref{eq:layer-summary}.}

\textbf{{Counting conventions and cycle hierarchies.}} \label{app:cycle-count-conventions}
The relevant expressivity bound depends on whether a count permits repeated
vertices. For homomorphism counts,
\citet[Section~2]{barcelo2021local} initialize node features with
vertex-rooted homomorphism counts. Homomorphisms preserve edges but may
identify distinct pattern vertices. For a cycle $C_r$, their graph-level
count is $\operatorname{hom}(C_r,G)=\operatorname{tr}(A_G^r)$, the number
of closed walks of length $r$, where $A_G$ is the adjacency matrix.
Their Proposition~3 bounds a finite pattern family by the maximum pattern
treewidth, and Proposition~5 gives a strict cycle-length hierarchy.
Because cycles have treewidth two, that hierarchy remains bounded by their
2-\WL. Their Appendix~B.1 uses correlated tuple replacements, so this is
2-\FWL{}, or coordinate-wise 3-\WL{}, in our notation.

{In contrast, $\cyclecount{r}(e)$ counts simple cycles through edge $e$.
Let $\#C_r(G)$ count undirected cycle subgraphs, whether induced or not, and
let $\operatorname{inj}(C_r,G)$ count injective homomorphisms. Then}
{
\[
 \operatorname{inj}(C_r,G)=2r\,\#C_r(G),
 \qquad \sum_{e\in E}\cyclecount{r}(e)=r\,\#C_r(G).
\]
}
{These identities connect the supplied edge counts to global subgraph
counts. The distinction between simple cycles and closed walks also changes
the relevant treewidth criterion. For subgraph counts, Neuen uses the maximum
treewidth among homomorphic images of the pattern
\citep[Theorem~3]{neuen2024homomorphism}. This requires considering the
homomorphic images as well as the pattern itself.
For cycles this maximum grows with cycle length. Through the identities
above, edge-labeled refinement can recover global totals that a
fixed-dimensional test misses. Those totals already supply the forward
separation. Edge localization then specifies how the model receives this
distinguishing information.}

\textbf{{Loopy \WL{} and the scope of incomparability.}} {\citet[Definitions~6--7]{paolino2024loopy} refine each vertex's color
using colored simple paths between its neighbors that avoid the vertex itself.
Their Theorem~1 recovers cycle counts through length $r+2$, where $r$ is the
path-length cutoff. Corollary~1 selects this cutoff according to a fixed
\WL{} dimension. Our forward separation applies their Appendix~F
Neuen/Euler-tour argument to static edge counts.
Component structure supplies the reverse separation in
Appendix~\ref{app:hierarchy-proof}, which also proves our explicit threshold.}

{The scope of this comparison is determined by the witnesses. Global simple-cycle totals through a
sufficiently large finite cutoff are already incomparable with each fixed
coordinate-wise $d$-\WL{}, $d\ge3$, with the cutoff depending on the
comparator's dimension. Our result retains the reverse separation after
edge localization and labeled refinement. Theorem~\ref{thm:riccimp-wl}
then connects that refinement to the architecture under its attainment
conditions. Together, these steps connect a counting obstruction to static
edge labels and then to a realizable architecture. However, they give no
ordering between our refinement and Loopy \WL.}

{The attainment result concerns graph separation. Which functions a network
can approximate is a different question, addressed by equivariant-network universality studies
\citep{pacini2025universalityclasses,pacini2026deep}. Our finite-domain
attainment theorem concerns separating parameters on a fixed collection,
so it certifies representable distinctions on that collection. Approximation
universality and whether training finds those parameters require separate
arguments.}

\section{Proofs for the curvature profile--propagation warm-up}
\label{app:warmup}

{The warm-up separates two roles of structural context: information missing
from an isolated edge curvature profile and changes to attainable signal filtering.
We establish the first by matching upper and lower transport-cost bounds,
and the second by solving a finite-dimensional filtering problem. A final
construction realizes the filters in the local derivative of the full
residual layer.}

\subsection{Transport convention}
We measure curvature by comparing the transition distributions at an edge's
endpoints. Let $\delta(u,v)$ be unweighted shortest-path distance. For
probability vectors $\mu,\nu$ on $V$, let $\Pi(\mu,\nu)$ contain the
nonnegative matrices with row sums $\mu$ and column sums $\nu$. The least
transport cost and the idleness-zero Ollivier--Ricci curvature (ORC)
\citep{ollivier2009markov}, for distinct vertices $i,j$, are
\begin{equation}
 W_{1,\delta}(\mu,\nu)=\min_{\pi\in\Pi(\mu,\nu)}
 \sum_{u,v}\delta(u,v)\pi_{uv},\qquad
 \kappa_c(i,j)=1-\frac{W_{1,\delta}(P_c(i,\cdot),P_c(j,\cdot))}{\delta(i,j)}.
 \label{eq:warmup-curvature}
\end{equation}
Positive curvature means that the two distributions are closer than their
starting vertices.  Keeping $\delta$ fixed when changing $c$ lets us compare
walks using the same distance to measure their curvature.

\subsection{A complete edge curvature profile can miss curvature-relevant context}
\label{app:warmup-context}

\begin{proof}[Proof of Proposition~\ref{prop:profile-context}]
We show that equal target curvature profiles can conceal different transport costs.
First we enumerate the routes through the target edge. We then certify each
transport cost by a coupling and a matching Lipschitz lower bound. Finally,
we construct a shared layer that retains the distinguishing endpoint
context despite normalization and the residual update.

\textbf{{Equal target curvature profiles.}} Let $G_A$ and $G_B$ have vertex set $\{0,\ldots,6\}$ and common edge set
\[
 E_* = \{01,02,03,04,12,15,16\}.
\]
Their remaining edges are $23$ in $G_A$ and $35$ in $G_B$.  The notation $ij$
denotes the unordered edge $\{i,j\}$.  Both endpoints of the target edge
$01$ have degree four.  Removing that edge leaves exactly two simple paths
between its endpoints in each graph:
\[
\begin{array}{c|cc}
 & \text{path of length two} & \text{path of length three}\\ \hline
G_A & 0\!-\!2\!-\!1 & 0\!-\!3\!-\!2\!-\!1\\
G_B & 0\!-\!2\!-\!1 & 0\!-\!3\!-\!5\!-\!1.
\end{array}
\]
Adding $01$ closes a triangle and a square.  Every containing simple cycle
must arise from one of these paths after removing $01$, so the list is
exhaustive and the complete target curvature profiles agree:
\[
 F_{01}=-4,\qquad \cyclecount{3}(01)=\cyclecount{4}(01)=1,\qquad
 \cyclecount{r}(01)=0\quad(r\ge5).
\]
The curvature profiles agree on the cycle counts. However, the alternate paths share
an internal vertex in $G_A$ and are internally disjoint in $G_B$. This difference will determine their transport costs.

\textbf{{Matching transport bounds.}} With unit conductances, the endpoint transition measures are uniform on
$N(0)=\{1,2,3,4\}$ and $N(1)=\{0,2,5,6\}$.  Each atom has mass $1/4$.
For an upper bound on transport cost, assign these four masses as follows:
\[
\begin{array}{c|c|c|c}
 & \text{source--target pairs} & \text{four distances} & \text{cost}\\ \hline
G_A &(1,5),(2,2),(3,0),(4,6)&1,0,1,3&5/4\\
G_B &(1,6),(2,2),(3,5),(4,0)&1,0,1,1&3/4.
\end{array}
\]
To prove that these couplings are optimal, define vertex potentials
$\psi_A,\psi_B:\{0,\ldots,6\}\to\R$ by listing their values in vertex order:
\[
 \psi_A=(0,-1,0,1,1,-2,-2),\qquad
 \psi_B=(0,-1,-1,-1,1,-2,-2).
\]
Each potential changes by at most one on every edge of its graph, hence is
1-Lipschitz for $\delta$.  Write $\mu_i$ for the transition measure at
vertex $i$ in the graph under consideration.  Their expectation differences
are
\[
 \sum_z\psi_A(z)\bigl(\mu_0(z)-\mu_1(z)\bigr)=\frac54,
 \qquad
 \sum_z\psi_B(z)\bigl(\mu_0(z)-\mu_1(z)\bigr)=\frac34.
\]
For every coupling $\pi$ of $\mu_0,\mu_1$, the Lipschitz property gives
\[
\sum_z\psi(z)(\mu_0(z)-\mu_1(z))\le
\sum_{x,y}\delta(x,y)\pi(x,y).
\]
These lower bounds match the displayed
couplings, so
\[
 W_1^{G_A}(\mu_0,\mu_1)=\frac54,\quad
 W_1^{G_B}(\mu_0,\mu_1)=\frac34,\qquad
 \kappa^{G_A}_1(01)=-\frac14,\quad
 \kappa^{G_B}_1(01)=\frac14.
\]
Here the subscript $1$ denotes unit conductance, and the superscript
specifies the graph and its shortest-path metric. The opposite curvature
signs show that the complete curvature profile of the target edge does not determine
its Ollivier curvature.

\textbf{{A distinguishing aggregate.}} Neighboring curvature profiles can expose the
context that the target curvature profile omits. To realize this distinction in the
displayed layer, choose exact order $R=4$, unit conductance, and
$\theta_4=\log(e-1)$ in Eq.~\eqref{eq:resistance}. Then
$\softplus(\theta_4)=1$, so the redundancy weight is
\[
 n_{ij}=\left(1+\frac{\cyclecount{3}(ij)}2+\frac{\cyclecount{4}(ij)}3\right)^{-1}.
\]
With a constant message gate $1/2$ and value $2$ in one channel, the scalar
first aggregate at vertex $i$ becomes
$a_i=\sum_{j\in N(i)}n_{ij}$.  The incident triangle and square counts give
the weights needed for the endpoint sums, so we can omit the remaining edges
from the table:
\[
\begin{array}{c|rrrrrrr}
 &01&02&03&04&12&15&16\\ \hline
G_A&6/11&1/2&6/11&1&6/11&1&1\\
G_B&6/11&2/3&3/4&1&2/3&3/4&1.
\end{array}
\]
Summing these weights at each endpoint gives
\[
\begin{array}{c|ccc}
 &a_0&a_1&a_0+a_1\\ \hline
G_A&57/22&34/11&125/22\\
G_B&391/132&391/132&391/66,
\end{array}
\qquad
 \frac{391}{66}-\frac{125}{22}=\frac8{33}.
\]

\textbf{{Retaining the statistic through the node update.}} To pass this distinguishing aggregate through LayerNorm and the residual
update to a subsequent edge score, choose a width $d$ that is a
multiple of 16 and initialize every hidden state to the first coordinate
vector $e_1\in\R^d$.  Let $e_3$ denote the third coordinate vector.  The
linear value map $W_v=2e_3e_1^T$ and constant gate $1/2$ produce the vector
aggregate $a_i e_3$.  Set $K=1$, $\gamma_0=1$, disable dropout, and fix the
step gate to $1/2$.  Set both conductance initialization and update to
maintain $c=1$.

The LayerNorm input $x_i=[e_1;a_i e_3]\in\R^{2d}$ has fixed coordinates
one and zero.  Take the LayerNorm affine scale one and bias zero.  If two
such inputs have the same normalized value, one is a positive scalar
multiple of the other plus a constant vector.  Their fixed coordinates
force the scalar to be one and the shift to be zero, so their aggregate
values agree.  LayerNorm is therefore injective on these update cases.

An injective normalized input lets the MLP assign the desired output to
each update case. There are at most 14 such cases, so
Lemma~\ref{lem:finite-gelu} fits their interpolation within the implemented
$2d$ hidden units. Prescribing the output $2a_i e_3$ makes the gated residual
$h_i'=e_1+a_i e_3$. The node update therefore retains both the distinguishing
aggregate and the anchors needed to preserve it.

{In the next layer, a symmetric edge score can read the sum of the
third coordinates at its endpoints.}  For example, subtracting the shared bias $383/66$ from
that sum gives
\[
 s^{G_A}_{01}=-\frac4{33},\qquad
 s^{G_B}_{01}=\frac4{33}.
\]
These scores give distinct weights after a unit conductance-update step
starting from unit conductance:
\[
 c_{01}^{G_A}=\exp\!\left(-\tanh\frac4{33}\right),\qquad
 c_{01}^{G_B}=\exp\!\left(\tanh\frac4{33}\right).
\]
Neither value activates the log-conductance clamp, and all maps and
parameters are shared across the graphs. These shared weights establish that
{contextual propagation can distinguish the two target edges despite
their identical curvature profiles.}
The information comes from other edges' curvature profiles. Ordinary degree context
already distinguishes the graphs as well. The construction shows that the
implemented layer can retain and use this context. Whether training
recovers the exact curvature remains a separate question.
\end{proof}

\subsection{The fixed-budget filtering problem}
\label{app:warmup-filter-setup}
The first construction shows how propagation exposes information missing
from an isolated curvature profile. We now hold the graph and target signal fixed
and ask what curvature profile-dependent weighting changes in propagation itself.
Comparing two walks at the same filtering budget isolates this effect.
Let $H$ be the $4\times4$ rook graph, in which two distinct grid vertices are adjacent
when they share a row or column.  Join two copies, with vertex sets $V_+$ and
$V_-$, by matching corresponding vertices, so every vertex has degree seven.
Each internal edge lies in two triangles and each matching edge in none,
allowing the triangle coordinate to distinguish edge types that $F_{ij}$ does not.
For $r>0$, let $P_r$ denote the walk with internal conductance $r$ and
matching conductance one.  At $R=3$, the curvature profile rule
$c_{ij}=(1+\cyclecount{3}(ij))^{\log 2/\log 3}$ gives conductances two and one,
respectively, and hence realizes $P_2$.

The filtering task is to preserve the community contrast while suppressing
fluctuations within each community. Let $s\in\R^{32}$ equal $+1$ on $V_+$
and $-1$ on $V_-$, and let
$U=\{z\in\R^{32}:\sum_{i\in V_+}z_i=\sum_{i\in V_-}z_i=0\}$ be the
within-community fluctuation space. A centered input satisfies
$\sum_i x_i=0$ and uniquely decomposes as $x=\eta s+z$, with $\eta\in\R$
and $z\in U$. A linear filter $T:\R^{32}\to\R^{32}$ preserves the
community signal if $Ts=s$. Its nuisance gain,
$\|T|_U\|_{2\to2}=\sup_{z\in U\setminus\{0\}}\|Tz\|_2/\|z\|_2$,
measures the largest amplification of those fluctuations. We compare the
three-coefficient, two-hop operator families
\[
 \mathcal T_{\mathrm{ord}}=\operatorname{span}\{I,P_1,P_1^2\},\qquad
 \mathcal T_{\mathrm{prof}}=\operatorname{span}\{I,P_1,P_2P_1\}.
\]
Here $I$ is the identity on $\R^{32}$. The other terms use one or two
neighbor-averaging steps.  Only the second walk differs between the families.
\textbf{{Exact statement of Proposition~\ref{prop:profile-filter}.}} For the graph, signal, and operator families above,
\begin{equation}
 \min_{T\in\mathcal T_{\mathrm{ord}},\ Ts=s}\|T|_U\|_{2\to2}=\frac15,
 \qquad
 \min_{T\in\mathcal T_{\mathrm{prof}},\ Ts=s}\|T|_U\|_{2\to2}=\frac3{23}.
 \label{eq:warmup-minimax}
\end{equation}
The internal-edge curvature increases from $2/7$ for $P_1$ to $4/13$ for
$P_2$. Matching-edge curvature remains zero.

\subsection{Curvature profile-conditioned filtering on the rook construction}
\label{app:warmup-filter}

\begin{proof}[Proof of Proposition~\ref{prop:profile-filter}]
The proof separates realization of the walks from optimization of their
filters. We first realize the two conductance types in the layer and
certify their curvatures. A common eigenbasis then reduces the nuisance
gain to finitely many scalar responses. We bound every admissible filter
and construct coefficients attaining both bounds, which proves the strict
comparison after optimizing each family.

\textbf{{Graph, curvature profile, and first aggregate.}} Let $\mathsf B$ be the adjacency matrix of the rook graph $H$ defined
in Appendix~\ref{app:warmup-filter-setup}.
{The two-copy graph is the Cartesian product $H\square K_2$, where
$K_2$ is a single edge. Its two edge types have}
\[
\begin{array}{c|cc}
 &\text{internal edge}&\text{matching edge}\\ \hline
 F_{ij}&-10&-10\\
 \cyclecount{3}(ij)&2&0.
\end{array}
\]
With exact order $R=3$, the coefficient $\log 2/\log 3$ on
$\log(1+\cyclecount{3})$ in Eq.~\eqref{eq:c0}, with all other coefficients and the
bias zero, gives conductance two internally and one on the matching.
{Set the subsequent conductance-update step to zero. The log-conductances
$0$ and $\log 2$ lie strictly inside $[-4,4]$, and the resulting weighted
degrees exceed the numerical denominator floor.}  An affine initializer also realizes the same values after a
fixed affine standardization of this nonconstant triangle coordinate.

For internal-to-matching conductance ratio $r>0$, write the corresponding
walk as
\[
 P_r=\frac1{6r+1}
 \begin{pmatrix}r\mathsf B&I_{16}\\I_{16}&r\mathsf B\end{pmatrix}.
\]
At the curvature profile choice $r=2$, the actual $R=3$ redundancy weights are
$1/2$ internally and one on the matching, making conductance times redundancy
one on every edge. A constant positive gate and a shared value rescaling
then give the first aggregate exactly $P_1f$ for a scalar input $f$,
followed by the conductance walk $P_2$. The ordinary construction obtains
the same first aggregate from unit conductance and sum aggregation, using
the same gate and value rescaling, and follows it with $P_1$. With $K=2$,
their pre-update stages span, respectively,
$\{P_1,P_2P_1\}$ and $\{P_1,P_1^2\}$.

\textbf{{Exact curvature.}} To compare the geometry of the two walks, we
again match an explicit transport plan to a lower bound. For an internal
edge, the transition measures share two common neighbors, each of mass
$r/(6r+1)$. Swapping the differing rook coordinate
between its two endpoint values takes the first transition measure to the
second, fixes the common neighbors, and moves every remaining atom to an
adjacent vertex. Its transport cost equals total variation, which also
bounds every transport cost from below because distinct vertices have
distance at least one.
For a matching edge, swapping the $K_2$ coordinate transports the two
measures at cost one.  Their supports are disjoint, so the same lower bound
proves optimality.  Hence
\[
 \kappa_r(\text{internal})=\frac{2r}{6r+1},\qquad
 \kappa_r(\text{matching})=0,
\]
and the comparison is
\[
\begin{array}{c|cc}
 &r=1&r=2\\ \hline
 \kappa_r(\text{internal})&2/7&4/13\\
 \kappa_r(\text{matching})&0&0.
\end{array}
\]
The internal-versus-matching gap increases. However, the matching edges
retain zero curvature, preventing a positive lower curvature bound on all
edges.

\textbf{{Signal and noise modes.}} Under a common eigenbasis, the filtering
problem turns into a comparison of scalar responses. Recall the community
contrast $s$ and fluctuation space $U$ from
Appendix~\ref{app:warmup-filter-setup}. These give the centered input space as
the orthogonal sum $\operatorname{span}\{s\}\oplus U$. The adjacency eigenvalues
of $K_4$ are three on constants and minus one on their orthogonal complement.
Since $H=K_4\mathbin{\square}K_4$, its adjacency eigenvalues and
multiplicities are
\[
\begin{array}{c|ccc}
 \text{eigenvalue of }\mathsf B&6&2&-2\\
 \text{multiplicity}&1&6&9.
\end{array}
\]
For a $\mathsf B$-eigenvector $w$ with eigenvalue $\vartheta$ and a sign
$\signrev\in\{1,-1\}$, the vector $(w,\signrev w)$ has $P_r$-eigenvalue
$(r\vartheta+\signrev)/(6r+1)$.  The resulting common eigenbasis gives
\[
\begin{array}{c|ccc}
 \text{mode}&P_1&P_2&P_2P_1\\ \hline
 s&5/7&11/13&55/91\\
 \vartheta=2,\ \signrev=1&3/7&5/13&15/91\\
 \vartheta=2,\ \signrev=-1&1/7&3/13&3/91\\
 \vartheta=-2,\ \signrev=1&-1/7&-3/13&3/91\\
 \vartheta=-2,\ \signrev=-1&-3/7&-5/13&15/91.
\end{array}
\]
The last four rows exhaust $U$ and therefore contain every noise mode that
the filter must suppress. Both walks are symmetric and share this basis,
so the Euclidean operator norm on $U$ equals the largest absolute response
on these rows. This reduces the worst-case filtering objective to four
scalar constraints.

\textbf{{Sharp lower bounds with a matched identity term.}} First take $T=\alpha I+aP_1+bP_2P_1\in\mathcal T_{\rm prof}$ with
$Ts=s$, where $\alpha,a,b\in\R$ are arbitrary scalar coefficients.  Let
$\varepsilon=\|T|_U\|_{2\to2}$ denote its nuisance amplification, and
abbreviate the centers of the outer and inner paired responses by
\[
 A=\alpha+\frac{15b}{91},\qquad
 C=\alpha+\frac{3b}{91}.
\]
The two opposite-sign pairs in the table imply
\[
 |A|+\frac{3|a|}{7}\le\varepsilon,\qquad
 |C|+\frac{|a|}{7}\le\varepsilon.
\]
Signal preservation and these two bounds give
\begin{align*}
 1&=\alpha+\frac57a+\frac{55}{91}b
   =\frac{13}{3}A-\frac{10}{3}C+\frac57a\\
  &\le\frac{23}{3}\varepsilon-\frac73|a|+\frac57a
   \le\frac{23}{3}\varepsilon.
\end{align*}
The signal-preservation constraint therefore forces every such curvature
profile-conditioned operator to have nuisance norm at least $3/23$.

For $T=\alpha I+aP_1+bP_1^2\in\mathcal T_{\rm ord}$, set
$A=\alpha+9b/49$ and $C=\alpha+b/49$. The same two nuisance constraints
hold. Combining them with signal preservation gives
\[
 1=3A-2C+\frac57a
 \le5\varepsilon-\frac{11}{7}|a|+\frac57a
 \le5\varepsilon.
\]
This gives the ordinary class a lower bound of $1/5$. Both bounds are
attained by the operators
\[
 T_{\rm prof}^*=\frac{91P_2P_1-9I}{46},\qquad
 T_{\rm ord}^*=\frac{49P_1^2-5I}{20}.
\]
Their responses on the outer and inner noise pairs are respectively
$\pm3/23$ and $\pm1/5$, and both send $s$ to itself, attaining the minimax
values in Eq.~\eqref{eq:warmup-minimax}.
The strict gap survives optimization of all three coefficients in each
family. It therefore identifies a benefit from changing the second walk at
a fixed propagation budget and signal subspace. This operator comparison
does not fix the total parameter count of a neural network.
\end{proof}

\paragraph{Discussion} {Both the centering assumption and the restriction on polynomial
degree are necessary for this comparison.}
On the constant mode, the two displayed optimizers have responses
\[
 T_{\rm ord}^*\mathbf1_{32}=\frac{11}{5}\mathbf1_{32},\qquad
 T_{\rm prof}^*\mathbf1_{32}=\frac{41}{23}\mathbf1_{32}.
\]
Both responses exceed one, so the optimizers can amplify constant inputs.
The result therefore concerns centered signal recovery. Increasing the
ordinary polynomial degree to four also lets it vanish on all four nuisance
eigenvalues while preserving the community eigenvalue. A larger ordinary
filter can therefore remove the nuisance in this construction. The strict
benefit of reweighting is confined to the specified degree-two budget.

\subsection{Realizing the filters through LayerNorm and the residual MLP}
\label{app:warmup-jacobian}

The filtering comparison is relevant to the implemented architecture only
if the full node update can realize its operators. We prove this locally
at a fixed input. Anchor channels make the derivative of LayerNorm explicit,
and the nonzero derivative of GELU lets the residual MLP select the required
linear response.

\begin{lemma}[Attainable local filtering response]
\label{lem:warmup-jacobian}
Use the graph, walks, and operator spaces of
Proposition~\ref{prop:profile-filter}, disable dropout, and let the hidden
width $d\ge16$ be a multiple of 16.  Fix either
$T=\alpha I+aP_1+bP_2P_1$ or
$T=\alpha I+aP_1+bP_1^2$.
There are shared parameters of the corresponding $R=3$ curvature profile-conditioned
or unit-conductance, no-structure layer, respectively, and fixed vectors
$u,v\in\R^d$ such that, for every scalar signal $f\in\R^{32}$, the input
$h_i(t)=u+t f_i v$ satisfies
\[
 h_i^{\rm next}(0)=u,\qquad
 \left.\frac{d}{dt}h_i^{\rm next}(t)\right|_{t=0}=(Tf)_i v.
\]
The same parameters work for every $f$.  Thus the minimizing operators in
Proposition~\ref{prop:profile-filter} are attainable scalar Jacobians of
the implemented residual update.
\end{lemma}

\begin{proof}
We route the scalar perturbation through the two graph operators, then
choose a one-unit MLP derivative that combines it with the local residual.
Pad the orthogonal, zero-sum channel vectors
\[
 u=(1,-1,0,0),\qquad v=(0,0,1,-1)
\]
with zeros to dimension $d$.  Fix a constant message gate
$g_0\in(0,1)$, a constant step gate $\tau_0\in(0,1)$, and zero conductance
update.  We attain these constants with zero gate weights and finite
biases.  Choose the value map
\[
 W_v=\frac{vv^T}{14g_0}.
\]
Since $v^Tu=0$ and $v^Tv=2$, it annihilates the anchor and sends the input
perturbation to $t f_i v/(7g_0)$.  In the curvature profile construction, conductance
times redundancy is one on every edge, and this is also true in the ordinary
construction with no structure.  Their first aggregate is therefore
$t(P_1f)_i v$.

To carry both constructions through the remaining calculation, let $\nu=2$ in the curvature profile
construction and $\nu=1$ in the ordinary construction, and define the
propagated operator $A_\nu=aP_1+bP_\nu P_1$.  Set the polynomial
coefficients to $\gamma_0=a$, $\gamma_1=b$.  The concatenated input to the
update is then
\[
 x_i(t)=[u;0]+t[f_i v;(A_\nu f)_i v].
\]
All conductance channels can use the same weights, which is compatible
with their implemented broadcast over groups of hidden coordinates.

The anchor makes LayerNorm's derivative act as a common scalar on the relevant
perturbations. Take its affine scale one and bias zero. Let
$\epsilon_{\rm LN}>0$ be the fixed variance stabilizer and set
$s_0=(1/d+\epsilon_{\rm LN})^{1/2}$. The base vector $x_i(0)=[u;0]$ has
mean zero and variance $1/d$ across its $2d$ coordinates. Each perturbation
is orthogonal to the all-ones vector and to $[u;0]$. On this subspace,
LayerNorm therefore has derivative
\[
 \left.\frac{d}{dt}\operatorname{LN}(x_i(t))\right|_{t=0}
 =\frac1{s_0}[f_i v;(A_\nu f)_i v].
\]

One hidden unit of the implemented affine--GELU--affine update MLP suffices
to combine the two parts of this derivative. For an input
$y=[y^{(1)};y^{(2)}]\in\R^{2d}$, with blocks in $\R^d$, choose its
preactivation to be the linear functional
\[
 L(y)=\frac{\alpha-1}{2}\langle v,y^{(1)}\rangle
       +\frac12\langle v,y^{(2)}\rangle.
\]
Its bias can be zero because $L(\operatorname{LN}([u;0]))=0$.
Set its output column to $(2s_0/\tau_0)v$, set all other output columns
to zero, and set the output bias to zero.  The identities
$\operatorname{GELU}(0)=0$ and
$\operatorname{GELU}'(0)=1/2$ give zero base update and derivative
\[
 \frac1{\tau_0}\bigl((\alpha-1)f_i+(A_\nu f)_i\bigr)v.
\]
After multiplication by the constant step gate and addition of the residual
$f_i v$, the layer has the required derivative $(Tf)_i v$.
\end{proof}

The construction shows that LayerNorm, GELU and the residual connection
can preserve the optimal filtering response at the specified operating
point. The result is an exact local realization by the implemented layer.
Its scope is first-order behavior: performance at other input magnitudes,
or comparisons between unrestricted trained networks, additional layers
and task heads, require separate analysis.

{\subsection{A filtering separation at fixed degree and growing diameter}
\label{app:filter-fixed-degree}

The preceding construction compares filters at a fixed two-hop budget. We now construct a growing family of fixed-degree graphs in which the community signal and a within-community noise direction share an eigenvalue of the unit walk. We call this an \emph{eigenvalue collision}. Spectral analysis then shows that every signal-preserving scalar polynomial of that walk retains this noise direction. On the other hand, a triangle-conditioned second walk separates these modes, allowing one two-hop filter to attenuate all within-community zero-sum noise uniformly across the family while preserving the signal.

\begin{proposition}[Fixed-degree filtering separation]
\label{prop:fixed-degree-filtering}
There is a sequence of connected simple eleven-regular graphs $G_k$, $k\ge0$, with $384\cdot2^k$ vertices and diameter tending to infinity, each partitioned into two equal connected communities. Every edge has base Forman coordinate $-18$. Internal edges lie in four triangles, and matching edges between the communities lie in none. Let $P_1$ be the unit-conductance walk and $P_3$ the walk with conductance three on internal edges and one on matching edges. Write $s_k$ for the balanced community-sign vector. Within-community zero-sum noise lies in
\[
 U_k=\{z:\boldsymbol1^\top z=s_k^\top z=0\}.
\]
Then:
\begin{enumerate}
\item Every scalar real polynomial $q$ satisfying $q(P_1)s_k=s_k$ has $\|q(P_1)|_{U_k}\|_2\ge1$. The identity attains this bound.
\item The same two-hop, three-coefficient filter on every graph,
\[
 T_k=-\frac7{25}I-\frac{121}{45}P_1+\frac{341}{75}P_3P_1,
\]
preserves $s_k$ and satisfies
\[
 \|T_k|_{U_k}\|_2\le \rho:=\frac{37+58\sqrt5}{225}<\frac34.
\]
\item With cutoff $R=3$, two hops $K=2$, dropout disabled and hidden width $d\ge16$ that is a multiple of sixteen, one shared set of \model{} layer parameters realizes $T_k$ as a scalar-input local Jacobian on every $G_k$.
\end{enumerate}
\end{proposition}

\begin{proof}
We first construct a family that retains the signal--noise eigenvalue collision as it grows. A uniform spectral bound then controls every additional noise direction and yields the required filter bound. Finally, the fixed degree and curvature profile values allow a shared layer parameter setting to realize this filter at every size.

\textbf{A bounded-degree family with controlled spectrum.}
The lift theorem of \citet[Theorem~5.3 and the proof of Theorem~5.5]{marcus2015interlacing} supplies the graph family and its spectral control. Start from the $6$-dimensional hypercube $B_0=Q_6$, whose vertices are binary vectors of length $6$, adjacent when they differ in exactly $1$ coordinate. Its adjacency eigenvalues are $6-2j$, with multiplicities $\binom6j$ for $j=0,\ldots,6$. This graph is connected, $6$-regular and bipartite. Every eigenvalue other than $\pm6$ has magnitude at most $4<2\sqrt5$, so it satisfies the spectral hypothesis of the cited theorem.

\citet{marcus2015interlacing} defined the $2$-lift as replacing each vertex by $2$ copies and each edge by a perfect matching between the corresponding endpoint pairs. It retains the eigenvalues of the original graph. The cited theorem then permits a bipartite lift whose additional eigenvalues all lie in $[-2\sqrt5,2\sqrt5]$. Repeatedly choosing such lifts gives $6$-regular graphs $B_k$ with $64\cdot2^k$ vertices. The eigenvalue $4$ persists, and the eigenvalue $6$ retains multiplicity $1$ because $2\sqrt5<6$. Thus every $B_k$ remains connected.

To obtain the required edge types, let $H_k=L(B_k)$ be the line graph. A vertex of $H_k$ represents an edge of $B_k$, and vertices are adjacent when the corresponding edges share an endpoint. Since $B_k$ is simple, triangle-free and $6$-regular, $H_k$ is connected and $10$-regular, with $192\cdot2^k$ vertices. Every edge of $H_k$ lies in $4$ triangles because the remaining $4$ edges at its shared endpoint give all its common neighbors. Now set $G_k=H_k\square K_2$: take $2$ copies of $H_k$ and join corresponding vertices by a matching. The matching edges lie in $0$ triangles, so $G_k$ has the claimed size, degree and curvature profile, with the copies of $H_k$ as its communities. At degree $11$, the number of vertices within any fixed radius is bounded independently of $k$. The diverging vertex count therefore forces the diameter to diverge.

The line-graph construction also gives a uniform spectral bound. Let $A_{B_k}$ and $A_{H_k}$ denote the adjacency matrices. Define the unsigned incidence matrix $M_k$ to have rows indexed by vertices of $B_k$ and columns indexed by its edges, with entry $1$ for an incident vertex--edge pair and $0$ otherwise. Then
\[
 M_kM_k^\top=6I+A_{B_k},\qquad M_k^\top M_k=2I+A_{H_k}.
\]
The matrices $M_kM_k^\top$ and $M_k^\top M_k$ share their nonzero eigenvalues. Hence the largest eigenvalue of $A_{H_k}$ is $10$, with constant eigenvector, and all remaining eigenvalues lie in
\[
 \mathcal S=[4-2\sqrt5,4+2\sqrt5]\cup\{-2\}.
\]
The eigenvalues $0,2,4,8$ persist because $B_0$ has eigenvalues $-4,-2,0,4$. The eigenvalue $-2$ also occurs because $M_k$ has more columns than rows. We next use the eigenvalues $10$ and $8$ of $A_{H_k}$ to produce a signal--noise eigenvalue collision for the unit walk on $G_k$.

\textbf{The signal--noise eigenvalue collision for the unit walk.}
A scalar polynomial filter $q(P_1)$ multiplies every eigenvector with eigenvalue $\mu$ by $q(\mu)$ \citep[Section~4.2]{wang2022spectralpower}. We show that the community signal shares its eigenvalue with a noise direction at every size. Write $A=A_{H_k}$ and order the communities as blocks. Then
\[
 P_1=\frac1{11}\begin{pmatrix}A&I\\I&A\end{pmatrix},\qquad
 P_3=\frac1{31}\begin{pmatrix}3A&I\\I&3A\end{pmatrix}.
\]
For any nonzero eigenvector $x$ satisfying $Ax=\lambda x$ and sign $\sigma\in\{+1,-1\}$, the vector $(x,\sigma x)$ is a common eigenvector of $P_1$ and $P_3$. We call it a joint mode. Its eigenvalues for these walks are $(\lambda+\sigma)/11$ and $(3\lambda+\sigma)/31$, respectively.

The community signal $s_k=(\boldsymbol1,-\boldsymbol1)$ uses $(\lambda,\sigma)=(10,-1)$, so its $P_1$ eigenvalue is $9/11$. An eigenvector $x$ of $A$ at eigenvalue $8$ is orthogonal to constants. Repeating $x$ in both communities gives $(x,x)\in U_k$ with the same $P_1$ eigenvalue $9/11$. Signal preservation forces $q(9/11)=1$, so $q(P_1)$ also preserves this noise direction. This proves the lower bound, and $q\equiv1$ attains it.

\textbf{The curvature profile filter separates the modes uniformly.}
The triangle-conditioned walk $P_3$ distinguishes these modes: its signal and noise eigenvalues are $29/31$ and $25/31$, respectively. We must also control the filter on every other noise direction. Choosing an orthonormal eigenbasis for $A$ and normalizing the joint modes gives a common orthonormal eigenbasis for $P_1$ and $P_3$. On a mode indexed by $(\lambda,\sigma)$, the scalar multiplier of $T_k$ is
\[
 f_\sigma(\lambda)=
 \frac{9\lambda^2+(12\sigma-55)\lambda-55\sigma-60}{225}.
\]
Here $f_+$ and $f_-$ denote the cases $\sigma=+1$ and $\sigma=-1$. The signal multiplier is $f_-(10)=1$, which proves signal preservation. Every joint mode in $U_k$ has $\lambda\in\mathcal S$, so the noise operator norm is bounded by the largest $|f_\sigma(\lambda)|$ on this set. On its interval part, the convex quadratics $f_+$ and $f_-$ attain their minima at $43/18$ and $67/18$, respectively, with values $-5989/8100$ and $-4669/8100$. Their endpoint values are
\[
 f_+(4\pm2\sqrt5)=\frac{37\pm58\sqrt5}{225},\qquad
 f_-(4\pm2\sqrt5)=\frac{51\pm10\sqrt5}{225}.
\]
At $\lambda=-2$, the values are $f_+(-2)=7/225$ and $f_-(-2)=11/15$. These extrema bound the absolute value of each quadratic, giving $|f_\sigma(\lambda)|\le\rho<3/4$. The bound covers the inherited noise modes and every additional mode introduced by the lifts, so it holds uniformly throughout the family.

\textbf{A shared layer realization at every size.}
To realize the filter, first arrange that the aggregation steps use the required walks. At $R=3$, set the conductance initializer to
\[
 \log c_{ij}=\frac{\log3}{\log5}\log(1+\mathrm{cyc}_3(ij))
\]
and set the conductance-update rate to $0$. The resulting static conductances are $3$ internally and $1$ on the matching. The first-aggregate redundancy factor is $1/(1+\mathrm{cyc}_3/2)$, so conductance times redundancy is $1$ on every edge. This cancellation supplies the unit-weight first aggregate while retaining the triangle-conditioned walk for the second step. The initial log-conductances lie strictly inside the clipping interval $[-4,4]$.

We use $K=2$ hops and the displayed redundancy normalization, with conductance entering both the first aggregation and the subsequent walk. Retain LayerNorm and the update that reads both the node state and aggregate. Set the curvature-score maps to $0$. Set any direct curvature profile-to-value and curvature profile-to-message-gate maps, including their biases, to $0$ as well. Constant gates are obtained by setting their input weights to $0$ and choosing finite biases. These settings retain the native layer operations while fixing the conductance across depth.

We now embed the scalar filter in the layer's channel space. Let $u=(1,-1,0,0)$ be the common anchor state at which we take the derivative, and let $v=(0,0,1,-1)$ be the perturbation direction. Pad both vectors with $0$ entries to width $d$. Choose constant message gate $g_0\in(0,1)$ and residual-step gate $\tau_0\in(0,1)$, with value map $W_v=vv^\top/(22g_0)$. For any scalar node signal $z\in\mathbb R^{|V(G_k)|}$ and perturbation parameter $t\in\mathbb R$, set $h_i(t)=u+t z_i v$. The first aggregate is then $t(P_1z)_iv$. With $K=2$ and coefficients $-121/45$ and $341/75$, the propagated aggregate at node $i$ is $t\bigl([(-121/45)P_1+(341/75)P_3P_1]z\bigr)_iv$. Apply the LayerNorm and GELU construction of Appendix~\ref{app:warmup-jacobian}, which uses $1$ active GELU unit. With residual coefficient $\alpha=-7/25$, this gives
\[
 h_i^{\rm next}(0)=u,\qquad
 \left.\frac{d}{dt}h_i^{\rm next}(t)\right|_{t=0}=(T_kz)_iv.
\]
The parameter choices depend only on the fixed degree, curvature profile values and hidden width. Their independence of $k$ and of $z$ gives a shared local realization for the entire family.
\end{proof}

\textbf{The obstruction persists with the structural normalizer.}
The same family permits a unit-conductance comparison that retains the $R=3$ redundancy rule at any subsequent propagation range. Under unit conductance, this rule gives weight $1/3$ internally and $1$ on the matching, with row sum $13/3$. Thus, with $A=A_{H_k}$, the row-normalized first aggregate is
\[
 Q=\frac1{13}\begin{pmatrix}A&3I\\3I&A\end{pmatrix},
\]
and the subsequent walk is $P_1$. For a residual coefficient $a\in\mathbb R$ and a real polynomial $r$, the resulting scalar filters have the form
\[
 F=aI+Qr(P_1),\qquad a\in\mathbb R,\quad r\in\mathbb R[x].
\]
Allowing any polynomial $r$ permits any number of unit-walk steps after the first aggregate. Write $r_1=r(1/11)$ and $r_9=r(9/11)$. The scalar multiplier of $F$ on the community signal is $g_s=a+7r_9/13$. The noise modes $(\lambda,\sigma)=(0,+1),(2,-1),(8,+1)$ occur at every size and have respective multipliers
\[
 g_0=a+\frac3{13}r_1,\qquad
 g_2=a-\frac1{13}r_1,\qquad
 g_8=a+\frac{11}{13}r_9.
\]
They satisfy the convex identity
\[
 g_s=\frac{g_0+3g_2+7g_8}{11}.
\]
The coefficients $1/11,3/11,7/11$ are nonnegative and sum to $1$. Therefore $Fs_k=s_k$ gives $g_s=1$ and forces at least one of these noise multipliers to be at least $1$. It follows that $\|F|_{U_k}\|_2\ge1$, and the identity attains this bound. This control uses the same supplied curvature profile and redundancy rule as the triangle-conditioned construction. The bound holds for every choice of scalar coefficients and propagation range within the stated class.

\par}

\section{Proofs for the Architecture and Labeled-\WL{} Bound}
\label{app:wl-proof}

We compare the implemented layer with refinement on the labels it receives.
The upper bound tracks which labeled neighborhoods determine a neural
state. The attainment construction then shows how to preserve the
distinctions in those neighborhoods through the layer's normalization and
residual operations.

{
{Let $\lambda_{ij}$ be a supplied symmetric edge label that is preserved
by graph isomorphisms and unchanged when we add a disjoint component.}
Exact curvature profiles satisfy these conditions. Starting from node labels
$x_i$, set $z_i^0=x_i$. Using an encoding HASH that assigns different colors
to different arguments, define the color after $t+1$ rounds by
\begin{equation}
 z_i^{t+1}=\operatorname{HASH}\!\left(
 z_i^t,\multiset{(\lambda_{ij},z_j^t):j\in N(i)}\right).
 \label{eq:labeled-wl}
\end{equation}
We compute colors jointly across the compared graphs so that their stable-color
histograms form comparable graph signatures. For symmetric-degree
aggregation, we include degree in the initial labels when stating
finite-round bounds, without changing stable separation.

\begin{theorem}[Formal version of Theorem~\ref{thm:riccimp-wl}]
\label{thm:riccimp-wl-formal}
Fix $K\ge1$.
\begin{enumerate}
    \item For every shared deterministic-inference \model{} parameterization,
    $h_i^L$ is determined by
    the color of $i$ after at most $LK$ rounds of
    $\lambda$-labeled 1-\WL.  Hence stably $\lambda$-\WL-equivalent graphs
    receive identical outputs under any invariant function of the node-state
    multiset.
    \item Let $\mathcal C$ be any fixed finite collection of finitely labeled
    graphs, and let $T_{\mathcal C}$ be the stabilization round of
    $\lambda$-labeled 1-\WL{} on their disjoint union.  For every
    $L\ge T_{\mathcal C}$, some finite-width $L$-layer \model{} subfamily with
    sum aggregation, dropout disabled, and an injective finite-domain graph
    readout attains every stable distinction on $\mathcal C$,
    {provided the architecture receives one shared injective encoding of
    the supplied edge labels.} The attaining parameters may depend on $\mathcal C$.
\end{enumerate}
Thus the architecture family and $\lambda$-labeled 1-\WL{} have the same
stable graph-separation power on a fixed finite domain.
\end{theorem}

The attainment construction shows that the implemented operations need not
erase the distinctions available from the supplied labels.
It establishes existence on a fixed finite domain. However, mean or symmetric
normalization, generic trained parameters, and the {implemented non-injective
graph readout} remain outside its scope.
}

Before proving the refinement comparison, we verify the symmetries and
propagation range used by the argument. The following proposition also
distinguishes the positive walk operator from the signed filter built from it.

\begin{proposition}[Equivariance, reach, and positive geometry]
\label{prop:architecture}
Assume symmetric edge labels, both stored edge orientations, and evaluation
with dropout disabled.  A
\model{} layer is permutation equivariant, and all conductances are positive and
symmetric {in exact arithmetic}.  Every post-update learned-flow conductance $c^{\ell+1}$ lies in
$[e^{-B},e^B]$, whereas the unclipped initialization $c^0$, also used by the
{unclipped static variant,} has no such uniform bound without an additional
assumption on $A_0\phi+b_0$. {The bounded-static variant projects
$\log c^0$ into $[-B,B]$ and keeps it fixed.} For the exact weighted-degree operator, on each component containing an
edge $P_c$ is reversible with stationary mass proportional to weighted degree. Isolates
follow the zero-row convention above.  One layer depends on at most $K$
labeled graph hops, and $L$ layers on at most $LK$ hops.
\end{proposition}

The deterministic statement extends to each dropout realization if the
masks are permuted along with the vertices. This gives the same equivariance
identity for each realization. The reversibility statement requires exact
weighted-degree division and applies to the positive-degree blocks of
$P_c$. It does not extend to the signed polynomial in
Eq.~\eqref{eq:polynomial}. We can retain directed task attributes provided
we keep them outside the conductance inputs.

\begin{proof}[Proof of Proposition~\ref{prop:architecture}]
We prove equivariance by checking the shared operations, then verify
conductance positivity and the propagation bound. At deterministic
evaluation, a vertex permutation acts on node tensors by
rows and on directed edge tensors by the induced edge permutation. Shared
linear maps, endpoint sums, and absolute differences commute with this
action, while scatter sum, mean, minimum, and maximum are invariant to
edge order.  The score,
conductance, message aggregate, polynomial, and node update therefore commute
with the vertex permutation.

If $\lambda_{ij}=\lambda_{ji}$ and the previous conductance is symmetric,
Eqs.~\eqref{eq:c0}--\eqref{eq:conductance} give the same score and update in
both orientations.  Exponentiation makes the initialization positive, with no uniform upper
bound because Eq.~\eqref{eq:c0} is unclipped. Learned flow then clips each
post-update log-conductance in Eq.~\eqref{eq:conductance}, giving
$e^{-B}\le c_{ij}^{\ell+1}\le e^B$. Static flow retains the positive,
{symmetric $c^0$, with the same bound when we apply the static projection.

To verify reversibility for the exact operator, let $C$ denote the weighted adjacency matrix of
one conductance channel and let $D_c$ be its diagonal matrix of weighted
degrees. On a component containing an edge, $C$ is symmetric and positive
on $E$, so $P_c=D_c^{-1}C$ obeys}
detailed balance with $\pi_i=D_{c,i}/\sum_vD_{c,v}$, where the sum is over
that component.  Isolates follow the stated zero-row and zero-summary
conventions.

Finally, Equation~\eqref{eq:first-aggregate} travels one edge, and each of
the $K-1$ subsequent applications of $P_c$ travels at most one more.
Induction over layers gives the $LK$ support bound.
\end{proof}

To attain labeled refinement, a sum must retain multiplicities of the joint
edge-label and neighbor-color multiset.  The next lemma constructs weights
that prevent collisions on the finitely many multisets under consideration.

\begin{lemma}[Finite exponential-moment encoding]
\label{lem:moment}
{Let $\Lambda\subset\R^p$ be finite, let $n:\Lambda\to\R_{>0}$ be fixed, and
let $\mathcal M\subset\N_0^\Lambda$ be a finite set of multiplicity vectors,
where $\N_0$ denotes the nonnegative integers.}
For almost every $w\in\R^p$, the map
\[
 m\longmapsto\sum_{\lambda\in\Lambda}
 m_\lambda n(\lambda)e^{w^\top\lambda}
\]
is injective on $\mathcal M$.
Moreover, an admissible $w$ exists in every prescribed nonempty open ball in
$\R^p$.
\end{lemma}

\begin{proof}
We rule out collisions by showing that the encodings of each distinct pair
of multiplicity vectors coincide only on a measure-zero set of weights.
For distinct $m,m'\in\mathcal M$, their difference defines the real-analytic
function
$f_{m,m'}(w)=\sum_\lambda(m_\lambda-m'_\lambda)
n(\lambda)e^{w^\top\lambda}$.  To verify linear independence of the distinct exponentials, choose a
direction $u$ for which the numbers $u^\top\lambda$ are distinct and send
the scalar $t$ in $w=tu$ to infinity. The term with largest exponent and
nonzero coefficient then cannot cancel.  Thus $f_{m,m'}$ is not identically zero,
and its zero set has Lebesgue measure zero.  A finite union over pairs in
$\mathcal M$ still has measure zero and therefore cannot contain a nonempty
open ball.
\end{proof}

The moment encoding recovers the refinement multiset.  To implement the
resulting finite update table with the stated encoder and residual block, we
also need a width bound that does not grow with the ambient input dimension.

\begin{lemma}[Exact finite-set GELU interpolation]
\label{lem:finite-gelu}
Let $x_1,\ldots,x_M\in\R^a$ be distinct, with $M\ge1$, and let
$y_1,\ldots,y_M\in\R^b$ be arbitrary targets.  An affine--GELU--linear network
with $M$ hidden units maps each $x_i$ exactly to $y_i$.  The hidden-unit bound
is independent of $a$ and $b$.
\end{lemma}

\begin{proof}
We first construct an invertible table of hidden-unit values, and the output map
then solves a finite linear system.  Choose a vector $v\in\R^a$ whose
projections $t_i=v^\top x_i$ are distinct, and reorder them increasingly.
Choose thresholds $s_1<t_1$ and $s_j\in(t_{j-1},t_j)$ for $2\le j\le M$.
The matrix $A_{ij}=(t_i-s_j)_+$ is lower triangular with positive diagonal,
so it is invertible.  Write $\Phi$ for the standard normal distribution
function, so $\operatorname{GELU}(t)=t\Phi(t)$.  For a scale $c>0$, define
\[
 A^{(c)}_{ij}
 =c^{-1}\operatorname{GELU}\!\left(c(t_i-s_j)\right).
\]
As $c\to\infty$, this matrix converges entrywise to $A$.  Continuity of the
determinant gives a finite $c$ for which $A^{(c)}$ is invertible.  Solve
$A^{(c)}W=Y$, where row $i$ of $Y$ is $y_i^\top$.  The hidden affine maps
$x\mapsto c(v^\top x-s_j)$ followed by GELU and output weights $c^{-1}W$
then interpolate all targets exactly.
\end{proof}

\begin{proof}[{Proof of Theorem~\ref{thm:riccimp-wl-formal}}]
\emph{Upper bound.}
We track the refinement rounds needed to determine each neural state.
The displayed redundancy rule, sum aggregation, and mean aggregation use
supplied labels and incident multiplicities.  The optional symmetric-degree
normalizer additionally uses neighboring degrees, so for that variant the
finite-round and radius bounds start from $z_i^0=(x_i,d_i)$.  Degree is
already determined after one ordinary refinement round, so this convention
does not change stable graph separation.  The attaining subfamily below uses
sum aggregation and needs no such augmentation.

Run labeled refinement on the disjoint union of the compared graphs.  At
initialization, the encoder output is a shared function of $x_i$ and hence of
$z_i^0$.  Suppose the incoming node state is determined by a labeled-\WL{}
color at round $t$, and the carried edge state by the two endpoint colors and
$\lambda_{ij}$.  Equations~\eqref{eq:score}--\eqref{eq:first-aggregate} are
shared functions of the self color and the multiset of labeled neighbor
colors, so the first aggregate is determined after one further refinement
round.  Each multiplication by $P_c$ is another labeled neighbor aggregation
and costs at most one further round.  The incident score statistics and
residual update are shared functions of the same data.  One neural layer is therefore determined by at most $K$ more refinement
rounds, giving the $LK$ bound by induction. Since an invariant readout sees
the same node-state multiset on graphs with equal stable color histograms,
it cannot separate them.

\emph{Attainment on a fixed finite collection.}
We encode colors with fixed anchor coordinates, recover neighbor multisets
by exponential moments, and use finite-set interpolation to realize each
refinement update. The anchors will make LayerNorm injective on the cases
that occur in the collection.

Only finitely many edge labels, refinement colors, degrees, and neighbor
multiplicity vectors occur through $T_{\mathcal C}$.  Let
$S=\sum_{G\in\mathcal C}|V(G)|$ be the total number of vertices. When
$S=0$ there is nothing to prove. Otherwise, each round has at most $S$
colors and at most $S$ distinct node-update cases.  Choose $d\ge S+2$ to be a multiple of $Q$, and encode
color $b$ at each round by $u_b=(0,1,e_b,0,\ldots)\in\R^d$, reusing the
$S$-coordinate color block across rounds.  We keep the first two coordinates fixed as anchors and use
Lemma~\ref{lem:finite-gelu} to implement the initial-label encoding with at
most $S\le d$ hidden units, setting unused output weights to zero.  The same bound fits every later update into the implemented
hidden width $2d$.

To implement one refinement round per layer, use $K=1$ behavior inside the chosen $K$ family by setting $\gamma_0=1$ and
$\gamma_q=0$ for $q>0$.  Disable dropout, set $\epsilon=0$, use sum
aggregation, and set the message and step gates to constants
$g_0\ne0$ and $\alpha\in(0,1)$.  Let
$\widetilde\lambda=\phi(\lambda)$ under a single shared injective transform.
Its image $\widetilde\Lambda$ is finite.  For sum aggregation the redundancy multiplier is
$n(\widetilde\lambda)\equiv1$.  Apply
Lemma~\ref{lem:moment} to the union of all multiplicity sets needed across
rounds and colors with this $n$.  Choose its $w$ in a sufficiently small open ball that
$|w^\top\widetilde\lambda|<B$ for every
$\widetilde\lambda\in\widetilde\Lambda$.  Repeat $w$ across conductance
channels and set $b_0=0$.  This choice keeps the clip inactive, so
$c_{ij}=\exp(w^\top\widetilde\lambda_{ij})$ throughout.

These conductances encode edge-label multiplicities. To keep the neighbor
colors distinct as well, at each round we choose the finitely many current color codes to be linearly
independent.  Allocate one value coordinate for each of them, and choose
$W_vu_b=g_0^{-1}e_b$.  Node $i$ then receives
\[
 a_i^{(b)}=\sum_{\widetilde\lambda\in\widetilde\Lambda}
 m_i(\widetilde\lambda,b)n(\widetilde\lambda)
 e^{w^\top\widetilde\lambda},
\]
where $m_i(\widetilde\lambda,b)$ counts neighbors of color $b$ joined by the
corresponding original label.  The vector over $b$ therefore determines the
joint multiset $\multiset{(\lambda_{ij},z_j)}$.

The aggregate now determines the refinement multiset. To preserve it
through normalization and the residual update, set the
LayerNorm affine scale and shift to one and zero.  If
$\operatorname{LN}(x)=\operatorname{LN}(y)$, then
$y=ax+\beta\mathbf1$ for some $a>0$.  For
$x=[u_b;a_i]$ and $y=[u_{b'};a_{i'}]$, the two anchored coordinates force
$\beta=0$ and $a=1$.  Hence LayerNorm is injective on the finite set of update
cases.  For a case whose incoming and next colors are $b$ and $b'$, use
Lemma~\ref{lem:finite-gelu} to prescribe the MLP output
$\alpha^{-1}(u_{b'}-u_b)$.  The residual update then equals $u_{b'}$ exactly.
The first two target coordinates vanish, so we can set their output weights
to zero.  Induction preserves the anchored, linearly independent color codes.

The remaining task is to recover the graph's stable color histogram.
After $T_{\mathcal C}$ layers, any extra layers use zero increments.  The final
LayerNorm is injective on these codes by the same argument.  Another
finite-domain map sends each resulting color code to a basis vector, and a
sum readout records its multiplicity.  This separates every pair of distinct
stable graph histograms on $\mathcal C$.
\end{proof}

\begin{remark}[Why the lower bound is restricted]
The construction succeeds because it preserves multiplicities, which mean or symmetric
normalization can discard. A fixed positive label-only multiplier can be
absorbed into $n(\lambda)$ in Lemma~\ref{lem:moment}, whereas arbitrary
reweighting may destroy injectivity. The result therefore establishes
representability by the stated subfamily. Whether gradient training finds
these constructed parameters, however, remains a separate question.
\end{remark}

\section{Proof of the Curvature-Profile Hierarchy and Incomparability}
\label{app:hierarchy-proof}

We now hold the propagation rule fixed and vary the supplied curvature profile. The
proof has two stages: isolate the role of the degree-derived coordinate,
then show how longer simple-cycle counts create new distinctions. The
incomparability argument uses those counts in one direction and component
structure in the other.

\begin{figure}[!htb]
    \centering
    \begin{tikzpicture}[
  x=1cm,y=1cm,
  witness vertex/.style={circle,fill=blue!58!black,draw=white,line width=.55pt,
    minimum size=4.8pt,inner sep=0pt},
  witness edge/.style={draw=blue!35!black,line width=1.05pt},
  witness title/.style={font=\sffamily\small\bfseries,text=black!82},
  witness text/.style={font=\sffamily\scriptsize,text=black!78,align=left},
  witness arrow/.style={-{Latex[length=1.7mm]},draw=black!45,line width=.7pt}
]
\useasboundingbox (0,0) rectangle (13.3,2.65);

\path[fill=blue!3,rounded corners=3pt] (0,.06) rectangle (3.16,2.59);
\path[fill=blue!3,rounded corners=3pt] (3.38,.06) rectangle (6.54,2.59);
\node[witness title] at (1.58,2.30) {Two triangles: $2C_3$};
\node[witness title] at (4.96,2.30) {One cycle: $C_6$};

\coordinate (ta) at (.79,1.88);
\coordinate (tb) at (.25,.94);
\coordinate (tc) at (1.33,.94);
\coordinate (td) at (2.36,1.88);
\coordinate (te) at (1.82,.94);
\coordinate (tf) at (2.90,.94);
\draw[witness edge] (ta)--(tb)--(tc)--cycle;
\draw[witness edge] (td)--(te)--(tf)--cycle;
\foreach \v in {ta,tb,tc,td,te,tf}{\node[witness vertex] at (\v) {};}

\foreach \a/\v in {0/ha,60/hb,120/hc,180/hd,240/he,300/hf}{
  \coordinate (\v) at ({4.96+.69*cos(\a)},{1.40+.69*sin(\a)});
}
\draw[witness edge] (ha)--(hb)--(hc)--(hd)--(he)--(hf)--cycle;
\foreach \v in {ha,hb,hc,hd,he,hf}{\node[witness vertex] at (\v) {};}

\node[rounded corners=2pt,fill=teal!10,text=teal!65!black,
  font=\sffamily\scriptsize,inner xsep=7pt,inner ysep=3pt]
  at (1.58,.35) {Every edge: $\cyclecount{3}(e)=1$};
\node[rounded corners=2pt,fill=orange!12,text=orange!55!black,
  font=\sffamily\scriptsize,inner xsep=7pt,inner ysep=3pt]
  at (4.96,.35) {Every edge: $\cyclecount{3}(e)=0$};

\draw[black!16,line width=.5pt] (6.87,.21)--(6.87,2.43);
\node[witness text,anchor=west] at (7.14,2.25)
  {Six nodes, equal features, degree two.};
\node[witness text,anchor=west,text=blue!58!black,font=\sffamily\scriptsize\bfseries]
  at (7.14,1.73) {Ordinary 1-WL};
\draw[witness arrow] (9.94,1.73)--(10.42,1.73);
\node[witness text,anchor=west] at (10.53,1.73) {same signature};
\node[witness text,anchor=west,text=teal!65!black,font=\sffamily\scriptsize\bfseries]
  at (7.14,1.22) {Add edge counts $\cyclecount{3}$};
\draw[witness arrow] (9.94,1.22)--(10.42,1.22);
\node[witness text,anchor=west] at (10.53,1.22) {different labels};
\node[witness text,anchor=west,font=\sffamily\scriptsize\bfseries]
  at (7.14,.70) {Curvature profile-labeled 1-WL separates.};
\node[witness text,anchor=west,font=\sffamily\fontsize{7}{8}\selectfont]
  at (7.14,.25) {Supplied counts add the distinguishing information.};
\end{tikzpicture}
    \caption{A worked example of the strict curvature profile hierarchy, $R=2\to3$.
    Both graphs have six identically featured vertices of degree two, so
    ordinary 1-\WL{} and the {base Forman} curvature profile give the same stable
    signature.  Every edge has triangle count one in $2C_3$ and zero in $C_6$,
    so adding $\cyclecount{3}$ to the supplied curvature profile separates the graphs in one labeled
    refinement step.}
    \label{fig:profile-separation}
\end{figure}
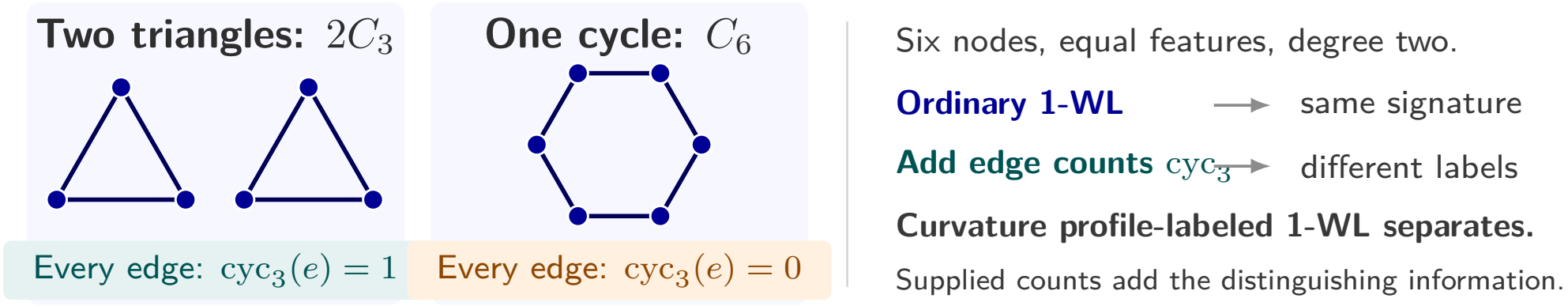

The base case requires separating information already available to stable
refinement from the new cycle coordinates. The next lemma shows that the
{base Forman} coordinate belongs to the former category.

\begin{lemma}[{Base Forman} labels and stable refinement]
\label{lem:forman-base}
Let $\beta$ be any fixed symmetric edge labeling of finite simple graphs,
let $x$ be their initial vertex labels, and let $F(ij)=4-d_i-d_j$.
Stable $\beta$-labeled 1-\WL{} and stable $(\beta,F)$-labeled 1-\WL{},
both starting from $x$, have the same graph-separation power.
In particular, for every $R\ge2$, adding $F$ to the edge cycle counts
$(\cyclecount{3},\ldots,\cyclecount{R})$ leaves stable separation unchanged. At $R=2$, the
cycle tuple is empty and both rules have ordinary 1-\WL{} power.
\end{lemma}

\begin{proof}
We compare the two refinements in both directions. Projection onto $\beta$
shows that augmented refinement is at least as strong. To prove the
converse, compute a common stable $\beta$-coloring $q$
on the disjoint union of the compared graphs. Each color $q_i$ determines
$d_i$ and the multiset of pairs $(\beta_{ij},q_j)$. The endpoint colors
therefore determine $F(ij)$, so $q_i$ also determines the multiset of
$((\beta_{ij},F(ij)),q_j)$. Thus $q$ is stable under the augmented rule
and refines the initial labels. Inductively, every augmented color is a
function of $q$. Equal stable $\beta$-color histograms consequently give
equal augmented histograms, proving the converse.
\end{proof}

{The lemma shows that stable refinement already recovers the information in the base Forman coordinate, which is not surprising since base Forman only contains degree information. We still elect to supply this coordinate explicitly for completeness since it is still used in the computation of the enhanced Forman curvature. Empirically it may still affect finite-round refinement, finite-depth networks and optimization. We now turn to the cycle coordinates and show that increasing their cutoff strictly strengthens the graph-separation power of stable refinement.}

\begin{proof}[Proof of Theorem~\ref{thm:hierarchy}]
We prove nesting by projection and strictness by a pair whose first
distinguishing coordinate appears at the next cutoff.
Lemma~\ref{lem:forman-base} gives the base case.  Projection from
$\Profile_{R+1}$ to $\Profile_R$ gives nesting.  For strictness set
$m=R+1$, let $G=2C_m$, and let $H=C_{2m}$.  Both have $2m$ vertices,
degree two, and no cycles of orders $3,\ldots,R$, so all
$\Profile_R$ edge labels are identical and both stable graph signatures are
uniform.  Every edge of $G$ has $\cyclecount{m}=1$, whereas every edge of $H$ has
$\cyclecount{m}=0$.  The first $\Profile_{R+1}$-labeled update separates them.
\end{proof}

\textbf{{Cycle information and tuple refinement are complementary.}} We next compare the cycle hierarchy with higher-dimensional \WL{}, which
tracks tuples of vertices. Coordinate-wise $d$-\WL{} updates tuple
coordinates separately, whereas {the correlated folklore
Weisfeiler--Leman test ($k$-\FWL{})} aggregates coordinate replacements
jointly and has the separation power of coordinate-wise $(k+1)$-\WL{}
\citep{feng2023folklore}. The following sufficient cycle-length threshold
establishes that neither approach subsumes the other.

\begin{samepage}
\begin{theorem}[Incomparability with fixed-dimensional \WL]
\label{prop:incomparability}
For each integer $k\ge2$, let $\cyclecutoff{k}=(k+2)^2/2$ if $k$ is even and
$\cyclecutoff{k}=\binom{k+2}{2}$ if $k$ is odd.
For every $R\ge\cyclecutoff{k}$, exact $\Profile_R$-labeled 1-\WL{} and
coordinate-wise $(k+1)$-\WL{} are incomparable on finite unlabeled simple
graphs. Each distinguishes a graph pair that the other does not.
Equivalently, the incomparability holds with correlated $k$-\FWL{}.
\end{theorem}
\end{samepage}

\textbf{Comparison with cycle-based refinement.}
The rooted homomorphism counts of \citet{barcelo2021local} allow repeated
vertices, and for cycle patterns their hierarchy stays bounded by correlated
2-\FWL{} (coordinate-wise 3-\WL). For simple cycles, even global totals distinguish pairs that fixed-dimensional
\WL{} misses once the length is large enough \citep{neuen2024homomorphism}. Our
edge-rooted counts additionally retain where cycles occur, making that
information available for propagation.

Loopy \WL{} also exhibits incomparability with fixed-dimensional \WL{} as its
path cutoff grows \citep{paolino2024loopy}. Our forward direction adapts its
Euler-tour argument to labels fixed before refinement, without aggregating
paths during refinement. For the reverse direction, tuple refinement detects
component structure that edge-labeled message passing can miss. Together
with Theorem~\ref{thm:riccimp-wl}, these comparisons characterize the
architecture's distinguishing power under the stated attainment conditions
(Appendices~\ref{app:cycle-count-conventions} and~\ref{app:hierarchy-proof}).
{The reverse separation holds at every order, including the implemented
$R=6$, because tuple refinement distinguishes $2C_{R+1}$ from
$C_{2(R+1)}$ while order-$R$ curvature profiles cannot. The forward argument requires
$R\ge\cyclecutoff{k}$, so its first threshold $\cyclecutoff{2}=8$ exceeds $R=6$.
Thus the strict hierarchy of Theorem~\ref{thm:hierarchy} applies at the
implemented orders, whereas this incomparability guarantee does not.}

To compare the curvature profile hierarchy with higher-order refinement, we first
fix the tuple-update convention. We call the joint-replacement tuple rule correlated $k$-\FWL{} and the
separate-coordinate rule coordinate-wise $k$-\WL.  For $k\ge2$, correlated
$k$-\FWL{} has the graph-separation power of coordinate-wise
$(k+1)$-\WL{} \citep{feng2023folklore}.  Neuen calls the joint-replacement
rule $k$-\WL. In our notation, his characterization says that the subgraph
count of $F$ is invariant under correlated $k$-\FWL{} exactly when the maximum
treewidth among edge-surjective homomorphic images of $F$ is at most $k$
\citep{neuen2024homomorphism}. This criterion lets us construct cycle counts
that a fixed-dimensional refinement cannot determine.

To prove Theorem~\ref{prop:incomparability}, we use the cycle-order threshold
$\cyclecutoff{k}$ above to find a pair that cycle counts separate and
correlated $k$-\FWL{} misses. For the reverse direction, component structure
separates a pair missed by the curvature profile. This argument supplies
a sufficient threshold and leaves the smallest possible cycle order open.

\begin{proof}[Proof of Theorem~\ref{prop:incomparability}]
For the forward separation, we construct a cycle with a clique as a
homomorphic image, then apply the subgraph-count criterion.
Fix $k\ge2$ and put $n=k+2$.  If $n$ is odd, an Euler tour of $K_n$ has
length $\binom n2$. If $n$ is even, duplicate a perfect matching before taking
the Euler tour, producing length $n^2/2$.  In both cases the resulting closed
walk gives a vertex- and edge-surjective homomorphism from $C_{\cyclecutoff{k}}$ onto
$K_n$.  Hence the hereditary treewidth of $C_{\cyclecutoff{k}}$ is at least
$\operatorname{tw}(K_n)=k+1$.

Since $\operatorname{tw}(K_n)=k+1>k$, Neuen's characterization supplies
graphs $G_k,H_k$ that correlated $k$-\FWL{} cannot
distinguish but that have different numbers of $C_{\cyclecutoff{k}}$ subgraphs.  If
$R\ge\cyclecutoff{k}$, the first curvature profile-labeled update
records the multiset of incident $\cyclecount{\cyclecutoff{k}}(e)$ values.  Summing over node
colors determines
\[
 \sum_{v\in V}\sum_{e\ni v}\cyclecount{\cyclecutoff{k}}(e)
 =2\cyclecutoff{k}\,\#C_{\cyclecutoff{k}}(G),
\]
so curvature profile-labeled 1-\WL{} distinguishes $G_k,H_k$.

For the reverse direction, component structure supplies the witness.
Set $m=R+1$ and again compare $2C_m$ with
$C_{2m}$.  Their $\Profile_R$ labels and vertex histograms agree.  Correlated
2-\FWL{} detects component structure. {Let $A$ be the adjacency matrix
and $I$ the identity matrix, and set $B=I+A$. After} $t$ pair-refinement
rounds the pair color determines $(B^{2^t})_{uv}$ by induction through matrix
multiplication.  For $2^t\ge2m-1$, positivity of this entry is equivalent to
$u,v$ lying in the same component.  The two graphs have respectively
$2m^2$ and $4m^2$ ordered within-component pairs.  Thus 2-\FWL, and hence
$k$-\FWL, separates them.  Translating $k$-\FWL{} to coordinate-wise
$(k+1)$-\WL{} gives the stated $d=k+1$ form.
\end{proof}

The two directions identify different information: the first witness uses
simple-cycle totals beyond the comparator's counting power, while the
second uses connectivity that the fixed curvature profile refinement misses. Their
combination proves incomparability, with the cutoff chosen for the
specified refinement dimension.

\subsection{Fixed-cutoff limitations and an exact connected example}\label{app:revision-limits}
More propagation cannot always compensate for a fixed curvature profile cutoff. For instance, with constant node inputs and identical native edge labels, degree-two cycles longer than $R$ have identical local curvature profiles. Equal-order disjoint unions therefore give graph-level limitations. To show that disconnectedness is not responsible for this obstruction, we construct a connected pair at the implemented $R=6$.

We construct the pair as two lifts of one base graph. Let $B$ be the graph on $\mathbb Z_{24}$ with cycle edges $\{i,i+1\}$ and chord edges $\{i,i+a_i\}$, with indices modulo 24 and $a_i=(12,7,-7)_{i\bmod 3}$, repeated eight times. Duplicate undirected edges are included once. Order its 36 edges lexicographically by their smaller then larger endpoint. For each bit vector below, replace base edge $\{u,v\}$ by $\{(u,b),(v,b\oplus s_{uv})\}$ for $b\in\{0,1\}$. The two sign vectors, in that edge order, are
\[s^{(1)}=\texttt{100000110010110101}\,\texttt{000100010011001111}.\]
\[s^{(2)}=\texttt{001111110110101010}\,\texttt{101010011001010101}.\]
Both lifts are connected cubic graphs with 48 vertices, 72 edges and girth seven, but their global cycle structure differs. Their adjacency matrices satisfy $\operatorname{tr}(A_1^7)=560$ and $\operatorname{tr}(A_2^7)=448$, certifying nonisomorphism. Every supplied edge curvature profile is $(-2,0,0,0,0)$, its transformed value is $(-\log3,0,0,0,0)$, the redundancy vector is zero and the endpoint degrees are $(3,3)$. The production $R=6$ curvature profile computation and an independent exact cycle enumerator agree edge by edge. Thus the supplied curvature profiles omit the distinction certified by the trace values.

This omitted distinction remains inaccessible to supplied-label refinement. With constant node inputs, edge-labeled 1-WL keeps all 48 vertices in one common color because every vertex receives three identical labeled messages at every round. Any architecture bounded by this refinement, including RicciMP under the theorem's assumptions, therefore leaves the pair indistinguishable at every depth and propagation order. Distinguishing node inputs, extra positional encodings or stronger graph tests can change the premises. The construction establishes a finite representational limitation, independently of training behavior or computational scale.

The construction separates structural resolution from propagation range. Increasing $R$ supplies longer-cycle counts at greater enumeration cost. Approximate preprocessing could estimate the counts. However, its error would require separate analysis. The current results include neither larger-cutoff production experiments nor guarantees for dynamic or infinite graphs. The hierarchy concerns a family of finite-graph encodings, and its first stated higher-order-WL threshold is $R=8$, beyond the implemented $R=6$ experiments. That threshold describes an expressivity comparison. The connected example identifies a limitation of the implemented cutoff.

\FloatBarrier
\section{Complementary Benchmark Protocols}
\label{app:experiments}

The complementary benchmarks test structural inputs across node classification,
graph classification, cycle order, algorithmic prediction, and community recovery. The protocols below
specify the comparisons in Section~\ref{sec:experiments}, including what each
study holds fixed and how it measures uncertainty. The molecular/LRGB, denoising and ECHO studies are organized separately in
Appendices~\ref{app:h200}, \ref{app:denoising} and~\ref{app:echo-propagation}.
We do not pool studies with different protocols.

The datasets test structural features across several prediction settings:
molecular property prediction (ZINC), long-range
image-region labeling and peptide prediction (PascalVOC-SP, Peptides-func,
Peptides-struct) \citep{dwivedi2023benchmarking,dwivedi2022lrgb},
node classification (Cora, CiteSeer, Roman-empire, and the filtered
Chameleon and Squirrel variants),
and graph classification (MUTAG, ENZYMES, PROTEINS, IMDB-BINARY).
The task-specific split and preprocessing rules are specified in
Appendices~\ref{app:experiments} and~\ref{app:h200}.
Synthetic experiments use planted-community graphs for community recovery
and structured graphs with noisy signals for denoising and topology transfer.
Their generators and evaluation protocols are described in
Appendices~\ref{app:exp-community} and~\ref{app:h200-warmup}.

\subsection{Shared implementation}
\label{app:exp-common}

\textbf{{Preprocessing and training.}} We compute each curvature profile once and
reuse it across training runs. {Triangle and four-cycle counts use sparse
matrix algebra, switching to exact local adjacency routines above the
sparse-work threshold,} whereas five- and six-cycle counts use simple-path
enumeration. Counts are cached per undirected edge and shared across both
orientations. We use $R=6$ subject to the work limit below, or $R=4$ for
community recovery. Curvature profile columns are standardized without labels, using
training edges on inductive tasks and all edges on transductive graphs.

Training uses AdamW \citep{loshchilov2019adamw} and gradient clipping at norm 5.
{Unless a cosine schedule \citep{loshchilov2017sgdr} or the community rule below is specified,} a
plateau scheduler halves the learning rate after one quarter of the
early-stopping patience without validation-loss improvement.
{Except for community recovery below, checkpoints maximize the validation
metric (minimize MAE),} with validation loss breaking ties. We evaluate the
selected checkpoint on the test set.

{
\textbf{Random seeds.} The seed conventions specify which sources of variation
are shared across comparisons. Cora and CiteSeer \citep{sen2008collective} use split and initialization
seeds $0,\ldots,4$.
TU uses repeat seeds $s=0,\ldots,9$ and fold indices $f=0,\ldots,9$.
For these repeats, stratified fold allocation uses random state $s$, and
initialization uses $1000s+f$.
For planted-community recovery, graph seeds are $0,\ldots,9$ for training,
$10000,\ldots,10004$ for validation, and $20000,\ldots,20019$ for testing.
The feature seed equals the graph seed, with separate deterministic streams
for topology, features, and vertex permutations in the supplied generator.
Neural initialization seeds are $0,1,2$. The classical methods use seed $0$.
Both width and parameter-budget panels share graph draws and initialization seeds.

\textbf{Software dependencies.} Runs use PyTorch \citep{paszke2019pytorch} 2.5.1, CUDA 12.4, and
PyTorch Geometric \citep{fey2019geometric} 2.7.0. The recorded H200 training environment also used
NumPy \citep{harris2020numpy} 2.2.6, SciPy \citep{virtanen2020scipy} 1.15.3, scikit-learn \citep{pedregosa2011sklearn} 1.5.2, TorchMetrics \citep{detlefsen2022torchmetrics} 1.6.1,
PyTorch Lightning \citep{falcon2019lightning} 2.5.0.post0, \texttt{torch\_scatter} \citep{fey2023torchscatter} 2.1.2
(the PyTorch 2.5/CUDA 12.4 build), Open Graph Benchmark (OGB) \citep{hu2020ogb} 1.3.6, YACS \citep{girshick2020yacs} 0.1.8, Numba \citep{lam2015numba} 0.67.0, POT \citep{flamary2021pot} 0.9.7, and pandas \citep{mckinney2010pandas} 2.3.3.

{\textbf{Implementation.} The research code covers preprocessing, node and graph experiments, reference GPS/GatedGCN and matched GSN-e adapters, planted-community experiments, denoising, and statistical aggregation. Experiments use the settings documented in these appendices. The implementation has not been publicly released.}
}

\textbf{{Backbone conventions.}} Backbone definitions differ between the
complementary studies and the main LRGB comparison. The node/TU GPS baseline
uses GINE, four-head Performer attention \citep{choromanski2021performers},
and no positional encoding. Appendix~\ref{app:h200-protocol} specifies the
native LRGB adapter used in the separate LRGB comparison. GPR-GNN uses its two-layer input network, propagation
dropout $0.5$, and $K=10$ with personalized PageRank (PPR) \citep{page1999pagerank,chien2021gprgnn} initialization. {The PPR teleport probability is
$\alpha=0.1$ unless selected below.} Its graph readout is adapted to the task,
and it does not consume edge attributes.

{The suffix ``-sep'' identifies updates that keep the receiver state $h$
separate from its message aggregate $m$. With a learned linear map $W$,
layer normalization $\mathrm{LN}$, and the GELU activation, the update is}
$h\leftarrow h+\mathrm{GELU}(W\,\mathrm{LN}[h\,\Vert\,m])$, in place of
$h\leftarrow h+\mathrm{GELU}(\mathrm{LN}\,m)$
\citep{platonov2023critical}. Equal width and depth do not give equal
parameter counts across these models. Among the node, TU, cycle-order and community studies, only the ZINC sweep
and community capacity comparison constrain model size explicitly. Each table reports
mean and sample SD over the uncertainty units specified for its study.

\paragraph{Paired comparisons and statistical families.}
For the matched structural-feature, denoising and ECHO controls, means and sample standard deviations summarize training runs paired by initialization seed. ZINC and ECHO use fixed benchmark splits. Denoising seeds also vary signals and, in the independent-topology studies, graph pools.

Two-sided paired $t$ tests \citep{student1908probable} use Holm correction \citep{holm1979simple} within each stated contrast family, giving $p_{t,H}$. Exact sign-flip checks \citep{hemerik2018exact}, where reported, enumerate all $2^n$ assignments across $n$ paired differences and use separate Holm correction, giving $p_{s,H}$. They assume symmetry or exchangeability under the null. Bootstrap intervals \citep{efron1979bootstrap} are pointwise paired percentile intervals.

\subsubsection{Realized curvature-profile orders}
\label{app:preprocessing-audit}
\label{app:h200-runtime}

{To control preprocessing cost before expensive cycle enumeration, we use a
deterministic work estimate for candidate order $r\in\{5,6\}$ on a graph
with vertex degrees $d_i$:}
\[
 W_r(G)=\sum_{ij\in E}
 \left[\max\left\{\frac{d_i+d_j}{2}-1,1\right\}\right]^{r-2}.
\]
The estimate determines whether to compute the next coordinate.
Preprocessing retains every completed coordinate and stops before the first
order whose estimate exceeds the budget. The threshold is $3\times10^9$ for
single-graph preprocessing and $5\times10^7$ per graph in the graph-collection
loader. Triangle and four-cycle counts are computed before this guard.
{Table~\ref{tab:realized-orders} reports the largest retained order
$R_{\rm eff}$ for each dataset. For graph collections, training requires
exact counts through $R=6$ for every graph and rejects incomplete counts
or inconsistent feature dimensions. TU, ZINC, and LRGB therefore use all
coordinates through six, and the order sweep uses their prefixes.}
Unavailable coordinates are never zero-filled.

\begin{table}[!ht]
\centering
\caption{\textbf{Realized cycle-counting orders under dataset-specific work budgets.} Budgets limit the estimated
counting work. They do not impose elapsed-time limits. Community recovery fixes $R=4$.}
\label{tab:realized-orders}
\small
\begin{tabular}{@{}llcl@{}}
\toprule
Study & Dataset & $R_{\rm eff}$ & Counting budget \\
\midrule
Heterophily & Roman-empire & 6 & $3\times10^9$ \\
Citation & Cora & 5 & $3\times10^9$ \\
 & CiteSeer & 6 & $3\times10^9$ \\
Graph collection & TU, ZINC, Peptides, PascalVOC-SP & 6 & $5\times10^7$ per graph \\
\bottomrule
\end{tabular}
\end{table}

\paragraph{CPU preprocessing timings.}
{Table~\ref{tab:h200-preprocessing} separately measures fresh
counting on 32 uniformly sampled training graphs per dataset. These
sequential CPU timings exclude initialization, loading, and other
structural encodings. The measurements therefore describe the sampled
graphs and do not estimate full-dataset preprocessing.}
{Sampling uses seed $20260921$ and the dataset-specific deterministic
stream in the supplied sampler, without replacement. This timing environment
used Python 3.10.20, NumPy 2.2.6, SciPy 1.15.2, and Numba 0.67.0 with four
threads. The exact-cycle routines were compiled before measurement.}

\begin{table}[!htbp]
\centering
\small
\setlength{\tabcolsep}{4pt}
\renewcommand{\arraystretch}{1.1}
\caption{\textbf{Sampled-graph cost of exact curvature-profile preprocessing.} Fresh exact $R=6$ curvature-profile construction on 32 uniformly sampled training graphs per dataset. Milliseconds per graph in the CPU preprocessing environment of Appendix~\ref{app:hardware}, measured sequentially after initialization. This excludes cache loading, compilation, and additional encodings. These timings describe the sampled graphs. They do not estimate full-dataset preprocessing.}
\label{tab:h200-preprocessing}
\begin{tabular}{lrrrr}
\toprule
Dataset & Graphs & Mean ms & Median ms & Maximum ms \\
\midrule
PascalVOC-SP & 32 & 18.442 & 18.590 & 20.444 \\
Peptides-func & 32 & 0.996 & 0.984 & 1.293 \\
Peptides-struct & 32 & 1.043 & 1.033 & 1.286 \\
ZINC & 32 & 0.848 & 0.835 & 1.113 \\
\bottomrule
\end{tabular}
\end{table}

\subsubsection{Native attributes and readouts}
\label{app:native-inputs}

Structural augmentation retains a dataset's native attributes, allowing the
comparison to measure what the additional coordinates contribute.
{Table~\ref{tab:native-inputs} specifies the encoders used by the
shared graph-collection models. GPS and GatedGCN in the main LRGB
comparison instead use the encoders in Appendix~\ref{app:h200-protocol}.}  Categorical encoding sums one learned embedding per input column.
{The node embedding has the model's hidden width. We concatenate the
width-eight native edge embedding with the curvature profile.}
When we select random-walk structural encodings (RWSE) \citep{dwivedi2022lspe},
we standardize them with training statistics, linearly
map them to hidden width, and add them to the node embedding.

\begin{table}[!ht]
\centering
\caption{\textbf{Native input encoders for shared graph-collection models.} Standardization uses training statistics. Removing the curvature profile
retains native inputs and any selected positional encoding.}
\label{tab:native-inputs}
\small
\begin{tabular}{@{}p{.18\linewidth}p{.37\linewidth}p{.38\linewidth}@{}}
\toprule
Dataset & Node attributes & Native edge attributes \\
\midrule
ZINC-12k & Categorical atom types; embedding sum & Categorical bond types; embedding sum \\
Peptides & Categorical atom descriptors; embedding sum & Categorical bond descriptors; embedding sum \\
PascalVOC-SP & Standardized real features; linear map & Standardized real features; linear map \\
TU & Supplied node features or constant one; linear map & Edge labels removed for every arm \\
\bottomrule
\end{tabular}
\end{table}

Native and structural edge embeddings enter the maps specified in
Appendix~\ref{app:full-layer}. Curvature-profile GINE projects their
concatenation into the GINE edge input, whereas curvature-profile GatedGCN uses it
as the initial edge state. The corresponding plain backbones retain native
attributes. GINE sums neighbors, while GatedGCN normalizes its gates.
Readouts use mean pooling on TU and Peptides, sum pooling on ZINC, and a
node head on PascalVOC-SP. These are the trained task heads.
The injective readout in {Theorem~\ref{thm:riccimp-wl-formal}} serves the
separate existential expressivity construction.

\subsection{Node classification}
\label{app:exp-node}

\textbf{{Roman-empire.}} This comparison evaluates separately tuned backbones
with and without curvature profiles. Run $s\in\{0,\ldots,9\}$ uses official split $s$
and initialization seed $s$ \citep{platonov2023critical}. Models use width
512, no weight decay, at most 1,000 epochs, and patience 100. Each arm
selects depth $\{5,10\}$, dropout $\{0.2,0.5\}$, and learning rate
$\{3\times10^{-4},10^{-3},3\times10^{-3}\}$ by mean validation accuracy
over the ten splits (12 settings). GPR-GNN instead selects its teleport
weight $\alpha\in\{0.1,0.5,0.9\}$ in place of depth (18 settings).
Table~\ref{tab:heterophily} reports test accuracy, selected settings, and
parameter counts. Curvature profile augmentation improves GatedGCN in this comparison.
GINE shows no corresponding improvement. Because each arm is tuned
separately, these results concern the selected model and input together.

\textbf{{Cora and CiteSeer.}} These experiments assess performance across new
splits. The public Planetoid \citep{yang2016planetoid} masks are replaced by five seeded,
unstratified 50/25/25 splits of the largest connected component. All arms use depth 4, width 64,
learning rate $3\times10^{-3}$, at most 300 epochs, and patience 40.
We select dropout and weight decay from
$\{0.3,0.5\}\times\{10^{-5},5\times10^{-4}\}$ by mean validation accuracy.
Table~\ref{tab:citation} reports the selected settings and test scores.
GPR-GNN has the highest mean accuracy on both datasets, while curvature profile
augmentation has mixed effects across backbones. These results place the
value of the structural input in the context of the chosen backbone and
split protocol.

\begin{table}[!htbp]
\centering
\footnotesize
\setlength{\tabcolsep}{3pt}
\caption{\textbf{Roman-empire prediction results.} Roman-empire accuracy (percent), mean $\pm$ sample SD over ten official splits. The settings column lists validation-selected depth / dropout / learning rate in units of $10^{-3}$ / parameter count. For GPR-GNN, teleport weight $\alpha$ replaces depth. Width is 512 across models. Their parameter counts nevertheless differ. Bold marks the best mean.}
\label{tab:heterophily}
\begin{tabular}{@{}lcc@{}}
\toprule
Method & Accuracy $\uparrow$ & Selected settings \\
\midrule
GatedGCN & $88.38{\pm}0.56$ & 10 / 0.5 / 1 / 13.9M \\
GPS-Performer & $87.60{\pm}0.42$ & 10 / 0.2 / 0.3 / 29.6M \\
GPR-GNN & $67.80{\pm}0.57$ & $\alpha{=}0.5$ / 0.5 / 3 / 163k \\
FW--GAT--LCP & $84.74{\pm}0.25$ & 5 / 0.5 / 3 / 6.0M \\
GINE & $85.41{\pm}0.57$ & 10 / 0.5 / 1 / 8.6M \\
\midrule
GCN-sep & $87.44{\pm}0.54$ & 10 / 0.5 / 1 / 8.6M \\
SAGE-sep & $86.95{\pm}0.53$ & 10 / 0.5 / 1 / 11.2M \\
GINE-sep & $88.61{\pm}0.64$ & 10 / 0.5 / 0.3 / 13.8M \\
\midrule
GINE + curvature profile & $85.16{\pm}0.57$ & 10 / 0.5 / 0.3 / 8.6M \\
GatedGCN + curvature profile & $\mathbf{90.03}{\pm}0.55$ & 10 / 0.5 / 1 / 13.9M \\
\model{} $K=1$ & $89.97{\pm}0.56$ & 10 / 0.5 / 0.3 / 27.4M \\
\model{} $K=3$ & $89.44{\pm}0.54$ & 10 / 0.5 / 0.3 / 27.4M \\
GINE-sep + curvature profile & $88.72{\pm}0.40$ & 10 / 0.5 / 0.3 / 13.8M \\
\bottomrule
\end{tabular}
\end{table}

\begin{table}[!htbp]
\centering
\small
\setlength{\tabcolsep}{6pt}
\caption{\textbf{Citation-network prediction results.} Cora and CiteSeer accuracy (percent), mean $\pm$ sample SD over five seeded 50/25/25 splits of the largest connected component. Bold marks the best mean, and superscripts indicate validation-selected dropout and weight decay.}
\label{tab:citation}
\begin{tabular}{@{}lcc@{}}
\toprule
Method & Cora $\uparrow$ & CiteSeer $\uparrow$ \\
\midrule
GatedGCN & $84.95{\pm}1.62^{\mathrm{d}}$ & $75.36{\pm}1.69^{\mathrm{b}}$ \\
GPS-Performer & $81.41{\pm}1.96^{\mathrm{b}}$ & $74.98{\pm}1.74^{\mathrm{b}}$ \\
GPR-GNN & $\mathbf{87.81}{\pm}0.93^{\mathrm{b}}$ & $\mathbf{78.00}{\pm}0.81^{\mathrm{d}}$ \\
FW--GAT--LCP & $86.62{\pm}1.80^{\mathrm{b}}$ & $76.11{\pm}0.88^{\mathrm{b}}$ \\
GINE & $85.37{\pm}2.66^{\mathrm{a}}$ & $76.45{\pm}1.46^{\mathrm{d}}$ \\
\midrule
GINE + curvature profile & $85.14{\pm}1.46^{\mathrm{b}}$ & $76.91{\pm}1.00^{\mathrm{b}}$ \\
GatedGCN + curvature profile & $84.66{\pm}1.70^{\mathrm{d}}$ & $76.87{\pm}0.49^{\mathrm{b}}$ \\
\model{} $K=1$ & $82.70{\pm}2.60^{\mathrm{b}}$ & $74.00{\pm}1.71^{\mathrm{d}}$ \\
\model{} $K=3$ & $85.02{\pm}1.90^{\mathrm{d}}$ & $76.79{\pm}1.30^{\mathrm{b}}$ \\
\bottomrule
\end{tabular}
\vspace{2pt}
\parbox{\linewidth}{\footnotesize Settings (dropout, weight decay): $a=(0.3,10^{-5})$, $b=(0.3,5\!\times\!10^{-4})$, $c=(0.5,10^{-5})$, $d=(0.5,5\!\times\!10^{-4})$. Depth is 4, width 64, and learning rate $3\!\times\!10^{-3}$.}
\end{table}

\FloatBarrier
\subsection{TU classification and ZINC cycle order}
\label{app:exp-tu-zinc}

\textbf{{TU.}} MUTAG \citep{debnath1991mutagenic}, ENZYMES \citep{borgwardt2005protein,schomburg2004brenda}, PROTEINS \citep{borgwardt2005protein,dobson2003distinguishing}, and IMDB-BINARY \citep{yanardag2015deep} use width 64, depth 4,
dropout $0.15$, batch size 32, learning rate $2\times10^{-3}$, weight decay
$10^{-4}$, at most 180 epochs, patience 30, and mean pooling.
We repeat stratified 10-fold cross-validation ten times. Within a repeat,
fold $f$ is the test set, fold $f+1$ (cyclically) supplies validation
checkpoints, and the other eight folds train the model. Each repeat
averages its ten folds, and Table~\ref{tab:tu} reports means and SDs over
{repeats, conditional on these datasets. With our implementation and inputs,
plain GatedGCN has no graph-discriminating signal on}
IMDB-BINARY by construction because constant node inputs, absent edge attributes,
normalized aggregation, and mean pooling make all graph representations
{identical. Nonconstant edge features can break this symmetry, so this
particular improvement measures recovery from a degenerate baseline.}

\begin{table}[!htbp]
\centering
\footnotesize
\setlength{\tabcolsep}{3pt}
\caption{\textbf{TU graph-classification results.} TU accuracy (percent), mean $\pm$ sample SD over ten repeats of stratified 10-fold cross-validation (100 fits per cell). Each repeat averages its ten test folds. Bold and underline mark the best and second-best means.}
\label{tab:tu_main}
\label{tab:tu}
\begin{tabular}{@{}lcccc@{}}
\toprule
Method & MUTAG & ENZYMES & PROTEINS & IMDB-BINARY \\
\midrule
GatedGCN & $74.86{\pm}2.04$ & $43.38{\pm}2.66$ & $72.35{\pm}0.70$ & $50.49{\pm}0.80$ \\
GPS-Performer & $72.51{\pm}2.15$ & $37.52{\pm}2.10$ & $72.07{\pm}0.62$ & $68.54{\pm}1.01$ \\
GPR-GNN & $69.33{\pm}2.36$ & $24.87{\pm}2.01$ & $70.88{\pm}0.66$ & $54.32{\pm}1.02$ \\
FW--GAT--LCP & $82.13{\pm}1.43$ & $43.53{\pm}3.07$ & $\underline{73.50}{\pm}0.78$ & $65.82{\pm}1.60$ \\
GINE & $77.94{\pm}2.12$ & $39.50{\pm}2.82$ & $72.03{\pm}0.63$ & $70.82{\pm}0.68$ \\
\midrule
GINE + curvature profile & $\mathbf{86.30}{\pm}1.29$ & $44.63{\pm}2.78$ & $\mathbf{73.75}{\pm}1.14$ & $71.60{\pm}0.54$ \\
GatedGCN + curvature profile & $79.30{\pm}2.00$ & $47.92{\pm}1.85$ & $71.99{\pm}0.83$ & $69.33{\pm}0.80$ \\
\model{} $K=1$ & $\underline{85.60}{\pm}2.56$ & $\mathbf{48.68}{\pm}1.62$ & $72.64{\pm}0.92$ & $\underline{71.75}{\pm}0.84$ \\
\model{} $K=3$ & $84.48{\pm}1.98$ & $\underline{48.43}{\pm}2.51$ & $72.42{\pm}0.52$ & $\mathbf{71.90}{\pm}0.74$ \\
\bottomrule
\end{tabular}
\end{table}

\begin{figure}[htbp]
\centering
\includegraphics[width=.80\linewidth]{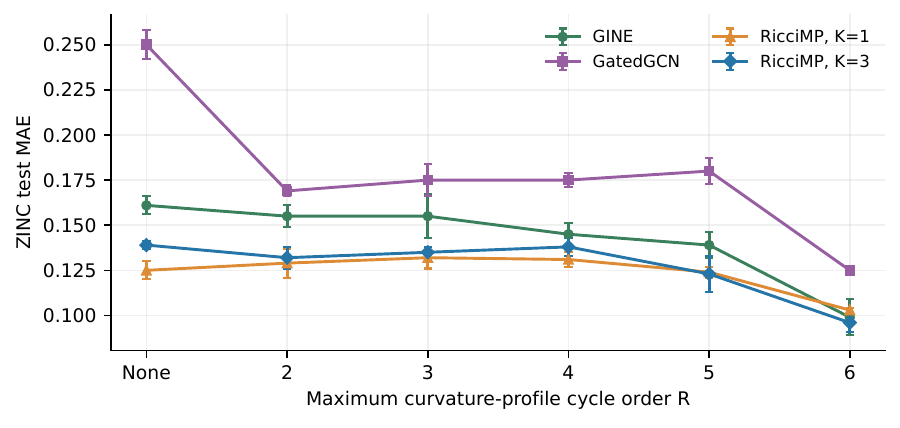}
\caption{ZINC cycle-order response at a fixed training recipe and a common
500k parameter cap. Means and sample SDs over four seeds. Lower MAE is
better. ``None'' removes the curvature profile and redundancy normalization, whereas
$R=2$ retains {base Forman} curvature only. The largest improvement from increasing
$R$ occurs when six-cycle counts enter the input.}
\label{fig:resolution-reach}
\end{figure}

\textbf{{ZINC cycle-order sweep.}} To measure what longer cycle coordinates add
under a fixed training recipe, we evaluate the official ZINC-12k split \citep{dwivedi2023benchmarking}
with seeds 0--3, a 500k parameter cap, six layers, sum pooling, batch size
128, {no dropout or weight decay,} and learning rate $10^{-3}$. Training lasts 500 epochs
with cosine scheduling and ten warm-up epochs. This sweep uses a fixed
recipe, whereas the main comparison selects learning rates. $R=2$
supplies only {base Forman} curvature, whereas larger $R$ adds exact cycle counts through
that order. The no-curvature-profile control also removes redundancy
normalization while retaining native attributes. Figure~\ref{fig:resolution-reach} shows the improvement on adding
six-cycles across all four model families.

\FloatBarrier
{\subsection{Cycle-input controls on GraphBench}
\label{app:graphbench-profile-controls}

\paragraph{Purpose.}
To test whether the feature gains extend beyond molecular prediction, we add matched cycle-input controls on three GraphBench algorithmic tasks \citep{stoll2025graphbench}.
We compare GINE and GatedGCN separately, keeping native inputs, endpoint-degree information, RWSE20 and the training recipe fixed within each pair.
The complete six-comparison family identifies where the supplied cycle information helps prediction and where its benefit fails to transfer.

\paragraph{Released data and native prediction targets.}
We use the complete released \emph{easy} Bridges, minimum spanning tree (MST) and Steiner tree pools through \texttt{graphbench-lib}~0.2.0.
Its loader assigns the first 990,000 graphs to training and the remaining 10,000 to validation.
Both pools contain 16-node graphs.
Each separate test pool contains 10,000 graphs at nominal size~128, including 995 MST graphs with 127 actual nodes, which we preserve.
The benchmark prose describes 128-node validation.
Our stated $16/16/128$ setup follows the released loader and its dataset statistics.
Thus checkpoint selection measures performance on small graphs, and the final test measures extrapolation to larger graphs.

The prediction queries are the original labeled edges in each released graph.
We retain their ordering and binary targets, including reciprocal queries when supplied.
Missing reverse arcs are added for message passing, and supervision continues to use the original queries.
Bridges retains its unweighted topology and constant node input.
MST retains its supplied edge weights and constant node input.
Steiner tree retains its weights and the terminal indicator, encoded as a binary one-hot node feature.
The test pools contain 2,770,813, 11,480,717 and 13,341,528 native queries, respectively.
Every query, target, weight and terminal role was checked against the released data before model evaluation.

\paragraph{A matched intervention on supplied cycles.}
Both arms receive the same degree information in two edge coordinates: signed-log base Forman curvature and the log-transformed absolute endpoint-degree difference.
For endpoint degrees $d_i,d_j$, these are $\operatorname{sign}(4-d_i-d_j)\log(1+|4-d_i-d_j|)$ and $\log(1+|d_i-d_j|)$.
Both arms also receive the same nodewise random-walk return probabilities for steps 1--20.
The cycle arm exposes three additional coordinates, $\log(1+C_k)$ for $k=3,4,5$, where $C_k$ counts simple undirected cycles of length $k$ containing the edge.
Counts and return probabilities use the binary undirected topology, with native edge weights supplied separately.
We use exact counts through length five to bound preprocessing cost on the full training pool.

Standardization uses the complete training pool.
Edge means and sample standard deviations use training message-passing arcs, and RWSE statistics use training vertices.
The control masks the three cycle coordinates after this shared standardization in both message passing and the query decoder.
Both arms have the same input width and parameter count.
We pair their initial parameters and shuffled minibatch sequences.
The intervention measures the predictive effect of supplying cycle coordinates throughout a fixed backbone.

\paragraph{Backbones and relation to the published configuration.}
GINE uses a paper-based implementation of the published six-layer, width-384 configuration, with pre-LayerNorm updates, residual connections and GELU feed-forward blocks.
GatedGCN uses six gated layers at the same width.
Both use the same native-input, structural-edge and RWSE encoders.
Their query decoder combines the two endpoint embeddings with the encoded query-edge input.
GINE has approximately 2.54 million parameters and GatedGCN has approximately 5.20 million, with exact equality between the two feature arms of each backbone.
Our common degree inputs and RWSE20 are deliberate controls.
The published GINE configuration instead uses RWSE16 on Bridges and Steiner tree, and 32 Laplacian positional coordinates on MST \citep{stoll2025graphbench}.
These input choices and our paper-based implementation identify the experiments as controlled adaptations of the published configuration.

\paragraph{Training and checkpoint selection.}
All runs minimize unweighted cross-entropy over native queries with batch size~256, AdamW betas $(.9,.999)$, weight decay~$.1$ and dropout~$.1$.
Learning rates are $.0002$, $.0003$ and $.0001$ for Bridges, MST and Steiner tree, respectively.
We use 1,000 warmup updates followed by cosine decay, for 11,880 updates in total, with gradient clipping at norm~5.
Each epoch shuffles the entire training pool without replacement and retains its final short batch.
Validation uses all 10,000 graphs every 100 updates and at the final update.
We select the highest validation F1, break ties by lower cross-entropy and retain the first exact tie.
The selected checkpoint receives one test evaluation.
Positive-class F1 pools true positives, false positives and false negatives over all native queries.
Predictions use the larger of the two logits, with class zero on exact ties.

\paragraph{Replication and statistical scope.}
All 120 planned fits completed, using ten paired training seeds (101--110) per task and backbone.
The six task--backbone contrasts form one Holm family for two-sided paired $t$ tests and a separate Holm family for exact sign-flip tests over all 1,024 sign assignments.
The replication unit is the training seed on fixed released graph pools.
We had inspected earlier experiments on sampled portions of these test pools under different recipes and query handling.
The present design and fresh training seeds were fixed before their own test evaluation, and every planned contrast is reported below.

\paragraph{Feature utility beyond ZINC.}
Table~\ref{tab:graphbench-profile-controls} reports all six comparisons. On Bridges, GatedGCN's mean F1 rises from $.928579$ to $.956692$ in all ten paired seeds.
The gain survives both six-comparison corrections, with adjusted $p=.01181/.01172$ for paired $t$/sign-flip tests.
A short cycle certifies that its edges are not bridges, giving the supplied coordinates a direct role in this task.
This result extends the controlled evidence for useful cycle inputs beyond molecular prediction.

On MST, cycles raise mean F1 by $.030453$ for GINE and $.021608$ for GatedGCN.
However, improvements occur in six and four seed pairs, respectively, so their reliability remains uncertain under both corrected analyses.
These positive averages motivate further replication on weighted algorithmic tasks.

\paragraph{Transfer limits and follow-up.}
Steiner tree exposes a limit of the same feature choice.
GINE falls from $.172824$ to $.016930$, with nine adverse pairs and adjusted $p=.02334/.04883$.
Its validation means are $.895353/.898041$, so the failure appears on the larger test graphs despite similar validation performance.
GatedGCN also has a lower Steiner mean with cycles, and that contrast remains unresolved after correction.
The combined evidence therefore identifies both useful cycle inputs and limits to their transfer across graph sizes.

{\begin{table}[!ht]\centering\small
\setlength{\tabcolsep}{3pt}
\caption{\textbf{Paired GraphBench cycle-input controls.} Test F1 on $[0,1]$ is reported as mean $\pm$ sample SD over ten paired training seeds. Both arms receive native inputs, degree coordinates and RWSE20. $\Delta$ is cycle-input F1 minus control F1, and wins count positive paired differences. Each $p$ column uses its own Holm correction across all six rows.}
\label{tab:graphbench-profile-controls}
\begin{tabular}{llrrrrrr}
\toprule
Task & Backbone & Control & $+\,$cycles & $\Delta$ & Wins & $p_t$ & $p_{\mathrm{flip}}$ \\
\midrule
Bridges & GINE & $.5051\pm.0979$ & $.4652\pm.1062$ & $-.0400$ & $5/10$ & $.57052$ & $.60352$ \\
Bridges & GatedGCN & $.9286\pm.0135$ & $.9567\pm.0213$ & $+.0281$ & $10/10$ & $.01181$ & $.01172$ \\
MST & GINE & $.4974\pm.0625$ & $.5279\pm.0406$ & $+.0305$ & $6/10$ & $.57052$ & $.60352$ \\
MST & GatedGCN & $.7051\pm.1091$ & $.7267\pm.0467$ & $+.0216$ & $4/10$ & $.62883$ & $.63477$ \\
Steiner tree & GINE & $.1728\pm.1219$ & $.0169\pm.0222$ & $-.1559$ & $1/10$ & $.02334$ & $.04883$ \\
Steiner tree & GatedGCN & $.2035\pm.0626$ & $.1622\pm.0661$ & $-.0413$ & $2/10$ & $.57052$ & $.57812$ \\
\bottomrule
\end{tabular}
\end{table}
}

We report this completed ten-seed study here.
A separate follow-up with additional training seeds and further algorithmic tasks is planned to assess its reproducibility and scope.
\par}

\FloatBarrier
\subsection{Planted-community recovery}
\label{app:exp-community}

{The community experiment tests recovery on unseen graphs in the assortative
regime discussed in the main text. Each graph has four communities of 60
vertices, with eight neighbors inside and two outside each vertex's
community. The feature signal-to-noise ratio (SNR) is $0.3$, as defined
below.} We independently draw ten training, five validation, and 20 test
graphs and permute node identifiers. The curvature profile uses $R=4$, so
the comparison combines short-cycle information with noisy node features.

\textbf{{Graph and feature generation.}} The generator fixes each vertex's
within- and between-community degrees while varying its neighbors. Within
each block we draw a random 8-regular graph. A random 2-regular graph on the
four block identifiers specifies which block pairs receive uniformly random
perfect matchings, giving every vertex two cross-block neighbors.

Let $M_{\rm in}$ and $M_{\rm out}$ be the numbers of undirected within- and
between-block edges.  {We perform $10(M_{\rm in}+M_{\rm out})$ attempted two-edge switches
to randomize the graph while preserving its block degrees.}  Each attempt selects a block pair with probability
proportional to its edge count, chooses two edges without replacement, and
proposes $ab,cd\mapsto ad,cb$. We randomly orient within-block edges and accept a proposal only
with four distinct endpoints and no new edge already present, preserving
each vertex's degree into every block.

Node features provide a noisy community signal whose directions vary across
graphs. For each graph, we draw four independent Gaussian vectors in
$\R^{16}$ and normalize them to unit vectors $\mu_1,\ldots,\mu_4$.  {Writing $z_i$ for vertex $i$'s planted label, we set
$x_i=s\mu_{z_i}+\xi_i/4$, with independent $\xi_i\sim N(0,I_{16})$
and $s=0.3$. Since $\|s\mu_{z_i}\|_2=s$ and
$\mathbb E\|\xi_i/4\|_2^2=1$, SNR here denotes the signal amplitude
relative to the root-mean-square noise norm.} We redraw centroids per graph, generating topology, features, and
vertex permutations with independent random streams, separate from the
three optimization seeds.

\textbf{{Unlabeled training objective.}} We train assignments by rewarding
assortative structure and balanced cluster sizes, without using planted
labels. {For one graph with $N=240$ vertices, let $A$ be its symmetric binary
adjacency matrix, let $d=A\mathbf1$ be its degree vector, and let
$v=\mathbf1^\top d$ be twice its number of edges.}  The network's four logits per vertex give
a row-stochastic assignment matrix $Z\in\R^{N\times4}$ by softmax.  {We minimize}
\[
 \mathcal L(Z;A)
 =-\frac{\operatorname{tr}(Z^\top AZ)-\|Z^\top d\|_2^2/v}{v}
   +\left(\frac{2}{N}\|Z^\top\mathbf1\|_2-1\right).
\]
The first term rewards assortative partitions, while the second penalizes
unbalanced assignments with coefficient one. Validation selects models by
this same unlabeled objective, so neither fitting nor checkpoint selection
requires the planted labels.

\textbf{{Training and evaluation.}} Neural models train inductively without community labels.
{For each initialization, we select the checkpoint and learning
rate by the minimum mean validation value of the complete unlabeled objective,
including its balance penalty. We test learning rates $10^{-3}$ and
$3\times10^{-3}$ in that order, retaining the earlier candidate on an exact
tie. Checkpoint ties likewise retain the earlier checkpoint. The plateau scheduler
monitors this objective and halves the learning rate with patience
$\max\{1,\lfloor40/3\rfloor\}=13$.} Models use four layers where applicable,
dropout $0.2$, weight decay $10^{-5}$, at most 200 epochs, patience 40,
and three initializations.

To distinguish a common-width comparison from a model-size constraint, one
comparison fixes width 64 and the other chooses widths near 200k parameters. {The capacity search considers widths
$16,20,\ldots,16384$, restricted to multiples of 16 for \model{}, and chooses
the parameter count nearest 200k, breaking ties toward smaller width.}
Table~\ref{tab:community-main} reports the realized sizes and adjusted Rand
index (ARI) \citep{hubert1985comparing}. We average initializations within each test graph, then report
mean and sample SD over 20 graphs.
{These SDs condition on the training graphs. Both parameter-budget
comparisons also share graph draws and initialization seeds, making them
paired comparisons. They consequently do not provide independent data
replications.}

The classical methods assess how much community information the graph and
features make available. Spectral clustering \citep{shi2000normalized}, Louvain \citep{blondel2008louvain} (resolution one), and feature $k$-means
\citep{lloyd1982least} fit
each test graph directly. All except Louvain receive the number of clusters.
{The near-perfect recovery of spectral clustering and Louvain establishes
that the topology carries a strong community signal. The neural predictors
recover only part of this signal under the stated objective and protocol.} Because the
training objective rewards assortative modularity, the conclusions concern
assortative recovery.

\begin{table}[!htbp]
\centering
\footnotesize
\setlength{\tabcolsep}{3pt}
\caption{\textbf{Neutral planted-community recovery results.} Planted-community recovery in the neutral assortative $8/2$ degree setting at feature SNR $0.3$. ARI $\uparrow$ reports the mean (sample SD) over 20 test graphs after averaging three neural initializations within each graph. Classical methods fit each test graph, whereas neural models are inductive. Bold marks the best mean.}
\label{tab:community-main}
\begin{tabular}{@{}lcrcr@{}}
\toprule
Method & Width-64 ARI & Parameters & Near-200k ARI & Parameters \\
\midrule
Spectral & $\mathbf{1.000}\,(0.000)$ & --- & $\mathbf{1.000}\,(0.000)$ & --- \\
Louvain & $0.999\,(0.002)$ & --- & $0.999\,(0.002)$ & --- \\
Feature $k$-means & $0.113\,(0.058)$ & --- & $0.113\,(0.058)$ & --- \\
GINE & $0.148\,(0.051)$ & 60,232 & $0.088\,(0.035)$ & 193,612 \\
GatedGCN & $0.186\,(0.080)$ & 94,532 & $0.242\,(0.074)$ & 192,560 \\
\midrule
GINE + curvature profile & $0.018\,(0.009)$ & 60,488 & $0.014\,(0.007)$ & 194,076 \\
GatedGCN + curvature profile & $0.392\,(0.064)$ & 94,788 & $0.498\,(0.118)$ & 192,928 \\
\model{} $K=1$ & $0.280\,(0.125)$ & 196,808 & $0.229\,(0.128)$ & 196,808 \\
\model{} $K=3$ & $0.032\,(0.017)$ & 196,820 & $0.026\,(0.016)$ & 196,820 \\
\bottomrule
\end{tabular}
\vspace{2pt}
\parbox{\linewidth}{\footnotesize Near 200k parameters, GINE and its curvature-profile variant use width 116, GatedGCN and its curvature-profile variant use width 92, and both \model{} orders retain width 64. This target does not match compute. Classical methods have no neural parameter count.}
\end{table}

\FloatBarrier
\subsection{Learned-conductance ablation across regimes}
\label{app:conductance-ablation}

{The role of learned conductances can depend on the prediction task.
Table~\ref{tab:conductance-regimes} compares unit, learned-static, and
adaptive weights within \model{} on community recovery and node
classification, complementing denoising (Table~\ref{tab:h200-warmup}) and
long-range prediction (Table~\ref{tab:h200-order}). Each study uses its own
task protocol. In the community and node comparisons, the static
initializer is unclipped while adaptive updates clip log-conductance to
$[-4,4]$. Their adaptive--static differences therefore include changes in
numerical bounds as well as adaptation. The long-range comparison matches
these bounds.}

\begin{table}[!htbp]
\centering
\footnotesize
\setlength{\tabcolsep}{5pt}
\renewcommand{\arraystretch}{1.1}
\caption{\textbf{Conductance choices in community recovery and node classification.} Conductance choices within \model{} at $K=1$, width 64, and four layers. Community ARI $\uparrow$ reports mean $\pm$ sample SD over 20 test graphs after averaging three initializations. Roman-empire accuracy (\%) $\uparrow$ reports mean $\pm$ sample SD over ten official splits. Static weights are learned during training and held fixed across layers. {These static fits omit the log-conductance bound used in Table~\ref{tab:h200-order}.} Bold marks the best mean within each row. It does not indicate statistical significance.}
\label{tab:conductance-regimes}
\begin{tabular}{@{}lccc@{}}
\toprule
Setting & Unit & Learned static & Adaptive \\
\midrule
Community, aligned triangles & $0.100\,{\scriptstyle\pm}\,0.046$ & $0.176\,{\scriptstyle\pm}\,0.072$ & $\mathbf{0.189}\,{\scriptstyle\pm}\,0.066$ \\
Community, neutral triangles & $0.121\,{\scriptstyle\pm}\,0.058$ & $0.238\,{\scriptstyle\pm}\,0.094$ & $\mathbf{0.280}\,{\scriptstyle\pm}\,0.125$ \\
Roman-empire & $87.979\,{\scriptstyle\pm}\,0.515$ & $\mathbf{88.371}\,{\scriptstyle\pm}\,0.653$ & $88.343\,{\scriptstyle\pm}\,0.646$ \\
\bottomrule
\end{tabular}
\end{table}

\textbf{{Community recovery.}} {The community intervention tests learned
weights when triangles are encouraged to align with the target partition.
We use eight within-community and two cross-community neighbors, feature
SNR $0.3$, and the training protocol of Appendix~\ref{app:exp-community},
with width 64, four layers, $R=4$, and $K=1$. The ``neutral'' condition
uses that graph distribution without a triangle-based intervention.
The ``aligned'' condition adds 2,000 attempted degree-preserving switches
and accepts moves that do not decrease the mean triangle-count gap
between within- and between-community edges.} Each vertex retains its
degree into every block. Planted labels guide graph construction. The loss
and validation selection do not use those labels.

All three aligned arms select learning rate $10^{-3}$.
Both learned variants beat unit weights for each of the three training
seeds. The adaptive--unit ARI gain is $0.089$, with paired 95\% Student-$t$
interval $[0.070,0.107]$ across 20 test graphs after averaging initializations.
{The paired interval conditions on the fitted models and one training-graph
set. Static weights capture much of the gain. The neutral row also favors
learning. In that row, however, validation selects different learning rates
for some variants.
These favorable examples were selected from a broader 18-regime grid,
which crosses within-/between-community degrees $8/2$, $6/4$, and $4/6$,
SNR $0$ or $0.3$, and neutral, aligned, or opposed triangle interventions.
The opposed intervention reverses the triangle-gap acceptance criterion.
Only four adaptive--unit ARI gains at $K=1$, including the two shown here,
survive a conservative Holm adjustment over 4,644 comparisons across
regimes, models, and three recovery metrics (ARI, normalized mutual
information \citep{vinh2010information}, and accuracy after optimal label matching). The selected rows therefore demonstrate that learning weights can help in
these regimes, while the wider grid leaves triangle alignment alone
insufficiently established as a predictor of that benefit.}

\textbf{{Node classification.}} The node ablation tests the conductance
pathway within a smaller fixed architecture. It uses width 64, four layers,
$R=4$, and ten official splits, separately from the wider architecture
comparison in Appendix~\ref{app:exp-node}. Each arm selects a learning rate from
$\{10^{-3},3\times10^{-3}\}$ and dropout from $\{0.2,0.5\}$ by mean validation
accuracy, with AdamW, weight decay $10^{-5}$, at most 300 epochs, and
patience 40. At $K=1$, all three Roman-empire arms select $3\times10^{-3}$
and dropout $0.2$. Static and adaptive weights improve on unit weights by
$0.392$ and $0.364$ accuracy points, respectively, each winning nine of ten
{splits. Both have higher mean accuracy than unit weights across the eight
combinations of $K\in\{1,3\}$ and the four learning-rate/dropout settings.
These comparisons share graph splits and are not independent replications. The selected gains do not survive Holm correction across the 18
contrasts from three datasets, two orders, and three conductance pairs.} Chameleon and Squirrel \citep{platonov2023critical} show no comparable pattern. The Roman-empire means
therefore suggest a modest benefit from learned weights in this setting,
while the corrected contrasts and selected $K=1$ recipe leave an additional
adaptive benefit unresolved.

Together, these cases motivate a specific hypothesis: learned weights can
help when local structure identifies connections that preserve the target
signal. The original ablations do not distinguish relative weighting from
aggregate scale, and their topology-transfer failures limit extrapolation
to new graphs. {Appendix~\ref{app:revision-denoise} tests these mechanisms
with scale controls and independent graph pools, while keeping the
conclusions tied to the tested family.}

\FloatBarrier

\FloatBarrier
\FloatBarrier
\section{Molecular and LRGB benchmarks}
\label{app:h200}

{The ZINC and LRGB studies separate the value of structural augmentation
from the effects of propagation choices. This appendix first specifies the
selected-model comparisons in Section~\ref{sec:experiments}, then explains
the matched structural-feature controls and the controls for conductance, normalization, propagation order, and depth.}

\subsection{Protocol and comparator definitions}
\label{app:h200-protocol}

\textbf{{Selection and training.}} We separate configuration selection from
the seeds used to report final performance. Final fits use seeds 1--10, or
1--5 on Peptides-struct, and seed 0 {is the only selection seed. On LRGB, we select jointly among depths $\{6,8,10\}$, no positional
encoding or random-walk structural encodings (RWSE), and prediction-head
depths $\{2,3\}$, giving 12 settings per model. On ZINC, we select the
learning rate from $\{0.0005,0.001,0.002\}$.} We evaluate the test set after choosing the
best validation checkpoint. Tables~\ref{tab:h200-reference-selected}
and~\ref{tab:h200-zinc-selected} give the chosen settings, which may differ
between plain and augmented backbones. These comparisons therefore evaluate
the selected architecture and input together. Table~\ref{tab:h200-recipes}
gives the separate fixed recipes used to control mechanism choices.

Fits use AdamW, zero weight decay, and cosine scheduling.
Appendix~\ref{app:experimental-setup} specifies the training environment. The 500k cap includes
all encoders and heads, while allowing actual parameter counts to differ. {The cosine-scheduled runs, including the ZINC cycle-order sweep, use the full epoch budget (early-stopping patience equals the epoch budget), with validation checkpoint selection.} {The adapted GPS/GatedGCN models use widths in multiples of four. The
\model{} depth controls use multiples of 16.}

{Reported runtimes include process startup, training, validation, and test
evaluation of the validation-selected checkpoint, using cached structural inputs.}

\textbf{{Structural inputs and adapters.}} {The ZINC and LRGB comparisons
retain the official splits and native dataset attributes, so structural
augmentation supplies additional inputs.} The full curvature profile
contains signed-log {base Forman} curvature and $\log(1+\mathrm{cyc}_{r})$ for exact
$\mathrm{cyc}_{3}$--$\mathrm{cyc}_{6}$ counts, standardized using training edges only. Cycle-only
inputs omit {base Forman} curvature, isolating which coordinates are supplied.

{The LRGB GPS implementation combines a local gated graph convolution,
Transformer attention \citep{vaswani2017attention}, batch normalization
\citep{ioffe2015batchnorm}, and the encoders and training components from
the reference implementation. We similarly adapt the reference GatedGCN
architecture.} Curvature-profile variants add a bias-free projection to the native
edge embedding. {GPS uses four attention heads and attention dropout $0.5$. RWSE contains
20 return probabilities, which these models encode in 28 dimensions.
Gradient clipping uses norm 1 for GPS and Peptides GatedGCN, no clipping
for Pascal GatedGCN, and norm 5 for the shared-implementation models and
GSN-e.} The shared input representation, search grid, width
selection, and validation-only checkpoint choice make these comparisons
adaptations of the reference protocol. They are not reproductions of the
published scores.

The GSN-e comparison holds the supplied cycle information fixed while
changing how messages use it. GSN-e follows the local-edge general-message
equation \citep{bouritsas2023subgraph}. A message MLP consumes both endpoints,
edge-rooted counts, and native edge attributes, and an update MLP combines the
receiver state and aggregated messages. Counts enter every edge message.
Each cycle has one edge orbit, so matching exact $\mathrm{cyc}_{3}$--$\mathrm{cyc}_{6}$ counts retains
all cycle edge-orbit information at those orders. Continuous count
transforms, native inputs, optimization, and search budget match the ZINC
comparison. We supply no extra degree tag. {The ``General edge MPNN'' row in Table~\ref{tab:h200-main-zinc} removes
cycle identifiers while retaining this message and update architecture.} This differs from GINE's additive
edge-embedding message and from published GSN experiments using categorical
counts or longer cycles.

\textbf{{Uncertainty.}} The reported uncertainty measures variation across
final training seeds at fixed data and selected settings. Values are means
and sample SDs over those seeds. {F1 and AP
are reported as percentages, while MAE and MSE retain their native units.} We compute descriptive paired intervals from 20,000
percentile-bootstrap \citep{efron1979bootstrap} resamples of seeds, conditional on the data and selected
settings. Unless we specify a paired Student-$t$ interval or Holm adjustment
below, the intervals have no multiplicity adjustment.
{Hyperparameter selection is held fixed, so these intervals cover neither
its variability nor variation across new datasets. Appendix~\ref{app:experiments} specifies the distinct
uncertainty units used by the complementary benchmarks.}

\begin{table}[!htbp]
\centering
\small
\setlength{\tabcolsep}{4pt}
\renewcommand{\arraystretch}{1.1}
\caption{\textbf{Fixed recipes for architecture and propagation controls.} Fixed recipes used by the conductance, component, depth, and polynomial controls. {ZINC models share the listed fixed settings.} All use AdamW, zero weight decay, cosine scheduling, and a validation-selected checkpoint. LRGB dropout is 0.1, whereas ZINC dropout is zero. {The learning rate (LR) is $10^{-3}$ on LRGB and validation-selected on ZINC.
$L$ is the number of layers, PE denotes positional encoding, Head is the
prediction-head depth, and Warm-up is the number of warm-up epochs.}}
\label{tab:h200-recipes}
\begin{tabular}{lrrrrrr}
\toprule
Dataset & $L$ & PE & Head & Epochs & Batch & Warm-up \\
\midrule
PascalVOC-SP & 10 & --- & 2 & 200 & 50 & 10 \\
Peptides-func & 6 & RWSE & 2 & 250 & 128 & 5 \\
Peptides-struct & 8 & --- & 3 & 250 & 128 & 5 \\
ZINC & 6 & --- & 2 & 500 & 128 & 10 \\
\bottomrule
\end{tabular}
\end{table}

\begin{table}[!htbp]
\centering
\footnotesize
\setlength{\tabcolsep}{4pt}
\renewcommand{\arraystretch}{1.1}
\caption{\textbf{Validation-selected LRGB configurations and fit costs.} Here $L$ denotes layer count, $d$ hidden width, $H$ head depth, and PE positional encoding. All learning rates are $10^{-3}$. Parameters include encoders and heads. Minutes include startup and evaluation with cached inputs.}
\label{tab:h200-reference-selected}
\begin{tabular}{lrrcrrr}
\toprule
Model & $L$ & $d$ & PE & $H$ & Parameters & Min. \\
\midrule
\multicolumn{7}{l}{\textit{PascalVOC-SP}} \\
GPS & 10 & 60 & RWSE & 2 & 487,429 & 38.44 \\
GPS + curvature profile & 10 & 60 & --- & 2 & 487,521 & 38.10 \\
GatedGCN & 10 & 96 & --- & 2 & 482,517 & 21.16 \\
GatedGCN + curvature profile & 10 & 96 & --- & 2 & 482,997 & 21.53 \\
\model{} ($K=3$) & 10 & 64 & RWSE & 2 & 485,545 & 25.90 \\
\midrule
\multicolumn{7}{l}{\textit{Peptides-func}} \\
GPS & 6 & 76 & RWSE & 2 & 477,150 & 18.67 \\
GPS + curvature profile & 6 & 76 & RWSE & 2 & 477,530 & 18.92 \\
GatedGCN & 6 & 120 & RWSE & 3 & 486,926 & 7.75 \\
GatedGCN + curvature profile & 6 & 120 & --- & 3 & 491,770 & 7.39 \\
\model{} ($K=3$) & 8 & 64 & --- & 2 & 465,498 & 12.76 \\
\midrule
\multicolumn{7}{l}{\textit{Peptides-struct}} \\
GPS & 8 & 64 & RWSE & 3 & 454,007 & 22.04 \\
GPS + curvature profile & 10 & 60 & RWSE & 2 & 492,807 & 26.47 \\
GatedGCN & 6 & 120 & RWSE & 3 & 487,047 & 7.74 \\
GatedGCN + curvature profile & 6 & 120 & RWSE & 3 & 487,647 & 7.93 \\
\model{} ($K=3$) & 8 & 64 & --- & 3 & 469,723 & 12.62 \\
\bottomrule
\end{tabular}
\end{table}

\begin{table}[!htbp]
\centering
\footnotesize
\setlength{\tabcolsep}{4pt}
\renewcommand{\arraystretch}{1.1}
\caption{\textbf{Validation-selected ZINC configurations and fit costs.} Selected ZINC settings for Table~\ref{tab:h200-main-zinc}. All models use six layers, a two-layer head, sum pooling, and no positional encoding. Minutes include startup and evaluation with cached inputs.}
\label{tab:h200-zinc-selected}
\begin{tabular}{lrrr}
\toprule
Model & Width & LR & Min. \\
\midrule
GINE & 148 & 0.001 & 6.31 \\
General edge MPNN & 108 & 0.0005 & 6.97 \\
GINE + cycle counts & 148 & 0.0005 & 6.41 \\
GINE + curvature profile & 148 & 0.002 & 6.43 \\
GSN-e + cycle counts & 108 & 0.0005 & 7.09 \\
GSN-e + curvature profile & 108 & 0.0005 & 7.06 \\
\model{} ($K=3$) & 80 & 0.002 & 15.15 \\
\bottomrule
\end{tabular}
\end{table}

Table~\ref{tab:h200-contrasts} uses paired seeds to compare the selected
models, including all six GPS/GatedGCN augmentation contrasts from the main
text. The ZINC and GPS/GatedGCN arms retain their independently selected
settings, so these intervals describe the complete selected comparisons.
They do not isolate changes to the structural input alone.
\begin{table}[!htbp]
\centering
\footnotesize
\setlength{\tabcolsep}{4pt}
\renewcommand{\arraystretch}{1.1}
\caption{\textbf{Paired ZINC, LRGB and polynomial-propagation contrasts.} Positive values favor
the first arm. MAE improvements are reductions, and F1 and AP improvements are
percentage points. Intervals use 20,000 percentile-bootstrap resamples of
paired seeds, conditional on the data and chosen configurations,
without multiplicity adjustment. Wins count seeds favoring the first arm.
For ZINC, ``full'' denotes the curvature profile and ``cycles'' omits
{base Forman} curvature. The LRGB augmentation rows compare each named backbone
with and without the curvature profile. Polynomial controls use the common
500k cap and fixed recipes.}
\label{tab:h200-contrasts}
\begin{tabular}{@{}lrrr@{}}
\toprule
Comparison & Improvement & Paired 95\% interval & Wins/$n$ \\
\midrule
\multicolumn{4}{l}{\textit{ZINC (MAE reduction)}} \\
GINE: full vs. none & $+0.06636$ & $[0.05796,\,0.07468]$ & 10/10 \\
GINE: full vs. cycles & $+0.01148$ & $[0.00849,\,0.01458]$ & 10/10 \\
GSN-e: full vs. cycles & $+0.00066$ & $[-0.00351,\,0.00409]$ & 7/10 \\
\model{} vs. GINE (both full) & $-0.00455$ & $[-0.00757,\,-0.00135]$ & 2/10 \\
\model{} vs. GSN-e (both full) & $-0.00657$ & $[-0.01070,\,-0.00275]$ & 2/10 \\
GINE (full) vs. GSN-e (cycles) & $-0.00137$ & $[-0.00445,\,0.00174]$ & 4/10 \\
\midrule
\multicolumn{4}{l}{\textit{LRGB: adding the curvature profile}} \\
Pascal: GPS & $+0.54$ & $[-0.48,\,1.83]$ & 6/10 \\
Pascal: GatedGCN & $-0.86$ & $[-1.09,\,-0.60]$ & 0/10 \\
Peptides-func: GPS & $-0.07$ & $[-0.74,\,0.57]$ & 6/10 \\
Peptides-func: GatedGCN & $-0.90$ & $[-1.40,\,-0.41]$ & 1/10 \\
Peptides-struct: GPS & $-0.00191$ & $[-0.00354,\,-0.00028]$ & 1/5 \\
Peptides-struct: GatedGCN & $+0.00092$ & $[-0.00003,\,0.00213]$ & 4/5 \\
\midrule
\multicolumn{4}{l}{\textit{\model{} vs. curvature-profile GINE polynomial, $K=3$}} \\
Pascal & $+0.90$ & $[0.39,\,1.50]$ & 8/10 \\
Peptides-func & $-1.18$ & $[-1.60,\,-0.72]$ & 0/10 \\
Peptides-struct & $-0.00646$ & $[-0.00799,\,-0.00520]$ & 0/5 \\
\bottomrule
\end{tabular}
\end{table}

\FloatBarrier
\subsection{Matched recipes and structural-feature controls}\label{app:revision-feature}
\paragraph{ZINC recipes.}
All ZINC controls retain the paper's train/validation/test split and native atom and bond attributes. Models use six layers, width 148 for GINE (80 for RicciMP in the encoding grid), sum pooling and a two-layer prediction head. Training uses AdamW, batch size 128, 500 epochs, ten warmup epochs, cosine scheduling, no dropout and no weight decay.

To isolate the learning-rate difference in the original comparison, we rerun GINE with full curvature profiles and GINE with cycle counts only at $5\times10^{-4}$ and $2\times10^{-3}$ with seeds 1--10. Base Forman adds 148 input-projection parameters. The experiments show that GINE with full curvature profiles wins nine of ten pairs at each rate (Table~\ref{tab:revision-zinc-lr}), supporting its benefit under matched recipes.

\begin{table}[!htbp]\centering\small
\setlength{\tabcolsep}{4pt}
\caption{\textbf{ZINC GINE curvature profiles versus cycles at matched learning rates.} Matched-learning-rate ZINC test MAE, mean $\pm$ SD over seeds 1--10. Lower is better. Differences are full minus cycles, with both contrasts in one Holm family.}\label{tab:revision-zinc-lr}
\begin{tabular}{lrrrr}
\toprule
LR & Cycles & Full & Difference & $p_{t,H}$ \\ \midrule
0.0005 & $0.104163\pm0.004635$ & $0.094610\pm0.004578$ & -0.009554 & 0.00847 \\
0.002 & $0.103630\pm0.006411$ & $0.094771\pm0.008377$ & -0.008859 & 0.0488 \\
\bottomrule\end{tabular}\end{table}
\paragraph{Positional encodings.}
We evaluate GINE and RicciMP with and without curvature profiles under three encoding settings: no encoding, RWSE20 and LapPE16 \citep{dwivedi2023benchmarking}. All settings use seeds 1--5 and learning rate $0.002$.

Table~\ref{tab:revision-pe} shows that curvature profiles improve all six means, and each paired $t$ contrast survives Holm correction. The exact five-seed sign-flip check is inconclusive ($p_H=0.375$ each). Thus the consistent improvements support predictive value alongside both encodings, with limited five-seed inference.

\begin{table}[!htbp]\centering\small
\setlength{\tabcolsep}{4pt}
\caption{\textbf{ZINC curvature-profile input controls across encoding settings.} ZINC test MAE with curvature profiles off/on, mean $\pm$ SD over seeds 1--5. Differences are on minus off. All six contrasts form one Holm family.}\label{tab:revision-pe}
\begin{tabular}{llrrrr}
\toprule
Model & Encoding & \shortstack{Curvature\\profile off} & \shortstack{Curvature\\profile on} & Difference & $p_{t,H}$ \\ \midrule
GINE & None & $0.159297\pm0.005331$ & $0.092335\pm0.011026$ & -0.066963 & $3.88\!\times\!10^{-4}$ \\
GINE & RWSE20 & $0.107806\pm0.004699$ & $0.076675\pm0.001442$ & -0.031131 & $2.11\!\times\!10^{-4}$ \\
GINE & LapPE16 & $0.154526\pm0.007160$ & $0.093584\pm0.007168$ & -0.060942 & $3.88\!\times\!10^{-4}$ \\
RicciMP & None & $0.144445\pm0.006096$ & $0.095846\pm0.007012$ & -0.048599 & $1.21\!\times\!10^{-4}$ \\
RicciMP & RWSE20 & $0.092549\pm0.003612$ & $0.077833\pm0.002107$ & -0.014715 & $7.40\!\times\!10^{-4}$ \\
RicciMP & LapPE16 & $0.141994\pm0.003817$ & $0.096277\pm0.002176$ & -0.045717 & $2.10\!\times\!10^{-4}$ \\
\bottomrule\end{tabular}\end{table}
\paragraph{Degrees, base Forman and cycles with RWSE fixed.}
In this set of experiments, we fix RWSE20 in every arm, use fresh seeds 11--20 and retain six edge-feature slots: signed-log base Forman, $\log(1+|d_i-d_j|)$, and $\log(1+\cyclecount{r}(ij))$ for $r=3,4,5,6$. The first two determine the unordered endpoint-degree pair. We standardize columns on training graphs, then zero unused columns. The cycle redundancy channel is zero throughout.

We observe that each cycle addition improves all ten paired runs (Table~\ref{tab:revision-feature-full}) and adding base Forman to cycles or replacing it with endpoint degrees remains unresolved after correction (Table~\ref{tab:revision-feature-contrasts}). This is expected since base Forman only contains degree information.

\begin{table}[!htbp]\centering\small
\setlength{\tabcolsep}{4pt}
\caption{\textbf{ZINC GINE feature controls with RWSE20 fixed.} ZINC test MAE with RWSE20 fixed, mean $\pm$ SD over seeds 11--20 under the common recipe.}\label{tab:revision-feature-full}\label{tab:revision-features}
\begin{tabular}{lr}
\toprule
Supplied edge features & Test MAE \\ \midrule
None & $0.109669\pm0.007709$ \\
Base Forman & $0.105083\pm0.006832$ \\
Cycles & $0.081585\pm0.004168$ \\
Full (base Forman + cycles) & $0.078808\pm0.004484$ \\
Endpoint degrees & $0.106531\pm0.007442$ \\
Endpoint degrees + cycles & $0.077388\pm0.003699$ \\
\bottomrule\end{tabular}\end{table}

\begin{table}[!htbp]\centering\small
\setlength{\tabcolsep}{4pt}
\caption{\textbf{Paired ZINC feature contrasts with RWSE20 fixed.} All fixed-RWSE20 contrasts, first minus second MAE, paired over seeds 11--20 in one six-contrast Holm family.}\label{tab:revision-feature-contrasts}
\begin{tabular}{lrrr}
\toprule
Contrast & Difference & $p_{t,H}$ & $p_{s,H}$ \\ \midrule
Base Forman -- none & -0.004586 & 0.363 & 0.381 \\
Cycles -- none & -0.028084 & $2.13\!\times\!10^{-6}$ & 0.0117 \\
Full -- cycles & -0.002778 & 0.363 & 0.381 \\
Full -- base Forman & -0.026275 & $1.95\!\times\!10^{-5}$ & 0.0117 \\
Degrees + cycles -- degrees & -0.029143 & $1.13\!\times\!10^{-5}$ & 0.0117 \\
Degrees + cycles -- full & -0.001420 & 0.441 & 0.447 \\
\bottomrule\end{tabular}\end{table}

\FloatBarrier
{\subsection{Cycle features on a second backbone and molecular task}
\label{app:generality-round2}

\paragraph{Comparison and inputs.}
To test the cycle-feature effect on another backbone, we compare GatedGCN with and without explicit cycle counts on ZINC and Peptides-func \citep{dwivedi2023benchmarking,dwivedi2022lrgb}.
We then compare RicciMP with cycle-enabled GatedGCN using the same supplied information.
All models receive native atom and bond attributes, endpoint-degree features and nodewise random-walk return probabilities at steps~1--20 (RWSE20).
The six structural edge coordinates are signed-log base Forman curvature, $\log(1+|d_i-d_j|)$, and $\log(1+C_k)$ for cycle lengths $k=3,4,5,6$, where $d_i,d_j$ are endpoint degrees and $C_k$ counts simple cycles containing the edge.
The first two coordinates determine the unordered endpoint-degree pair.
We fit structural and RWSE standardization on training graphs and apply it to every split.
The degree control zeros the four standardized cycle coordinates within the same six-coordinate GatedGCN input.
Raw cycle-redundancy inputs are zero throughout, so these four coordinates provide the explicit cycle intervention.

\paragraph{Models and fixed recipe.}
We retain the shared implementation of GatedGCN and RicciMP, with six layers and a two-layer graph head.
RicciMP uses one propagation hop per layer ($K=1$), sum aggregation, learned conductances and curvature profile input to the value, gate and conductance maps.
ZINC uses widths~116/80 for GatedGCN/RicciMP and sum graph readout.
Peptides-func uses widths~90/64 and mean graph readout.
Widths were fixed from parameter counts before training: RicciMP uses the largest width that is a multiple of~16 under the~500,000-parameter cap, and GatedGCN uses the nearest count within~2\%.
Both GatedGCN feature variants have identical architecture and parameter count.
Each dataset uses one fixed recipe across all three models: AdamW, batch size~128, zero weight decay and dropout, gradient clipping at~5, and~500 epochs with a ten-epoch warmup followed by cosine decay.
Learning rates are $.002$ for ZINC and $.001$ for Peptides-func.
All~60 runs complete the~500 epochs.

\paragraph{Evaluation and uncertainty.}
We use the official training/validation/test splits of 10,000/\allowbreak1,000/\allowbreak1,000 ZINC graphs and 10,873/\allowbreak2,331/\allowbreak2,331 Peptides-func graphs.
ZINC training minimizes absolute error and reports MAE in original target units.
Peptides-func training minimizes binary cross-entropy and reports macro average precision (AP) across ten labels on $[0,1]$.
We select the lowest validation MAE or highest validation AP, breaking metric ties with lower validation loss and retaining the earliest remaining tie.
All six cells use seeds~31--40 and matched minibatch-order seeds.
The four prospective contrasts have separate Holm corrections for two-sided paired $t$ and exhaustive sign-flip tests.
Pointwise 95\% paired-bootstrap intervals use 20,000 resamples.
This follow-up was designed after earlier reviews and results, with its recipes fixed before these outcomes.
The original Tables~\ref{tab:h200-main-zinc} and~\ref{tab:h200-main-lrgb} retain their separately validation-selected pipelines.
The original LRGB comparison uses an adapted GraphGym \citep{you2020design} reference GatedGCN, whereas this follow-up uses the shared implementation with LayerNorm.

{\begin{table}[htbp]\centering\footnotesize
\setlength{\tabcolsep}{4pt}
\caption{\textbf{Detailed fixed-recipe molecular results and fit costs.} Mean $\pm$ sample SD over ten seeds. ZINC uses MAE in original units ($\downarrow$), and Peptides-func uses macro AP on $[0,1]$ ($\uparrow$). All models receive native attributes, endpoint degrees and RWSE20. Parameter counts include weights attached to zeroed inputs. Fit time includes cached data preparation, training, validation and selected-checkpoint testing, excluding fresh cycle counting and earlier setup checks. Every row completes 500 epochs in 10/10 runs.}\label{tab:generality-results}\label{tab:generality-training}
\begin{tabular}{lrrrr}\toprule
Model & Parameters & Test metric & Fit minutes & Selected epoch \\ \midrule
\multicolumn{5}{l}{\textit{ZINC}}\\
GatedGCN, degrees & 472,449 & $0.1020 \pm 0.0033$ & $14.08 \pm 5.06$ & $319.0 \pm 55.8$ \\
GatedGCN, cycles & 472,449 & $0.0903 \pm 0.0031$ & $12.49 \pm 0.52$ & $317.3 \pm 35.4$ \\
RicciMP, cycles & 475,059 & $0.0750 \pm 0.0041$ & $21.46 \pm 7.16$ & $312.9 \pm 43.0$ \\
\midrule\multicolumn{5}{l}{\textit{Peptides-func}}\\
GatedGCN, degrees & 384,592 & $0.6412 \pm 0.0084$ & $25.74 \pm 5.72$ & $136.6 \pm 22.0$ \\
GatedGCN, cycles & 384,592 & $0.6427 \pm 0.0080$ & $24.31 \pm 0.99$ & $125.9 \pm 19.2$ \\
RicciMP, cycles & 384,268 & $0.6365 \pm 0.0094$ & $28.00 \pm 1.08$ & $149.6 \pm 41.4$ \\
\bottomrule\end{tabular}
\end{table}

}

\paragraph{Results and interpretation.}
Table~\ref{tab:generality-results} reports predictions, model sizes and fit costs. On ZINC, adding cycles lowers GatedGCN MAE from $.102046$ to $.090282$, an~11.5\% reduction.
With these inputs held fixed, RicciMP reaches $.074955$, a further~17.0\% reduction.
Both improvements occur in all ten paired runs, with Holm-adjusted paired-$t$ $p=6.80\times10^{-5}$ and exact-sign-flip $p=.0078125$.
RicciMP's mean fit time is~1.72 times that of cycle-enabled GatedGCN.
On Peptides-func, mean AP is $.641233/.642745/.636476$ for degree-only GatedGCN, cycle-enabled GatedGCN and RicciMP.
The cycle effect is $+.001512$ AP, with interval $[-.006441,.008896]$.
The architecture effect is $-.006269$ AP, with interval $[-.014311,.001304]$.
Both effects remain unresolved, and RicciMP has the lower mean AP.
Together, these controls reproduce the ZINC feature gain on GatedGCN and identify additional architectural value on that task.
Table~\ref{tab:generality-effects} reports all four effects and tests.

{\begin{table}[htbp]\centering\footnotesize
\setlength{\tabcolsep}{3pt}
\caption{\textbf{Paired fixed-recipe ZINC and Peptides-func contrasts.} All four molecular contrasts across ten paired seeds. Cycle input compares GatedGCN with versus without cycles. Architecture compares RicciMP with cycle-enabled GatedGCN. Differences are first minus second, so negative favors the first model for ZINC MAE and positive favors it for Peptides AP. Effect cells give mean $\pm$ sample SD above the pointwise 95\% paired-bootstrap interval. Each test cell gives raw above Holm-adjusted $p$, with a separate four-contrast correction for each procedure.}\label{tab:generality-effects}\label{tab:generality-tests}
\begin{tabular}{lcrrr}\toprule
Comparison & \shortstack{Difference\\95\% interval} & Wins/ties & \shortstack{$t$ raw $p$\\$t$ Holm $p$} & \shortstack{Flip raw $p$\\Flip Holm $p$} \\ \midrule
\multicolumn{5}{l}{\textit{ZINC}}\\
Cycle input & \shortstack{$-0.0118 \pm 0.0045$\\$[-0.0146,-0.0094]$} & 10/0 & \shortstack{$1.70027\times10^{-5}$\\$6.80106\times10^{-5}$} & \shortstack{0.00195312\\0.0078125} \\
Architecture & \shortstack{$-0.0153 \pm 0.0060$\\$[-0.0188,-0.0117]$} & 10/0 & \shortstack{$2.13811\times10^{-5}$\\$6.80106\times10^{-5}$} & \shortstack{0.00195312\\0.0078125} \\
\midrule\multicolumn{5}{l}{\textit{Peptides-func}}\\
Cycle input & \shortstack{$0.0015 \pm 0.0132$\\$[-0.0064,0.0089]$} & 7/0 & \shortstack{0.725071\\0.725071} & \shortstack{0.71875\\0.71875} \\
Architecture & \shortstack{$-0.0063 \pm 0.0135$\\$[-0.0143,0.0013]$} & 4/0 & \shortstack{0.17489\\0.34978} & \shortstack{0.185547\\0.371094} \\
\bottomrule\end{tabular}
\end{table}

}

\FloatBarrier
\par}

\FloatBarrier

\subsection{Conductance and curvature-profile pathways}
\label{app:h200-order}
\label{app:h200-failures}

To test whether learned weights add value at a given propagation order,
Table~\ref{tab:h200-order} varies order and conductance while fixing width,
depth, input, and optimization. Adaptive conductances are initialized from
the curvature profile and updated across layers. Trainable static conductances learn
their initialization and retain the resulting weights across layers. The unit
control sets these weights to one while retaining curvature-based gates and
cycle-redundancy normalization, thereby changing the conductance pathway
within the same curvature-aware layer.

The static and adaptive arms use the same numerical bounds. Static
log-conductances are clipped initially to $[-4,4]$ and then held fixed.
{Adaptive updates use these same bounds. All 70 bounded-static fits complete
with finite validation and test scores. Appendix~\ref{app:h200-failures}
examines what changes when the static bound is removed.}

The order gains on Pascal and Peptides-func largely persist with unit
conductances, which retain the layer's other curvature-dependent pathways.
All eight paired 95\% Student-$t$ intervals for static versus unit weights
include zero, as do all eight for adaptive versus static weights. None of
the 24 conductance contrasts passes Holm correction at $0.05$. Thus this
study supports the value of extending propagation within the layer, while
leaving the additional value of learned conductances unresolved.

\begin{table}[!htbp]
\centering
\footnotesize
\setlength{\tabcolsep}{4pt}
\renewcommand{\arraystretch}{1.1}
\caption{\textbf{Propagation-order and conductance comparisons at fixed width.} Propagation order and conductance at fixed width 64 and dataset-specific training settings. Mean $\pm$ sample SD over ten seeds for Pascal and Peptides-func and five for Peptides-struct. Static and adaptive conductances both use log bounds $[-4,4]$. Every reported cell is complete. Bold marks the best mean at the same order and dataset, without implying significance. A dash denotes an unrun order.}
\label{tab:h200-order}
\begin{tabular}{rlccc}
\toprule
$K$ & Conductance & Pascal F1 $\uparrow$ & Peptides-func AP $\uparrow$ & Peptides-struct MAE $\downarrow$ \\
\midrule
1 & Unit & $\mathbf{32.09}\,{\scriptstyle\pm}\,0.49$ & $\mathbf{63.62}\,{\scriptstyle\pm}\,0.79$ & $0.25661\,{\scriptstyle\pm}\,0.00271$ \\
1 & Bounded static & $31.62\,{\scriptstyle\pm}\,0.86$ & $63.51\,{\scriptstyle\pm}\,0.59$ & $0.25712\,{\scriptstyle\pm}\,0.00267$ \\
1 & Adaptive & $31.67\,{\scriptstyle\pm}\,0.48$ & $63.57\,{\scriptstyle\pm}\,0.77$ & $\mathbf{0.25522}\,{\scriptstyle\pm}\,0.00279$ \\
\midrule
2 & Unit & --- & $65.68\,{\scriptstyle\pm}\,0.61$ & --- \\
2 & Bounded static & --- & $\mathbf{66.01}\,{\scriptstyle\pm}\,1.22$ & --- \\
2 & Adaptive & --- & $65.90\,{\scriptstyle\pm}\,0.70$ & --- \\
\midrule
3 & Unit & $37.57\,{\scriptstyle\pm}\,0.72$ & $66.06\,{\scriptstyle\pm}\,0.94$ & $0.25430\,{\scriptstyle\pm}\,0.00198$ \\
3 & Bounded static & $37.48\,{\scriptstyle\pm}\,0.79$ & $66.30\,{\scriptstyle\pm}\,0.80$ & $0.25401\,{\scriptstyle\pm}\,0.00221$ \\
3 & Adaptive & $\mathbf{37.74}\,{\scriptstyle\pm}\,0.94$ & $\mathbf{66.63}\,{\scriptstyle\pm}\,0.72$ & $\mathbf{0.25395}\,{\scriptstyle\pm}\,0.00121$ \\
\midrule
8 & Unit & $40.14\,{\scriptstyle\pm}\,0.79$ & --- & --- \\
8 & Bounded static & $40.10\,{\scriptstyle\pm}\,1.24$ & --- & --- \\
8 & Adaptive & $\mathbf{40.26}\,{\scriptstyle\pm}\,1.04$ & --- & --- \\
\bottomrule
\end{tabular}
\end{table}

\FloatBarrier

\textbf{{{Sensitivity to numerical bounds.}}}
{Bounding the static initializer improves numerical reliability on the tested
grid. Without clipping, 16 Peptides-func fits fail,
leaving 9/10, 2/10, and 3/10 successful seeds at $K=1,2,3$. With
log-conductance clipped to $[-4,4]$, all 70 static fits across the eight
dataset/order settings complete with finite selected validation and test
scores. Table~\ref{tab:h200-order} uses only these bounded-static fits,
alongside 140 unit and adaptive controls. We exclude success-conditioned
means from the incomplete unbounded settings. The bound also affects
completed comparisons. On Peptides-struct at $K=1$, the unbounded-static
MAE is $0.25406$, compared with $0.25712$ for bounded static and $0.25661$
for unit conductance. The apparent advantage of unbounded static over unit weights therefore
does not persist with matched bounds. This establishes the importance of
matching numerical conventions in the comparison. Finite completion of the
tested fits does not provide a general stability guarantee.}

\subsubsection{Input and normalization}
\label{app:h200-components}

{Curvature profiles enter both the learned maps and the first-aggregate normalizer,
so Table~\ref{tab:h200-components} varies these pathways independently.
The normalizer uses $\mathrm{cyc}_{3}/2$ and learned positive weights on $\mathrm{cyc}_{r}/(r-1)$ for
$r=4,5,6$. Setting it to ``Off'' zeros the redundancy vector, leaving a unit
denominator. Setting the curvature profile to ``Off'' masks its input coordinates
while retaining native attributes. All arms allocate the same parameter
dimensions, including inactive weights. Masking one pathway still permits
the other to supply structural information. The resulting small, mixed
effects identify no consistent benefit from either pathway across these
tasks, leaving open whether training realizes the theoretical
complementarity.}

\begin{table}[!htbp]
\centering
\footnotesize
\setlength{\tabcolsep}{4pt}
\renewcommand{\arraystretch}{1.1}
\caption{\textbf{Curvature-profile input and cycle-normalization ablations.} Curvature-profile input $\times$ cycle-redundancy normalization at $K=3$. We hold all other settings and parameter dimensions fixed. Mean $\pm$ sample SD, ten seeds (five on Peptides-struct). The best mean per dataset is bold. Off sets the designated curvature profile or redundancy input to zero.}
\label{tab:h200-components}
\begin{tabular}{ccccc}
\toprule
Curvature profile & Normalizer & Pascal F1 $\uparrow$ & Peptides-func AP $\uparrow$ & Peptides-struct MAE $\downarrow$ \\
\midrule
Off & Off & $37.47\,{\scriptstyle\pm}\,0.48$ & $66.04\,{\scriptstyle\pm}\,0.85$ & $\mathbf{0.25326}\,{\scriptstyle\pm}\,0.00240$ \\
On & Off & $\mathbf{37.94}\,{\scriptstyle\pm}\,0.58$ & $66.47\,{\scriptstyle\pm}\,0.75$ & $0.25459\,{\scriptstyle\pm}\,0.00086$ \\
Off & On & $36.96\,{\scriptstyle\pm}\,0.99$ & $66.25\,{\scriptstyle\pm}\,0.97$ & $0.25424\,{\scriptstyle\pm}\,0.00161$ \\
On & On & $37.74\,{\scriptstyle\pm}\,0.94$ & $\mathbf{66.63}\,{\scriptstyle\pm}\,0.72$ & $0.25395\,{\scriptstyle\pm}\,0.00121$ \\
\bottomrule
\end{tabular}
\end{table}

\FloatBarrier
\subsection{Order versus depth and simpler propagation}
\label{app:h200-depth}

Equal reach can be obtained by extending each walk or stacking more
nonlinear layers. Table~\ref{tab:h200-depth} compares $K=3$ with three times
as many $K=1$ layers, holding maximum hop reach equal. The fixed-width
comparison uses width 64. The common-cap comparison instead reduces the
deeper models' widths. Actual parameter counts and compute therefore remain
unequal. The fixed-width and common-cap $K=3$ fits are separate repetitions,
even when the architectures coincide. These comparisons assess the
accuracy and runtime of different allocations of the same maximum reach.

{A simpler propagation baseline tests whether the same curvature profiles and reach
are sufficient to obtain the architecture's performance.
In Table~\ref{tab:h200-polynomial}, each GINE block first performs one
message-passing step, then combines its output with up to $K-1$ unweighted
random-walk steps through learned signed coefficients before the residual
update. The resulting maximum reach is $K$ hops per block. Comparing this
baseline with \model{} changes message and update maps as well as
conductance, so the result measures the architectures' combined effect.}

\begin{table}[!htbp]
\centering
\footnotesize
\setlength{\tabcolsep}{4pt}
\renewcommand{\arraystretch}{1.1}
\caption{\textbf{Propagation order versus nonlinear depth at equal reach.} Propagation order versus three times as many nonlinear layers. Each pair has the same maximum $KL$-hop reach. Fixed-width comparisons use $d=64$, while {common-cap comparisons choose the largest width in multiples of 16
that satisfies the 500k parameter cap.} Actual sizes and runtime differ, so the common cap is not exact parameter or compute matching. {Mean $\pm$ sample SD over ten seeds (five on Peptides-struct).
Bold marks the better mean within each pair.}}
\label{tab:h200-depth}
\begin{tabular}{lrrrrcr}
\toprule
Budget & $K$ & $L$ & $d$ & Parameters & Test score & Min. \\
\midrule
\multicolumn{7}{l}{\textit{PascalVOC-SP: F1 $\uparrow$}} \\
Fixed width & 3 & 10 & 64 & 484,201 & $\mathbf{37.74}\,{\scriptstyle\pm}\,0.94$ & 25.70 \\
Fixed width & 1 & 30 & 64 & 1,422,151 & $37.60\,{\scriptstyle\pm}\,0.69$ & 55.45 \\
\addlinespace[2pt]
500k cap & 3 & 10 & 64 & 484,201 & $\mathbf{37.94}\,{\scriptstyle\pm}\,0.73$ & 25.84 \\
500k cap & 1 & 30 & 32 & 404,583 & $35.47\,{\scriptstyle\pm}\,0.76$ & 48.41 \\
\midrule
\multicolumn{7}{l}{\textit{Peptides-func: AP $\uparrow$}} \\
Fixed width & 3 & 6 & 64 & 373,038 & $\mathbf{66.63}\,{\scriptstyle\pm}\,0.72$ & 10.94 \\
Fixed width & 1 & 18 & 64 & 935,808 & $63.75\,{\scriptstyle\pm}\,1.02$ & 20.61 \\
\addlinespace[2pt]
500k cap & 3 & 6 & 64 & 373,038 & $\mathbf{66.24}\,{\scriptstyle\pm}\,0.59$ & 11.18 \\
500k cap & 1 & 18 & 32 & 284,352 & $61.92\,{\scriptstyle\pm}\,0.72$ & 20.58 \\
\midrule
\multicolumn{7}{l}{\textit{Peptides-struct: MAE $\downarrow$}} \\
Fixed width & 3 & 8 & 64 & 469,723 & $\mathbf{0.25395}\,{\scriptstyle\pm}\,0.00121$ & 12.59 \\
Fixed width & 1 & 24 & 64 & 1,220,083 & $0.25407\,{\scriptstyle\pm}\,0.00129$ & 24.93 \\
\addlinespace[2pt]
500k cap & 3 & 8 & 64 & 469,723 & $\mathbf{0.25414}\,{\scriptstyle\pm}\,0.00160$ & 13.00 \\
500k cap & 1 & 24 & 32 & 364,755 & $0.26135\,{\scriptstyle\pm}\,0.00343$ & 25.43 \\
\bottomrule
\end{tabular}
\end{table}

\begin{table}[!htbp]
\centering
\footnotesize
\setlength{\tabcolsep}{4pt}
\renewcommand{\arraystretch}{1.1}
\caption{\textbf{Unweighted polynomial GINE versus RicciMP.} Curvature-profile GINE with an unweighted propagation polynomial, compared with common-cap $K=3$ \model{}. All rows obey the 500k cap and the fixed dataset recipe. {Mean $\pm$ sample SD over ten seeds (five on Peptides-struct).
The best listed mean per dataset is bold.} The $K=3$ comparison has equal per-layer propagation order.}
\label{tab:h200-polynomial}
\begin{tabular}{lrrrcr}
\toprule
Model & $K$ & $d$ & Parameters & Test score & Min. \\
\midrule
\multicolumn{6}{l}{\textit{PascalVOC-SP: F1 $\uparrow$}} \\
GINE + curvature profile & 1 & 120 & 487,855 & $30.23\,{\scriptstyle\pm}\,0.58$ & 12.15 \\
GINE + curvature profile & 3 & 120 & 487,885 & $37.04\,{\scriptstyle\pm}\,0.83$ & 16.83 \\
\model{} & 3 & 64 & 484,201 & $\mathbf{37.94}\,{\scriptstyle\pm}\,0.73$ & 25.84 \\
\midrule
\multicolumn{6}{l}{\textit{Peptides-func: AP $\uparrow$}} \\
GINE + curvature profile & 1 & 124 & 478,752 & $65.17\,{\scriptstyle\pm}\,0.76$ & 6.03 \\
GINE + curvature profile & 3 & 124 & 478,770 & $\mathbf{67.42}\,{\scriptstyle\pm}\,0.66$ & 7.08 \\
\model{} & 3 & 64 & 373,038 & $66.24\,{\scriptstyle\pm}\,0.59$ & 11.18 \\
\midrule
\multicolumn{6}{l}{\textit{Peptides-struct: MAE $\downarrow$}} \\
GINE + curvature profile & 1 & 112 & 491,299 & $0.25130\,{\scriptstyle\pm}\,0.00093$ & 6.03 \\
GINE + curvature profile & 3 & 112 & 491,323 & $\mathbf{0.24769}\,{\scriptstyle\pm}\,0.00067$ & 7.54 \\
\model{} & 3 & 64 & 469,723 & $0.25414\,{\scriptstyle\pm}\,0.00160$ & 13.00 \\
\bottomrule
\end{tabular}
\end{table}

At equal maximum reach, the longer-walk models have better listed mean
scores and lower measured runtime than the deeper one-hop models under
these recipes. Holding curvature profiles and per-layer reach fixed across
architectures gives a different pattern: \model{} improves on polynomial
GINE on Pascal, while polynomial GINE performs better on both peptide
tasks. These comparisons therefore show that performance depends on how
propagation is allocated across layers and how the architecture processes
the curvature profiles, even when reach is held fixed.

\FloatBarrier

\begin{figure}[t]
\centering
\includegraphics[width=0.8\linewidth]{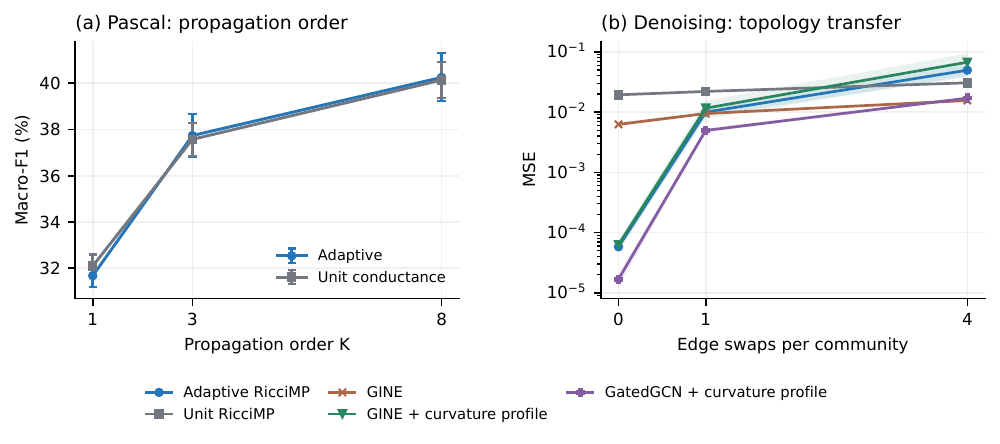}
\caption{{Layer benefits and their boundary. (a)~Pascal propagation-order
comparison: mean $\pm$ sample SD over ten seeds. Unit conductance retains
most of the gain. (b)~Rook-graph denoising at noise level $\sigma=1$: mean
and shaded sample SD over ten seeds on the original and changed graphs.
Parameter counts differ across backbones.}}
\label{fig:h200-layer-evidence}
\end{figure}

\FloatBarrier

\FloatBarrier
\FloatBarrier
\section{Denoising, conductance and topology transfer}
\label{app:denoising}

The following studies first compare architectures on the rook-graph signal
recovery task, then separate relative edge weighting, aggregate scale,
normalization and transfer to independent graph pools. Each comparison
retains its own training cohort and statistical family.

\subsection{Rook-graph architecture comparison and topology perturbations}
\label{app:h200-warmup}

The denoising task tests whether propagation preserves a community signal
while removing fluctuations within each community. On the 32-node
two-community rook graph, the target is a Gaussian amplitude times the
community-sign vector. At noise level $\sigma=1$, we subtract the
within-community means of independent standard Gaussian nuisance. Each
example receives an independent vertex permutation, and models receive
neither IDs nor community labels. Each seed shares its 2,048 training,
256 validation, and 512 test examples across arms. Training uses 200 epochs,
AdamW at $10^{-3}$, zero weight decay, batch size 64, cosine scheduling,
and validation-MSE checkpoint selection.

{The architecture comparison fixes width 32 and limits every model's
propagation of node features to at most two hops.} \model{} uses one $K=2$
layer, while GINE/GatedGCN use two ordinary layers. Parameter counts are
15,475 for each \model{} arm, 8,739 for GINE, 8,835 for curvature-profile
GINE, and 13,313 for curvature-profile GatedGCN. Unit-conductance \model{}
retains curvature-based gates and triangle normalization, so it is not the
curvature-free scalar theorem comparator.

To test sensitivity to topology, test graphs receive one or four
degree-preserving switches within each community, preserving the matching
between communities. We recompute structural inputs but do not retrain the
models. Table~\ref{tab:h200-warmup} gives the values underlying the transfer
plot, separating performance on the training topology from performance
after this perturbation.

\begin{table}[!htbp]
\centering
\footnotesize
\setlength{\tabcolsep}{4pt}
\renewcommand{\arraystretch}{1.1}
\caption{\textbf{Rook-graph denoising under topology perturbations.} Rook-graph denoising at noise level $\sigma=1$: test MSE, mean $\pm$ sample SD over ten seeds. The perturbed test graphs receive one or four degree-preserving switches per community. Bold marks the lowest listed mean in each condition.}
\label{tab:h200-warmup}
\begin{tabular}{lccc}
\toprule
Model & Original graph & One switch & Four switches \\
\midrule
\model{}, unit & $1.93\mathrm{e}{-}2\,{\scriptstyle\pm}\,8.3\mathrm{e}{-}4$ & $2.20\mathrm{e}{-}2\,{\scriptstyle\pm}\,6.8\mathrm{e}{-}4$ & $3.06\mathrm{e}{-}2\,{\scriptstyle\pm}\,9.7\mathrm{e}{-}4$ \\
\model{}, trainable static & $6.59\mathrm{e}{-}5\,{\scriptstyle\pm}\,8.9\mathrm{e}{-}6$ & $9.71\mathrm{e}{-}3\,{\scriptstyle\pm}\,1.6\mathrm{e}{-}3$ & $4.79\mathrm{e}{-}2\,{\scriptstyle\pm}\,1.2\mathrm{e}{-}2$ \\
\model{}, adaptive & $5.83\mathrm{e}{-}5\,{\scriptstyle\pm}\,1.1\mathrm{e}{-}5$ & $9.98\mathrm{e}{-}3\,{\scriptstyle\pm}\,1.4\mathrm{e}{-}3$ & $4.96\mathrm{e}{-}2\,{\scriptstyle\pm}\,1.1\mathrm{e}{-}2$ \\
GINE & $6.26\mathrm{e}{-}3\,{\scriptstyle\pm}\,5.1\mathrm{e}{-}4$ & $9.47\mathrm{e}{-}3\,{\scriptstyle\pm}\,3.9\mathrm{e}{-}4$ & $\mathbf{1.56\mathrm{e}{-}2}\,{\scriptstyle\pm}\,3.8\mathrm{e}{-}4$ \\
GINE + curvature profile & $6.29\mathrm{e}{-}5\,{\scriptstyle\pm}\,1.1\mathrm{e}{-}5$ & $1.16\mathrm{e}{-}2\,{\scriptstyle\pm}\,3.9\mathrm{e}{-}3$ & $6.73\mathrm{e}{-}2\,{\scriptstyle\pm}\,2.7\mathrm{e}{-}2$ \\
GatedGCN + curvature profile & $\mathbf{1.68\mathrm{e}{-}5}\,{\scriptstyle\pm}\,4.2\mathrm{e}{-}6$ & $\mathbf{4.96\mathrm{e}{-}3}\,{\scriptstyle\pm}\,3.7\mathrm{e}{-}4$ & $1.71\mathrm{e}{-}2\,{\scriptstyle\pm}\,7.5\mathrm{e}{-}4$ \\
\bottomrule
\end{tabular}
\end{table}

\textbf{{What the denoising experiment establishes.}} Learned conductances
improve on unit weights when training and testing share the rook topology
up to relabeling, and trainable static weights capture most of this gain.
The task makes the desired operation explicit: because each community's
noise has zero mean, exact community averaging recovers the target.
Curvature-profile backbones attain similarly low or lower error. The
one-layer adaptive model performs one feature-dependent conductance update
before propagation, so it does not test repeated updates across depth.

The topology perturbations show where this learned behavior fails. After
four switches per community, both learned-conductance variants lose to unit
weights in all ten seeds. Learning weights is therefore useful on the
original graph. However, this benefit need not survive changes to its local
structure, and neither bounded conductances nor the scalar filtering
theorem guarantees transfer. {The independent-topology controls in
Appendix~\ref{app:revision-denoise} address a separate within-family
training-and-testing regime.}

\textbf{{What the fitted weights show.}} The learned conductances favor
connections within each community. {At $\sigma=1$, their means are of order
one:} adaptive conductance averages $1.214$ on within-community edges and
$1.027$ on matching edges, while static conductance averages $1.248$ and
$1.065$, respectively. Every seed assigns higher mean conductance to
internal edges, consistent with preserving the target signal. This pattern
alone does not isolate relative routing, because conductance also changes
aggregate scale and the redundancy normalizer changes effective weights.
The original comparison contains no learned scalar-only arm. {To examine
these additional contributions, Appendix~\ref{app:revision-denoise}
introduces scale and normalizer controls.}

\FloatBarrier

\subsection{Scale, topology and normalizer controls}\label{app:revision-denoise}
\paragraph{Training constraints and signal protocol.}
To distinguish relative edge weighting from aggregate scale, we train separate models with constraints on the first incident-message coefficients. Write each positive coefficient as $c_{ijq}n_{ij}$ and define its weighted mean conductance relative to the unit baseline by $s_{iq}=\sum_j c_{ijq}n_{ij}/\sum_j n_{ij}$. The relative-only arm replaces $c_{ijq}$ by $c_{ijq}/s_{iq}$ in that aggregate, fixing its positive incident coefficient mass to the unit-conductance baseline $\sum_j n_{ij}$. The node-scale-only arm instead uses $s_{iq}$ on each incident edge, retaining node scale while removing relative conductance there. The scalar-only arm learns one graph-independent positive multiplier per channel.

These training constraints retain different propagation pathways. Node-scale-only and scalar-only use the unit-conductance higher-hop walk. Relative-only retains the learned conductance-normalized walk. All arms retain the same message and residual-step gates and normalization formula, with gate parameters fitted separately. The comparisons measure performance under each specified constraint.

To assess sensitivity to topology, we evaluate both perturbations of the original graph and independently generated graph pools. The original-topology experiment uses eight arms, seeds 1--10, width 32, one layer, $K=2$, AdamW at initial learning rate $0.001$ with cosine annealing over 200 epochs, no warmup or weight decay, batch size 64 and 2,048/256/512 training/validation/test signals. Test perturbations apply one or four accepted degree-preserving switches per community while preserving the matching and each community's connectivity. The independent-topology experiment repeats the recipe with seeds 11--20 and disjoint pools of 24/6/6 train/validation/test graphs per seed.

The independent graphs preserve the denoising task while changing the topology. Each 32-node graph contains two 16-node degree-six communities joined by a perfect matching, giving total degree seven. All 360 graphs are pairwise nonisomorphic across pools and seeds. With community-sign vector $s$ and amplitude $\eta\sim N(0,1)$, targets are $y=\eta s$. Inputs are $x=y+z$, where independent standard Gaussian noise (scale one) is projected to zero sum within each community. Vertices are freshly permuted, and no node identifiers or community flags are supplied. Curvature profiles use $R=3$ (base Forman and triangles). Their signed-log base Forman and log-triangle transforms are fixed analytically, without fitting to held-out graphs. MSE is reported in original signal units. This protocol tests transfer within the specified graph family.

\begin{table}[!htb]\centering\small
\setlength{\tabcolsep}{4pt}
\caption{\textbf{Denoising under edge-weight constraints and topology changes.} Denoising test MSE, lower is better. Original/switched columns average seeds 1--10. Independent graphs report mean $\pm$ SD over seeds 11--20. Switch counts are per community, and switched results are descriptive without significance tests.}\label{tab:revision-denoise-full}
\begin{tabular}{lrrrr}
\toprule
Arm & Original & 1 switch & 4 switches & Independent graphs \\ \midrule
Unit & 0.019335 & 0.022029 & 0.030606 & $0.019313\pm0.000838$ \\
Global scalar & 0.019297 & 0.021991 & 0.030482 & $0.019316\pm0.000840$ \\
Static & 0.000066 & 0.009818 & 0.048514 & $0.010806\pm0.000482$ \\
Adaptive & 0.000058 & 0.009959 & 0.049502 & $0.009653\pm0.000579$ \\
Static node-scale & 0.019242 & 0.021883 & 0.029997 & $0.019259\pm0.000842$ \\
Adaptive node-scale & 0.001717 & 0.125894 & 0.741580 & $0.018280\pm0.001012$ \\
Static relative & 0.000057 & 0.004675 & 0.016527 & $0.010077\pm0.000551$ \\
Adaptive relative & 0.000049 & 0.004917 & 0.016986 & $0.009034\pm0.000573$ \\
\bottomrule\end{tabular}\end{table}
The scale controls show that global rescaling alone does not reproduce the denoising gains (Table~\ref{tab:revision-denoise-full}). Relative-only controls retain large improvements on the original topology, and adaptive node-scale-only also improves strongly. Thus substantial gains survive fixing the first aggregate's coefficient mass, while node-dependent scaling provides another useful contribution.

The topology controls show that on independent graphs, adaptive improves over static by $0.001153$ MSE (10.67\% of the static mean), with ten wins (Table~\ref{tab:revision-denoise-contrasts}). This establishes an adaptive benefit on unseen graphs within the tested family. Performance remains weaker than on the original topology (which is expected since this is a transfer test), and full static/adaptive models become worse than unit conductance after four switches per community.

\begin{table}[!htb]\centering\small
\setlength{\tabcolsep}{4pt}
\caption{\textbf{Paired conductance contrasts on original and independent denoising graphs.} All eight conductance contrasts, first minus second MSE, on original (seeds 1--10) and independent topologies (11--20). Each study has a separate eight-contrast Holm family.}\label{tab:revision-denoise-contrasts}
\begin{tabular}{lrrrrr}
\toprule
Contrast & Original $\Delta$ & $p_{t,H}$ & Transfer $\Delta$ & $p_{t,H}$ & $p_{s,H}$ \\ \midrule
Scalar -- unit & -0.000037 & 0.114 & 0.000003 & 0.225 & 0.238 \\
Static relative -- unit & -0.019278 & $6.40\!\times\!10^{-13}$ & -0.009236 & $1.07\!\times\!10^{-10}$ & 0.0156 \\
Adaptive relative -- unit & -0.019286 & $6.40\!\times\!10^{-13}$ & -0.010280 & $1.07\!\times\!10^{-10}$ & 0.0156 \\
Static -- scalar & -0.019231 & $6.47\!\times\!10^{-13}$ & -0.008510 & $2.34\!\times\!10^{-10}$ & 0.0156 \\
Adaptive -- scalar & -0.019239 & $6.47\!\times\!10^{-13}$ & -0.009663 & $2.38\!\times\!10^{-10}$ & 0.0156 \\
Adaptive -- static & -0.000008 & 0.114 & -0.001153 & $3.40\!\times\!10^{-7}$ & 0.0156 \\
Static node-scale -- unit & -0.000093 & 0.0801 & -0.000054 & $5.28\!\times\!10^{-4}$ & 0.0156 \\
Adaptive node-scale -- unit & -0.017618 & $2.25\!\times\!10^{-12}$ & -0.001034 & 0.00136 & 0.0156 \\
\bottomrule\end{tabular}\end{table}
\paragraph{Removing the cycle normalizer.}
To test whether the adaptive benefit requires the cycle normalizer, a further 80-fit study uses seeds 21--30 and another 360 disjoint graphs from the same family, with the same 200-epoch recipe and fixed input shapes. ``Sum'' sets the first-aggregate cycle-normalization factor to one while retaining row normalization in the higher-hop conductance walks. ``Off'' zeros the supplied curvature profile and redundancy coordinates, including their use by shared gates, while retaining graph adjacency and noisy node inputs. All arms allocate 15,475 parameters.

Adaptive still improves over static under sum aggregation by $0.000736$ MSE (6.94\%) (Table~\ref{tab:revision-normalizer-full}). The cycle normalizer therefore amplifies the conductance gains (Table~\ref{tab:revision-normalizer-contrasts}). An adaptive improvement nevertheless remains without it in this study. With curvature profiles off, the adaptive-versus-unit improvement is only $0.000044$ MSE (0.27\%) despite statistical significance. These results identify useful roles for supplied curvature profiles and normalization within the combined mechanism. Their interactions do not give an additive causal decomposition of scale, gates and routing.

\begin{table}[!htb]\centering\small
\setlength{\tabcolsep}{4pt}
\caption{\textbf{Denoising with original normalization, sum aggregation and curvature profiles removed.} Denoising test MSE, mean $\pm$ SD over seeds 21--30. Original denotes cycle-dependent first-aggregate normalization.}\label{tab:revision-normalizer-full}
\begin{tabular}{lr}
\toprule
Conductance / normalizer / curvature profiles & Mean $\pm$ SD \\ \midrule
Unit / original / full & $0.019198\pm0.000850$ \\
Static / original / full & $0.010807\pm0.000759$ \\
Adaptive / original / full & $0.009811\pm0.000663$ \\
Unit / sum / full & $0.013885\pm0.000688$ \\
Static / sum / full & $0.010597\pm0.000755$ \\
Adaptive / sum / full & $0.009861\pm0.000968$ \\
Unit / sum / off & $0.016307\pm0.000860$ \\
Adaptive / sum / off & $0.016263\pm0.000859$ \\
\bottomrule\end{tabular}\end{table}

\begin{table}[!htb]\centering\small
\setlength{\tabcolsep}{4pt}
\caption{\textbf{Paired denoising contrasts for normalization and curvature profile inputs.} All eight normalization and curvature profile contrasts, paired over seeds 21--30 in one Holm family. $U,S,A$ denote unit, static and adaptive. Positive normalizer interactions mean smaller conductance gains under sum aggregation.}\label{tab:revision-normalizer-contrasts}
\begin{tabular}{lrrr}
\toprule
Contrast & MSE difference & $p_{t,H}$ & $p_{s,H}$ \\ \midrule
$(S-U)_{\rm sum,full}$ & -0.003288 & $1.15\!\times\!10^{-9}$ & 0.0156 \\
$(A-U)_{\rm sum,full}$ & -0.004024 & $3.70\!\times\!10^{-9}$ & 0.0156 \\
$(A-S)_{\rm sum,full}$ & -0.000736 & $4.26\!\times\!10^{-4}$ & 0.0156 \\
$(A-U)_{\rm sum,full}-(A-U)_{\rm orig,full}$ & 0.005363 & $3.70\!\times\!10^{-9}$ & 0.0156 \\
$(S-U)_{\rm sum,full}-(S-U)_{\rm orig,full}$ & 0.005103 & $2.74\!\times\!10^{-12}$ & 0.0156 \\
$A_{\rm sum,full}-A_{\rm sum,off}$ & -0.006402 & $4.55\!\times\!10^{-11}$ & 0.0156 \\
$(A-U)_{\rm sum,off}$ & -0.000044 & $1.69\!\times\!10^{-4}$ & 0.0156 \\
$(A-U)_{\rm sum,full}-(A-U)_{\rm sum,off}$ & -0.003980 & $3.70\!\times\!10^{-9}$ & 0.0156 \\
\bottomrule\end{tabular}\end{table}
We also checked whether different clipping rules could explain the normalizer comparison. The static implementation leaves log-conductance unclipped. The adaptive update clips to $[-4,4]$. Using the bounded update, an algebraic check of all 50 selected static/adaptive checkpoints places their relevant pre-clipping log-conductances within $[-1.075536,1.470159]$ over every admissible degree-seven triangle-count input and the masked input. Clipping is therefore inactive for the selected checkpoints on this family. This forward-model bound addresses their evaluated behavior.

\FloatBarrier

\FloatBarrier
\FloatBarrier
\section{Long-range propagation on ECHO}
\label{app:echo-propagation}

The ECHO studies compare architectures, conductance choices and training
allowances at fixed structural inputs and maximum propagation reach. We
state the common data and evaluation conventions once, then distinguish
the polynomial-GINE and published-model cohorts. Their training seeds,
model recipes and statistical families remain separate. A depth--range
grid examines how equal maximum reach can yield different representations
and prediction errors.

\subsection{Shared data, structural inputs and evaluation}
\label{app:echo-protocol}
We use ECHO-Synth's official split of 5,760 training, 2,160 validation and
2,160 test graphs, with 183,799 test nodes \citep{miglior2026echo}.
Single-source shortest paths predict distances from a marked source; the
second target, eccentricity, predicts each node's maximum distance to
another node. The shortest-path test distances reach 40. Graphs are
unweighted and have no native edge attributes. Each node retains the
released source-indicator and random-scalar columns for both targets.

The arms with full curvature profiles receive signed-log base Forman curvature and
log-transformed counts of simple cycles of lengths three through six,
computed from adjacency alone. RicciMP's redundancy coordinates use these
same counts. Native-input references and references with curvature profiles removed are identified
explicitly below.

Targets are divided by the training maximum of 40 on every split.
Checkpoint selection minimizes validation minibatch $\log_{10}$ normalized
MSE, averaging batch losses with weights proportional to their node
counts. Test MAE restores original distance units and weights every test
node equally. The cohort-specific optimization, stopping and contrast
families are specified with each comparison.

\subsection{Architecture, conductance and training allowance}
\label{app:echo-architectures}
\subsubsection{Polynomial GINE and the training-allowance control}\label{app:revision-echo}
\paragraph{Capacity-controlled cohort and recipe.}
Both architectures receive the full edge curvature profiles defined in
Appendix~\ref{app:echo-protocol}. All capacity-controlled models use
$L=K=8$, so the source-marker support bound $LK=64$ covers the evaluated
distances. All models use Adam with learning rate $0.001$, no scheduler or
weight decay, batch size 256, at most 1,000 epochs and patience 100.
The reported cells pair training seeds 11--20, with checkpoint selection
and test MAE following the common evaluation convention above.

We hold the supplied curvature profiles fixed and compare architectures at two approximate parameter budgets. Polynomial GINE has hidden width 63/120 and 106,669/380,953 parameters. RicciMP has width 32/64 and 108,089/383,033 parameters. These totals count all stored trainable weights, including conductance weights unused by the unit and static variants. Both ECHO variants clip the log-conductance used for message passing to $[-4,4]$ at each layer. The six unit/static/adaptive contrasts and two architecture comparisons assess the value of adaptation and architecture separately.

\begin{table}[!htb]\centering\small
\setlength{\tabcolsep}{4pt}
\caption{\textbf{ECHO polynomial-GINE comparison across capacities and training allowances.} ECHO SSSP test MAE, mean $\pm$ SD over seeds 11--20 at $L=K=8$. Minutes average training/validation/test time, excluding preprocessing, and describe fit cost rather than controlled inference cost. The 3,000-cap rows are fresh exploratory runs.}\label{tab:revision-echo-full}\label{tab:revision-echo}
\begin{tabular}{llrrr}
\toprule
Budget & Model & Parameters & MAE & Minutes \\ \midrule
Low & Polynomial GINE & 106669 & $0.051130\pm0.004984$ & 11.22 \\
Low & RicciMP unit & 108089 & $0.031048\pm0.019158$ & 13.70 \\
Low & RicciMP static & 108089 & $0.023828\pm0.011593$ & 14.44 \\
Low & RicciMP adaptive & 108089 & $0.022974\pm0.006246$ & 13.29 \\
High & Polynomial GINE & 380953 & $0.039687\pm0.004407$ & 12.65 \\
High & RicciMP unit & 383033 & $0.024894\pm0.011440$ & 11.40 \\
High & RicciMP static & 383033 & $0.019521\pm0.004756$ & 13.32 \\
High & RicciMP adaptive & 383033 & $0.022232\pm0.004674$ & 11.11 \\
Low & Polynomial GINE (3,000 cap) & 106669 & $0.047158\pm0.019168$ & 14.84 \\
High & Polynomial GINE (3,000 cap) & 380953 & $0.038056\pm0.019735$ & 14.36 \\
\bottomrule\end{tabular}\end{table}

\begin{table}[!htb]\centering\small
\setlength{\tabcolsep}{4pt}
\caption{\textbf{Paired ECHO polynomial-GINE and conductance contrasts.} ECHO contrasts, first minus second MAE, paired over seeds 11--20. The eight initial and two exploratory contrasts form separate Holm families. $G,U,S,A$ denote polynomial GINE, unit, static and adaptive RicciMP.}\label{tab:revision-echo-contrasts}
\begin{tabular}{lrrr}
\toprule
Contrast & MAE difference & $p_{t,H}$ & $p_{s,H}$ \\ \midrule
Low: A -- G & -0.028155 & $1.81\!\times\!10^{-5}$ & 0.0156 \\
Low: S -- U & -0.007220 & 1 & 1 \\
Low: A -- S & -0.000854 & 1 & 1 \\
Low: A -- U & -0.008074 & 1 & 1 \\
High: A -- G & -0.017455 & $2.85\!\times\!10^{-4}$ & 0.0156 \\
High: S -- U & -0.005373 & 1 & 1 \\
High: A -- S & 0.002712 & 1 & 1 \\
High: A -- U & -0.002662 & 1 & 1 \\
Low: A -- G (3,000) & -0.024184 & 0.0108 & 0.0156 \\
High: A -- G (3,000) & -0.015823 & 0.026 & 0.0156 \\
\bottomrule\end{tabular}\end{table}
Adaptive RicciMP improves over polynomial GINE in all ten paired runs at each nominal budget with the same curvature profiles and reach (Table~\ref{tab:revision-echo-full}). This identifies additional predictive value for the architecture under the stated protocol. None of the six initial conductance contrasts survives correction (Table~\ref{tab:revision-echo-contrasts}), and static is better than adaptive in nine of ten pairs at the high budget, so these contrasts leave the additional value of adaptation unresolved.

\paragraph{Larger-allowance robustness check.}
To check whether the architecture comparison depends on truncating baseline training, we increased the GINE epoch allowance. All ten low-budget and five high-budget GINE runs reached the 1,000-epoch cap. We therefore ran 20 additional fits with cap 3,000, retaining the random seeds, split, recipe and frozen RicciMP references.

All 20 fits stop by patience before the new cap. Mean epochs are 1,374.7/1,080.0 (ranges 830--2,108/431--1,941). Adaptive wins eight of ten paired comparisons at each budget (Tables~\ref{tab:revision-echo-full}--\ref{tab:revision-echo-contrasts}). The architectural advantage therefore persists under a larger baseline training allowance. This exploratory extension was chosen after inspecting the original experiment and reuses its test split and RicciMP results. The two-test correction applies to the reported paired contrasts. The selected unit, static and adaptive checkpoints from the two-budget comparison also supply the trained-model interventions in Appendix~\ref{app:trained-sensitivity}.

\FloatBarrier
{\subsubsection{Two-target comparison with published-model references}
\label{app:echo-round2-complete}

\paragraph{Fresh cohort and recipe.}
We compare propagation architectures with the full structural inputs held
fixed on both targets, using the data, target scaling and evaluation in
Appendix~\ref{app:echo-protocol}. Every cell contains ten training
seeds~31--40 on the fixed split. The controlled recipe uses Adam with
learning rate $.001$, zero weight decay, batch size~256 and zero dropout.
Training minimizes minibatch $\log_{10}$ normalized MSE. We select the first
strict minimum of the node-weighted validation objective. All runs have a
1,000-epoch cap and stop after 100 epochs without validation improvement,
following the released training code. The ECHO paper describes patience~50
and four seeds, so we explicitly report our code-based stopping rule and
ten-seed uncertainty.

\paragraph{Architectural controls.}
Parameter counts sum all entries in trainable parameter tensors, including unused branches.
The native A-DGN rows rerun the published task-specific configurations \citep{miglior2026echo} as descriptive references: 10,855 parameters and~28 shared steps for shortest paths, and~5,265 parameters and~40 shared steps for eccentricity.
For context, Table~1 of \citet{miglior2026echo} reports A-DGN MAE $1.176\pm.140$ on shortest paths and $4.981\pm.037$ on eccentricity over four runs.
Our ten-seed native-configuration references give $1.453\pm.462$ and $4.823\pm.110$, respectively, using the rounded tabulated hyperparameters and the code-based stopping rule above.
The controlled A-DGN receives the full edge curvature profile and uses width~206 with~64 shared nonlinear steps, retaining each task's published dynamical step size and damping.
Static and adaptive RicciMP use eight independently parameterized width-32 layers, each with eight propagation hops.
Controlled A-DGN has~108,357 parameters and either RicciMP variant has~108,089.
The full-input architecture comparisons fix curvature profiles and maximum reach at~64 hops while allowing nonlinear depth, parameter sharing and computation to differ.
Table~\ref{tab:echo-round2-models} gives counts, costs and stopping summaries.

\paragraph{Results and interpretation.}
Both RicciMP variants improve over controlled A-DGN supplied with curvature profiles in all ten seed pairs on both tasks (Table~\ref{tab:echo-round2-results}, mean $\pm$ sample SD).
Adaptation lowers shortest-path MAE from $.023007$ to $.020250$, with~8/10 wins and Holm-adjusted paired $t$/exact-sign-flip $p=.03716/.04297$.
The earlier 108k cohort gave static/adaptive MAE $.023828/.022974$ with an inconclusive contrast (Appendix~\ref{app:revision-echo}). The new cohort retains its architecture and training recipe, with fresh seeds.
For eccentricity, adaptation raises mean MAE from $3.226951$ to $3.296721$, with~2/10 wins and corrected $p=.51339/.56055$.
Table~\ref{tab:echo-round2-architecture} reports all six effects, pointwise paired-bootstrap intervals and paired tests.
Each testing procedure has its own six-comparison family, using training seed as the replication unit.
Four runs in each RicciMP shortest-path cell reach the epoch cap.
These results support architectural gains on both targets and a task-dependent contribution from adaptation.

\paragraph{GRIT implementation reference.}
We label the further shortest-path reference \emph{GRIT, ECHO reference code} to identify the released benchmark implementation \citep{ma2023grit,miglior2026echo}.\footnote{Pinned benchmark source: \href{https://github.com/Graph-ECHO-Benchmark/ECHO/tree/7ec57167ec7d09ef4707ce8f4f79c139ad0becee}{ECHO repository, commit \texttt{7ec57167}}.}
We chose this descriptive extension after inspecting earlier partial results and froze it before its own outcomes.
It uses native node inputs and attention on existing graph edges, without relative random-walk positional encodings.
We use Table~14's~40 layers, width~128, two heads, learning rate $.00048$, weight decay $.00047$ and attention dropout $.008$ \citep{miglior2026echo}.
Ordinary dropout is absent from Table~14, so we retain the code default of zero.
Splits, target scaling and evaluation follow Appendix~\ref{app:echo-protocol}; batch size, optimizer, checkpoint selection and stopping follow the fresh-cohort recipe above.
Across all ten seeds, this benchmark-code variant attains MAE $.117654\pm.058407$. Table~1 of \citet{miglior2026echo} reports $.121\pm.013$ over four runs.
The model has~7,632,385 parameters, including~2,319,360 in unused edge-feature branches, and takes~40 message-passing steps.
All ten runs stop before the epoch cap.
Its distinct size, depth and recipe provide descriptive context from a published-model implementation.
\par}

{\begin{table}[!ht]\centering\footnotesize
\setlength{\tabcolsep}{3pt}
\caption{\textbf{Two-target ECHO model sizes, reach and fit costs.} Counts include all trainable tensors, including masked or unused branches described in the text. Fit time includes training, validation, checkpointing and test evaluation, excluding cache and model setup. Times and validation-selected epochs are mean $\pm$ sample SD over ten runs. The last column counts runs reaching the 1,000-epoch cap.}\label{tab:echo-round2-models}\label{tab:echo-round2-costs}
\begin{tabular}{lrrrrr}\toprule
Model & Parameters & Hops & Fit minutes & Best epoch & Cap \\ \midrule
\multicolumn{6}{l}{\textit{Single-source shortest paths}}\\
A-DGN, reference config. & 10,855 & 28 & $7.54\pm2.04$ & $471.9\pm127.2$ & 0/10 \\
GRIT, ECHO reference code & 7,632,385 & 40 & $22.35\pm9.13$ & $240.9\pm137.2$ & 0/10 \\
\shortstack[l]{A-DGN, full\\curvature profile} & 108,357 & 64 & $22.66\pm5.89$ & $334.2\pm111.1$ & 0/10 \\
\shortstack[l]{A-DGN, zero\\curvature profile} & 108,357 & 64 & $28.47\pm9.23$ & $448.4\pm178.8$ & 0/10 \\
RicciMP, static & 108,089 & 64 & $25.64\pm8.40$ & $796.7\pm201.8$ & 4/10 \\
RicciMP, adaptive & 108,089 & 64 & $24.86\pm6.92$ & $774.7\pm195.1$ & 4/10 \\
\midrule\multicolumn{6}{l}{\textit{Eccentricity}}\\
A-DGN, reference config. & 5,265 & 40 & $12.83\pm3.39$ & $764.1\pm181.4$ & 3/10 \\
\shortstack[l]{A-DGN, full\\curvature profile} & 108,357 & 64 & $42.60\pm3.20$ & $720.1\pm59.7$ & 0/10 \\
\shortstack[l]{A-DGN, zero\\curvature profile} & 108,357 & 64 & $47.44\pm6.70$ & $828.1\pm138.5$ & 4/10 \\
RicciMP, static & 108,089 & 64 & $9.93\pm4.05$ & $271.2\pm156.0$ & 0/10 \\
RicciMP, adaptive & 108,089 & 64 & $12.11\pm6.91$ & $349.2\pm261.2$ & 0/10 \\
\bottomrule\end{tabular}
\end{table}
\par}

{\begin{table}[!ht]\centering\footnotesize
\setlength{\tabcolsep}{4pt}
\caption{\textbf{Two-target ECHO architecture and adaptation contrasts.} All six planned ECHO architecture contrasts across ten paired seeds. Improvement is reference MAE minus candidate MAE. Each effect cell gives mean $\pm$ sample SD above its pointwise 95\% paired-bootstrap interval. Wins count lower candidate MAE. The final column gives paired-$t$ above exact-sign-flip $p$ values, each Holm-corrected over the six contrasts. Native A-DGN and GRIT are descriptive references.}\label{tab:echo-round2-architecture}\label{tab:echo-round2-architecture-tests}
\begin{tabular}{lcrr}\toprule
Candidate vs reference & \shortstack{Improvement\\95\% interval} & Wins & \shortstack{$t$ Holm $p$\\Flip Holm $p$} \\ \midrule
\multicolumn{4}{l}{\textit{Single-source shortest paths}}\\
Adaptive vs Static & \shortstack{$0.002757\pm0.003041$\\$[0.000891,0.004443]$} & 8/10 & \shortstack{$0.0371609$\\$0.0429688$} \\
\shortstack[l]{Adaptive vs A-DGN\\+ curvature profile} & \shortstack{$1.200025\pm0.466437$\\$[0.970136,1.497879]$} & 10/10 & \shortstack{$7.73831\times10^{-5}$\\$0.0117188$} \\
\shortstack[l]{Static vs A-DGN\\+ curvature profile} & \shortstack{$1.197268\pm0.465472$\\$[0.968172,1.494231]$} & 10/10 & \shortstack{$7.73831\times10^{-5}$\\$0.0117188$} \\
\midrule\multicolumn{4}{l}{\textit{Eccentricity}}\\
Adaptive vs Static & \shortstack{$-0.069770\pm0.324286$\\$[-0.224702,0.143812]$} & 2/10 & \shortstack{$0.513395$\\$0.560547$} \\
\shortstack[l]{Adaptive vs A-DGN\\+ curvature profile} & \shortstack{$1.415311\pm0.269175$\\$[1.263124,1.575798]$} & 10/10 & \shortstack{$2.29908\times10^{-7}$\\$0.0117188$} \\
\shortstack[l]{Static vs A-DGN\\+ curvature profile} & \shortstack{$1.485081\pm0.236836$\\$[1.340034,1.620224]$} & 10/10 & \shortstack{$5.87593\times10^{-8}$\\$0.0117188$} \\
\bottomrule\end{tabular}
\end{table}
\par}

{\paragraph{Curvature-profile input control.}
To test the contribution of the supplied curvature profile within A-DGN, we train twenty further models with all five curvature profile coordinates set to zero before the edge projection on every split.
The mask removes signed-log base Forman curvature and all four log-cycle coordinates together.
The width-206, 64-step architecture, initialization seeds, data-loader seeds and training recipe match the twenty references with full curvature profiles above.
Native node inputs and adjacency remain available, and the learned 206-entry edge-projection bias still contributes a degree-proportional term under summation.
Each model contains 108,357 parameters, including 1,030 masked input weights with zero data gradient.
This control therefore measures the joint contribution of the five explicit coordinates within the same parameterization.

We froze this extension before inspecting the production results of the cohort with full curvature profiles, while earlier benchmark results were already known.
Neither declared curvature-profile input contrast is resolved after correction (Table~\ref{tab:echo-round2-feature-control}).
Two-sided paired $t$ tests and exact sign-flip tests each use a separate two-comparison Holm correction.
The sign-flip test enumerates all 1,024 assignments, and pointwise 95\% bootstrap intervals use 20,000 paired resamples with random seed~20261114.
The six architecture contrasts above retain their original correction families.
Four eccentricity fits with zeroed curvature profiles reach the 1,000-epoch cap, compared with none of their references with full curvature profiles, so this feature comparison concerns the stated training allowance.

{\begin{table}[!ht]\centering\small
\setlength{\tabcolsep}{4pt}
\caption{\textbf{Two-target ECHO curvature-profile input contrasts in A-DGN.} Both declared A-DGN curvature-profile input contrasts across ten paired training seeds. Improvement is MAE with zeroed curvature profiles minus MAE with full curvature profiles. Positive values favor full curvature profiles. Intervals are pointwise paired-bootstrap 95\% intervals. Wins count lower MAE with full curvature profiles. Each testing procedure has its own two-comparison Holm family.}\label{tab:echo-round2-feature-control}
\begin{tabular}{llllll}\toprule
Task & Improvement & 95\% interval & Wins & $t$ Holm $p$ & Sign-flip Holm $p$ \\ \midrule
SSSP & $0.183793$ & $[-0.380477,0.757181]$ & 7/10 & $1.0$ & $1.0$ \\
Eccentricity & $-0.005837$ & $[-0.072825,0.067952]$ & 4/10 & $1.0$ & $1.0$ \\
\bottomrule\end{tabular}
\end{table}
\par}

\par}
\FloatBarrier

\FloatBarrier

\paragraph{What the architecture comparisons establish.}
The polynomial-GINE and A-DGN comparisons support architectural gains at
fixed supplied information and maximum reach. The additional contribution
of adaptation depends on the comparison: it is unresolved in the initial
two-budget cohort, resolved on shortest paths in the fresh two-target
cohort, and unresolved on eccentricity, where static weights have the lower
mean. These conclusions retain the separate seeds, recipes and correction
families specified above.

\subsection{Depth, propagation range and representation diagnostics}\label{app:echo-depth-range}
To distinguish longer walks from additional nonlinear layers, the depth/range grid crosses $L\in\{4,8\}$, $K\in\{1,4,8\}$ and unit/adaptive conductance, with seeds 1--3, common hidden width 64 and the same 1,000-epoch/patience-100 ECHO recipe. Its 36 fits assess depth/order tradeoffs. Parameter counts are not matched across depths. Increasing $K$ extends support through sparse walk operations. Increasing $L$ adds nonlinear transformations and parameters. At support 32, the adaptive/unit ordering reverses between $(L,K)=(4,8)$ and $(8,4)$ (Table~\ref{tab:revision-lk-grid}). Thus equal $LK$ supplies equal maximum reach but need not give equal compute or generalization.

\begin{table}[!htb]\centering\small
\setlength{\tabcolsep}{4pt}
\caption{\textbf{ECHO shortest-path depth--range grid with unit and adaptive conductance.} ECHO SSSP depth/order grid, test MAE mean $\pm$ SD over seeds 1--3. Seconds U/A average per-run median training/validation epoch times for unit/adaptive. This exploratory grid is descriptive, without hypothesis tests.}\label{tab:revision-lk-grid}
\begin{tabular}{lrrrrr}
\toprule
$L$ & $K$ & $LK$ & Unit MAE & Adaptive MAE & Seconds U/A \\ \midrule
4 & 1 & 4 & $4.375203\pm0.025296$ & $4.353309\pm0.004457$ & 0.443/0.470 \\
4 & 4 & 16 & $0.974812\pm0.029226$ & $0.966752\pm0.025666$ & 0.521/0.541 \\
4 & 8 & 32 & $0.125609\pm0.017535$ & $0.078807\pm0.012825$ & 0.597/0.653 \\
8 & 1 & 8 & $2.858868\pm0.005673$ & $2.851817\pm0.034270$ & 0.662/0.709 \\
8 & 4 & 32 & $0.106036\pm0.024106$ & $0.121189\pm0.028700$ & 0.803/0.865 \\
8 & 8 & 64 & $0.025544\pm0.007992$ & $0.018398\pm0.002001$ & 0.942/1.064 \\
\bottomrule\end{tabular}\end{table}
\paragraph{Representation and source-response diagnostics.}
To check whether the grid's prediction behavior coincides with representation collapse, we evaluated all 36 checkpoints on the same 24 test graphs, four per graph family, selected independently of prediction errors. Let $H\in\mathbb R^{n\times d}$ be the output-LayerNorm node representation before the prediction head, and let $H_c=H-\mathbf1\overline H$ be its centered form. Centered variance is $\|H_c\|_F^2/(nd)$. Effective rank \citep{roy2007effective} is $\exp(-\sum_j p_j\log p_j)$ with $p_j=\sigma_j(H_c)/\sum_k\sigma_k(H_c)$. Its weights use the singular values directly, without squaring them. We compute each quantity per graph, equally average the 24 graphs, then average the three seeds.

Across the 12 model/configuration cells, mean final-representation effective rank ranges from 12.33 to 18.46 and centered variance from 0.215 to 0.378. These measurements show retained variation across nodes on this subset. We therefore observe no global representation collapse here. Local or task-specific over-smoothing remains possible, so these diagnostics do not provide a general prevention guarantee.

To probe how source information travels, we measure source-relocation and source-gradient responses at the source, a midpoint and a farthest node. Relocation moves the marker to a farthest node, recomputes target distances, and uses minimum distance to the old and new sources. Gradients differentiate predictions in original units with respect to the original continuous source-marker coordinate and use distance to that source. Both probes return exact zero response where tested outside $LK$ support, as locality predicts. There are no out-of-support probes for $L=K=8$.

\FloatBarrier

\FloatBarrier
{\section{Propagation sensitivity of trained models}
\label{app:trained-sensitivity}

Trained predictions depend on how conductance is distributed across edges, even when positive incoming coefficient mass is held fixed. We establish this dependence on the standard denoising task and ECHO shortest paths by intervening on validation-selected checkpoints while keeping their parameters and supplied features fixed. The study includes all 150 selected checkpoints from three completed experiments: 60 normalizer-control denoisers, 30 independent-topology denoisers, and 60 ECHO models. Each model setting has ten training seeds. These interventions connect the filtering mechanism to the behavior of fitted networks.

\subsection{Interventions that separate edge allocation and scale}

We vary conductances along a continuous path from the fitted model to a specified control. At each layer, we first record the conductances, message gates and residual-step gates produced by the original forward pass. During the intervention, hidden states and message values change, while these recorded quantities remain fixed except for the conductances being varied. This isolates the selected propagation pathway. At the unmodified endpoint, replay reproduces the native prediction within absolute and relative tolerances of $2\times10^{-6}$.

The first-aggregate intervention removes variation in conductance across incoming edges while preserving their positive coefficient mass. For one layer and channel, write the original conductance on edge $j\to i$ as $c_{ij}>0$ and its fixed normalization factor as $n_{ij}>0$. Define the baseline mass $b_i=\sum_j n_{ij}$, the fitted mass $m_i=\sum_j c_{ij}n_{ij}$, and the mean conductance $s_i=m_i/b_i$. With removal strength $t\in[0,1]$, use
\[
 c_{ij}(t)=(1-t)c_{ij}+t s_i.
\]
Then $\sum_j c_{ij}(t)n_{ij}=m_i$ at every intervention strength. At $t=1$, all incoming conductances equal $s_i$. The fixed factors $n_{ij}$ remain present, so the resulting coefficients are proportional to the original normalizer. With sum aggregation, $n_{ij}=1$ and these coefficients are uniform. This distinction lets the sum-aggregation experiment isolate relative conductance without a structural normalizer. Because $s_i$ depends on the receiver, the intervention can break edge symmetry. It serves as a diagnostic perturbation of message coefficients.

We apply this replacement at every layer and retain the original normalized walk for subsequent polynomial steps. A second intervention instead flattens the walk conductances to their unweighted incoming mean, leaving the first aggregate unchanged. Their joint version changes both pathways. To examine scale, a fourth intervention replaces the first-aggregate conductance by $c_{ij}[(1-t)+t/s_i]$, preserving its relative proportions while moving its mass toward the unit-conductance baseline. A fifth replaces both sets of conductances by $c_{ij}^{1-t}$. We evaluate all five interventions at $t=0,\frac14,\frac12,\frac34,1$. The common $t=0$ endpoint is evaluated once.

These controls hold different parts of the computation fixed. The coefficient mass is measured before multiplication by signed message values and gates. It therefore differs from the norm of the resulting message sum. Recorded gates also remain fixed when hidden states change. The resulting sensitivity describes how the fitted network uses each propagation pathway under that fixed gate schedule. The separately trained comparisons in Appendix~\ref{app:revision-denoise} address how prediction changes when each mechanism is available throughout training.

\subsection{Evaluation protocol}

The denoising analysis uses the checkpoints and preprocessing of Appendix~\ref{app:revision-denoise}. The normalizer experiment contributes unit, static and adaptive models under both the original redundancy normalizer and sum aggregation, using seeds 21--30. The earlier independent-topology experiment contributes the same three conductance choices with seeds 11--20. All checkpoints first reproduce their original full-test MSE within $10^{-6}$. We then evaluate the interventions on a new, deterministic diagnostic bank.

This bank tests four graph sizes, four noise levels and two rewiring conditions. Each graph has two connected degree-six communities joined by a perfect matching, giving total degree seven. For each seed and size $N\in\{32,64,128,256\}$, we draw four independent graph topologies and four signals per topology. The target is a Gaussian amplitude times the community-sign vector. Input noise is Gaussian, projected to zero mean within each community, with scale $\sigma\in\{0,\frac12,1,2\}$. The rewired condition applies four accepted degree-preserving switches within each community. Signal draws and vertex permutations are shared across interventions. All models were trained on 32-node graphs, so larger sizes evaluate transfer without retraining.

The ECHO analysis uses the 60 selected shortest-path checkpoints from Appendix~\ref{app:revision-echo}: unit, static and adaptive models at both parameter budgets, with seeds 11--20. We evaluate all 2,160 official test graphs. Global MAE weights each node equally and uses original distance units. We also retain results for each of the six graph families. The native endpoint reproduces the saved benchmark metrics before intervention results enter the analysis.

Every reported difference pairs an intervention with the native prediction of the same checkpoint on the same inputs. We average topology and signal repeats within each training seed, then report means and sample standard deviations across ten seeds.

\subsection{Results}

Firstly, relative conductance contributes to the predictions of both static and adaptive models (Table~\ref{tab:trained-sensitivity}). On the 32-node diagnostic bank at $\sigma=1$ without rewiring, full removal from the first aggregate increases MSE in all ten seeds for each static and adaptive normalizer setting. With sum aggregation, adaptive MSE rises from $0.009631$ to $0.030875$, a paired increase of $0.021244\pm0.008991$. Static MSE rises by $0.012762\pm0.004071$. Because incoming coefficient mass and the higher-hop walk remain fixed, these changes identify a contribution from the distribution of first-aggregate conductance across edges.

Secondly, the same intervention worsens global ECHO MAE in all ten seeds for static and adaptive models at both budgets. Adaptive increases are $0.030628\pm0.011778$ and $0.018278\pm0.014688$ at approximately 108k and 383k parameters. Static increases are $0.001443\pm0.000618$ and $0.000490\pm0.000245$. Adaptive error also increases in every seed within each graph family. Static models have individual family-level exceptions, although every family mean increases. Thus both trained variants use relative conductance, with greater sensitivity in the adaptive models. Their relative predictive performance remains the question addressed by the original between-model comparisons.

{\begin{table}[htbp]\centering\small
\setlength{\tabcolsep}{5pt}
\caption{\textbf{Fixed-mass conductance-removal interventions.} Full removal of first-aggregate conductance variation at fixed positive coefficient mass. Native error is a mean over ten seeds. Change is the paired mean $\pm$ sample SD, with the number of seeds whose error increases. Denoising uses the new 32-node diagnostic bank at $\sigma=1$ without rewiring. ECHO uses the complete official test split.}\label{tab:trained-sensitivity}
\begin{tabular}{llrrr}\toprule
Setting & Conductance & Native error & Paired increase & Seeds worse \\ \midrule
Denoising, original normalizer & Static & 0.010743 & $0.085240\pm0.018618$ & 10/10 \\
Denoising, original normalizer & Adaptive & 0.009614 & $0.141461\pm0.042295$ & 10/10 \\
Denoising, sum & Static & 0.010455 & $0.012762\pm0.004071$ & 10/10 \\
Denoising, sum & Adaptive & 0.009631 & $0.021244\pm0.008991$ & 10/10 \\
ECHO, 108k & Static & 0.023828 & $0.001443\pm0.000618$ & 10/10 \\
ECHO, 108k & Adaptive & 0.022974 & $0.030628\pm0.011778$ & 10/10 \\
ECHO, 383k & Static & 0.019521 & $0.000490\pm0.000245$ & 10/10 \\
ECHO, 383k & Adaptive & 0.022232 & $0.018278\pm0.014688$ & 10/10 \\
\bottomrule\end{tabular}
\end{table}
\par}

Finally, we test on larger graph and higher noise for transferability. At $\sigma=2$, removing conductance variation from both the first aggregate and the walk improves mean adaptive sum-aggregation MSE in all eight size-by-rewiring conditions. Removing it only from the first aggregate improves the mean in 6 of the full 32 size-by-noise-by-rewiring conditions. On 256-node graphs at $\sigma=1$ without rewiring, native sum-aggregation MSE is $0.061401$, $0.059350$ and $0.047509$ for adaptive, static and unit conductance. Hence the trained weight pattern helps on the standard task but can impair transfer as graph size or noise changes. This dependence is visible in Figure~\ref{fig:sensitivity-stress}.

\begin{figure}[!htb]\centering
\includegraphics[width=.92\linewidth]{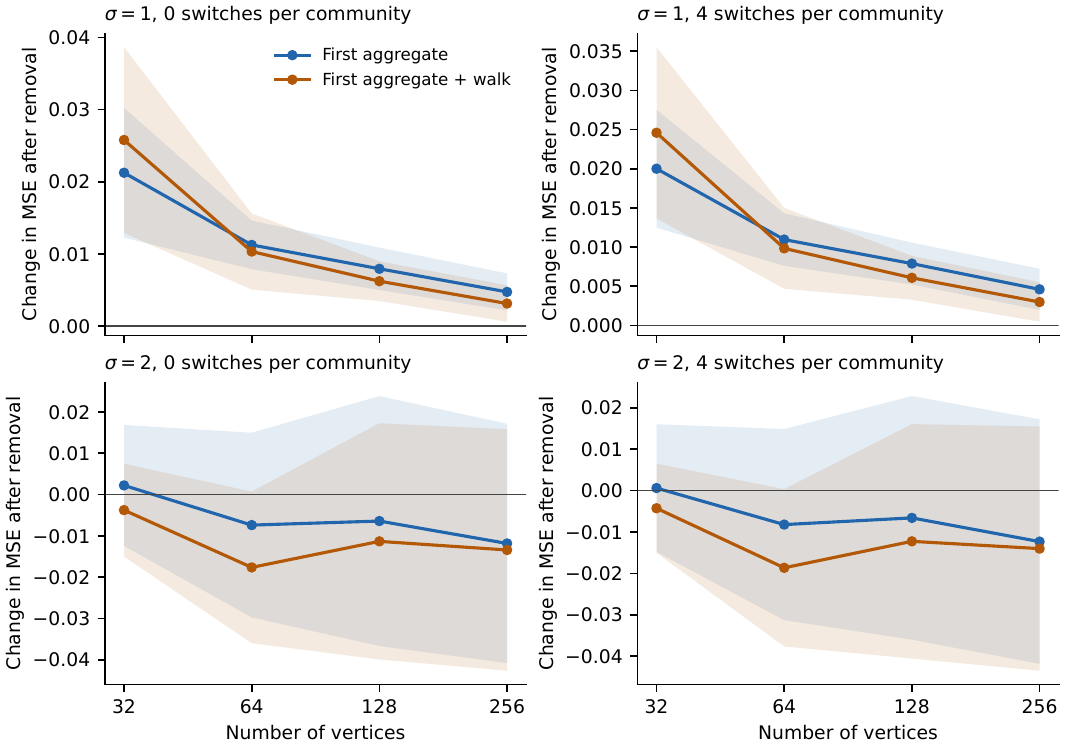}
\caption{Transfer sensitivity of adaptive sum-aggregation denoisers trained on 32-node graphs. Full conductance-variation removal affects the first aggregate alone or both that aggregate and the higher-hop walk. Positive values indicate that removal worsens MSE, while negative values indicate improvement. Curves and shading show means and sample SD across ten training seeds. All four sizes and both rewiring conditions are shown at noise scales one and two. The complete grid also includes noise scales zero and one-half.}
\label{fig:sensitivity-stress}
\end{figure}

The interventions therefore identify a concrete propagation effect in fitted models and show how its usefulness depends on the evaluation distribution. Together with the separately trained feature and conductance controls, they distinguish useful structural input, learned use of edge weights, and predictive gains from a particular propagation rule.

{\subsection{Local filtering in the complete trained network}
\label{app:trained-jacobian}

\paragraph{Evaluation inputs.}
The conductance interventions above isolate a propagation pathway. To measure how the complete trained network handles signal and noise, we next differentiate its native input--output map, including the response of every gate and conductance update. This analysis uses all checkpoints trained with full curvature profiles from the normalizer experiment. It evaluates two graph inputs per seed at each of $N=32,64,128,256$, with noise scale one and no rewiring, giving 480 graph evaluations. These inputs come from the same deterministic bank as the preceding stress tests.

\paragraph{Signal and noise measures.}
The local filtering measures use the signal and noise subspaces of the denoising task. Let $f:\mathbb R^N\to\mathbb R^N$ map noisy scalar node inputs to predictions, and let $J=Df(x)$ be its Jacobian at the evaluated input $x$. Write $s\in\{-1,1\}^N$ for the balanced community-sign vector and $\mathbf 1$ for the constant vector. Noise with zero mean within each community lies in the subspace
\[
 U=\{z\in\mathbb R^N:\mathbf 1^\top z=s^\top z=0\},
 \qquad
 \Pi_U=I-\frac{\mathbf 1\mathbf 1^\top}{N}-\frac{ss^\top}{N},
\]
where $\Pi_U$ is its orthogonal projection. Define the local signal gain $g_s$, worst-case noise gain $g_U$, and their ratio $r$ by
\[
 g_s=\frac{\|Js\|_2}{\|s\|_2},\qquad
 g_U=\|J\Pi_U\|_2,\qquad
 r=\frac{g_U}{g_s}.
\]
The norm defining $g_U$ retains the full output, including noise that leaks into the signal or constant direction. We also measure the cosine between $Js$ and $s$ to check that a near-unit signal gain retains the signal's direction. These quantities apply the theoretical signal--noise distinction to the complete fitted network on independently generated degree-seven graphs.

\paragraph{Results at the training size.}
On new 32-node graphs, the trained models approximately preserve the community signal while attenuating within-community noise. Mean signal gains range from $1.000$ to $1.015$, with mean directional cosines from $0.988$ to $0.997$. Under the original normalizer, unit, static and adaptive conductances have mean noise gains $0.407$, $0.307$ and $0.286$. Under sum aggregation, they have gains $0.349$, $0.305$ and $0.293$. Adaptive conductance has lower noise gain than static conductance in all ten seeds under both normalizers. Table~\ref{tab:native-jacobian} gives the descriptive variation across training runs.

{\begin{table}[htbp]\centering\small
\setlength{\tabcolsep}{5pt}
\caption{\textbf{Native input--output Jacobian filtering on new graphs.} Local filtering of trained denoisers on new 32-node graphs. Each entry is a mean $\pm$ sample SD across ten training seeds, after averaging two graph inputs within each seed. The noise gain is the full-output operator norm restricted to within-community zero-mean input noise. Signal gain measures response magnitude along the community signal. The ratio is averaged after computing it separately for each graph.}\label{tab:native-jacobian}
\begin{tabular}{llrrr}\toprule
Normalizer & Conductance & Signal gain & Noise gain & Noise / signal \\ \midrule
Original & Unit & $1.015\pm0.046$ & $0.407\pm0.101$ & $0.402\pm0.091$ \\
Original & Static & $1.001\pm0.022$ & $0.307\pm0.055$ & $0.307\pm0.050$ \\
Original & Adaptive & $1.000\pm0.025$ & $0.286\pm0.046$ & $0.287\pm0.041$ \\
Sum & Unit & $1.010\pm0.032$ & $0.349\pm0.082$ & $0.346\pm0.078$ \\
Sum & Static & $1.002\pm0.023$ & $0.305\pm0.061$ & $0.305\pm0.057$ \\
Sum & Adaptive & $1.000\pm0.023$ & $0.293\pm0.056$ & $0.293\pm0.051$ \\
\bottomrule\end{tabular}
\end{table}
\par}

\paragraph{Transfer to larger graphs.}
The size sweep separates signal retention from transfer of the noise-filtering advantage. Across all sizes and model settings, mean signal gain remains between $0.986$ and $1.042$. However, mean noise gain grows with graph size. At $N=256$, the noise-to-signal ratios for unit, static and adaptive conductances are $0.718$, $0.748$ and $0.748$ under the original normalizer, and $0.710$, $0.743$ and $0.750$ under sum aggregation. Figure~\ref{fig:native-jacobian} shows the complete size sweep.

\begin{figure}[!htb]\centering
\includegraphics[width=.94\linewidth]{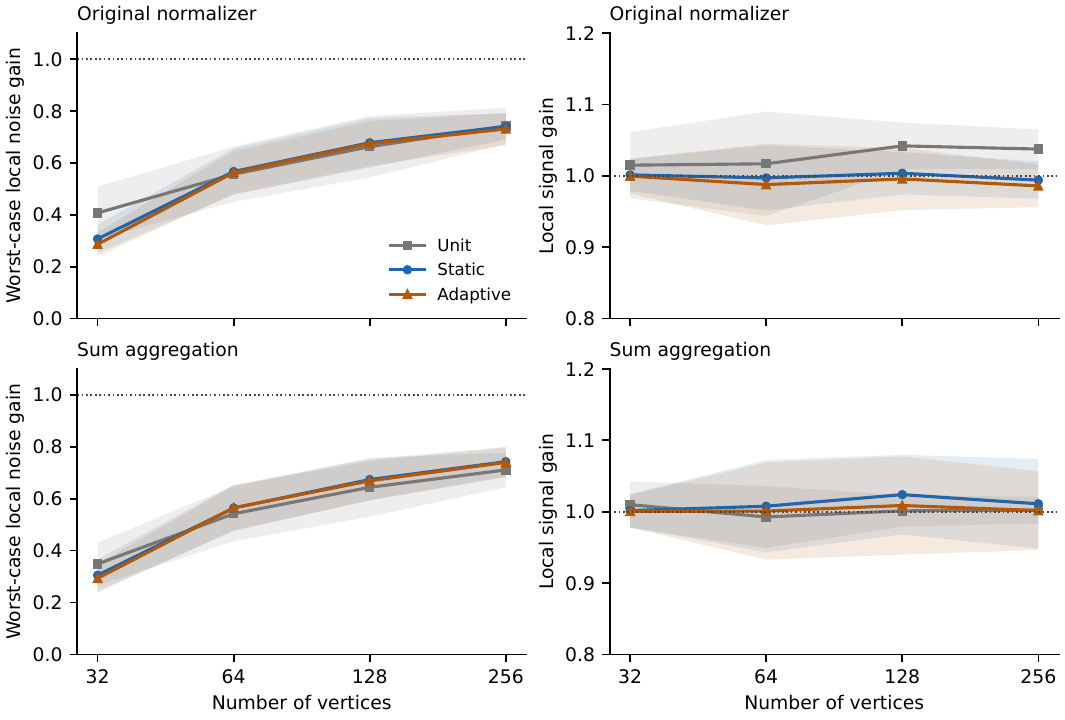}
\caption{Local filtering of the complete trained network, including conductance and gate derivatives. Curves show mean gains and shaded sample SD across ten training seeds. Each seed averages two graph inputs per size. The dotted line marks unit gain. All models were trained on 32-node graphs. Signal gain remains near one as graph size increases, while the noise-filtering advantage of learned conductance is concentrated at the training size.}
\label{fig:native-jacobian}
\end{figure}

\par}

{\subsection{Structural changes in the size-transfer tests}
\label{app:structural-transfer}

The size sweep changes both the information supplied by triangles and the spectrum of the ordinary walk. Here we perform post-hoc analyses. To quantify these changes, we reconstruct all 320 graph conditions used by the normalizer study: ten seeds, four sizes, four topologies per size, and either zero or four switches per community.
\paragraph{Triangle counts and edge distinctions.}
Triangle counts distinguish fewer internal edges as these fixed-degree graphs grow (Table~\ref{tab:structural-transfer}). Every vertex has degree seven, so base Forman curvature is always $-10$. Every crossing edge belongs to the perfect matching and has zero triangles. Consequently, an internal edge has a different $R=3$ curvature profile from a crossing edge exactly when its triangle count is positive. Without rewiring, the proportion of internal edges meeting this condition falls from $90.47\%$ at 32 vertices to $15.85\%$ at 256 vertices. The mean internal triangle count falls from $1.587$ to $0.167$. Thus the explicit curvature profile provides less direct separation of the two edge classes in the larger graphs.

\paragraph{Spectrum of the unweighted walk.}
The ordinary walk also changes how it separates signal from noise. Let $P_1=A/7$ be the unweighted walk and retain the community-sign vector $s$ and within-community noise subspace $U$ from Appendix~\ref{app:trained-jacobian}. Because each vertex has six neighbors in its own community and one across the matching, $P_1s=(5/7)s$ at every size. However, the largest eigenvalue of $P_1$ on $U$ rises from $0.505$ to $0.678$ on average. Its gap below the signal eigenvalue therefore shrinks from $0.209$ to $0.036$. The largest absolute noise eigenvalue also grows, from $0.603$ to $0.686$. We report the signed gap separately because the largest absolute value often comes from a negative eigenvalue.

{\begin{table}[htbp]\centering\small
\setlength{\tabcolsep}{4pt}
\caption{\textbf{Graph-only description of denoising size-transfer conditions.} Entries are means $\pm$ sample SD across ten seeds, with four topologies averaged within each seed. Switches are applied per community. Triangle coverage is the percentage of internal edges with a positive triangle count, and internal triangles gives the mean count per internal edge. The walk noise norm is $\|P_1|_U\|_2$. The signal gap is $5/7-\lambda_{\max}(P_1|_U)$. All crossing edges have zero triangles and every graph has degree seven.}\label{tab:structural-transfer}
\begin{tabular}{rrrrrr}\toprule
Vertices & Switches & Triangle coverage (\%) & Internal triangles & Walk noise norm & Signal gap \\ \midrule
32 & 0 & $90.47\pm1.49$ & $1.587\pm0.054$ & $0.603\pm0.011$ & $0.209\pm0.017$ \\
32 & 4 & $90.16\pm2.14$ & $1.552\pm0.060$ & $0.601\pm0.016$ & $0.214\pm0.017$ \\
64 & 0 & $56.46\pm2.11$ & $0.720\pm0.025$ & $0.657\pm0.009$ & $0.102\pm0.009$ \\
64 & 4 & $56.04\pm2.54$ & $0.716\pm0.037$ & $0.660\pm0.007$ & $0.101\pm0.008$ \\
128 & 0 & $29.90\pm1.77$ & $0.332\pm0.021$ & $0.677\pm0.006$ & $0.060\pm0.007$ \\
128 & 4 & $30.01\pm1.88$ & $0.336\pm0.023$ & $0.678\pm0.005$ & $0.059\pm0.007$ \\
256 & 0 & $15.85\pm0.99$ & $0.167\pm0.011$ & $0.686\pm0.002$ & $0.036\pm0.005$ \\
256 & 4 & $15.85\pm0.93$ & $0.167\pm0.011$ & $0.686\pm0.004$ & $0.037\pm0.004$ \\
\bottomrule\end{tabular}
\end{table}
\par}

In short, these two structural shifts accompany the observed transfer results. In the fixed-degree construction of Appendix~\ref{app:filter-fixed-degree}, triangle counts continue to distinguish internal and matching edges at every size, and the same filter controls all additional spectral modes. The empirical size sweep keeps degree seven and measures transfer as both curvature profile separation and the walk's signal--noise separation weaken. Thus graph size alone leaves out two properties relevant to filtering: how well the supplied curvature profiles distinguish edges and how the chosen walk separates signal from noise.
\par}

\par}

\FloatBarrier
\FloatBarrier
\clearpage
\section{Software and computational resources}
\label{app:experimental-setup}

\subsection{Software environment and licenses}
The software and hardware declarations in this appendix identify the environments in which
the reported fits and timings were obtained. The recorded H200 training
environment used PyTorch
2.5.1+cu124 (CUDA 12.4), PyTorch Geometric 2.7.0, NumPy 2.2.6,
SciPy 1.15.3, and pandas 2.3.3. The ZINC and LRGB fits in Appendix~\ref{app:h200}
use FP32 arithmetic. Graph construction and synthetic generation
use NetworkX \citep{hagberg2008networkx} and explicit graph-construction utilities in the supplied code.
The original learned pipelines use AdamW \citep{loshchilov2019adamw}. {The additional ECHO studies use Adam \citep{kingma2015adam} (Appendix~\ref{app:revision-echo}).}
Appendix~\ref{app:exp-common} lists additional dependencies, and the preceding
protocols specify initialization seeds, optimization settings, and model-specific
conventions.

Table~\ref{tab:software-licenses} lists the licenses of the main libraries.

\begin{table}[htbp]
\centering

\caption{\textbf{Licenses of the principal software dependencies.} Library names link to the license files.}
\label{tab:software-licenses}
\begin{tabular}{ll}
\toprule
Software & License \\
\midrule
\href{https://github.com/pytorch/pytorch/blob/v2.5.1/LICENSE}{PyTorch} & BSD-3-Clause \\
\href{https://github.com/pyg-team/pytorch_geometric/blob/2.7.0/LICENSE}{PyTorch Geometric} & MIT \\
\href{https://github.com/networkx/networkx/blob/main/LICENSE.txt}{NetworkX} & BSD-3-Clause \\
\href{https://github.com/numpy/numpy/blob/v2.2.6/LICENSE.txt}{NumPy} & BSD-3-Clause \\
\href{https://github.com/scipy/scipy/blob/v1.15.3/LICENSE.txt}{SciPy} & BSD-3-Clause \\
\href{https://github.com/pandas-dev/pandas/blob/v2.3.3/LICENSE}{pandas} & BSD-3-Clause \\
\bottomrule
\end{tabular}
\end{table}
\FloatBarrier
\subsection{Hardware and timing conventions}\label{app:hardware}
Training and preprocessing timings use different resource conventions.
Table~\ref{tab:hardware-specs} describes the H200 training host. Each fit
uses one GPU. The listed CPU and RAM describe host capacity, so they should not be
interpreted as per-fit allocations. Fresh
preprocessing timings use an Intel Xeon Platinum 8480CL CPU with
SciPy 1.15.2 and four threads; the measurement protocol is specified in
Appendix~\ref{app:h200-runtime}. These
conventions distinguish the resources used by a fit from the full host
configuration.

\begin{table}[htbp]
\centering

\caption{\textbf{H200 training-host hardware and total host capacity.}}
\label{tab:hardware-specs}
\begin{tabular}{ll}
\toprule
Component & Specification \\
\midrule
Architecture & x86\_64 \\
OS & Rocky Linux 8.10 (Green Obsidian) \\
CPU & AMD EPYC 9374F 32-Core Processor ($\times 2$) \\
GPU & NVIDIA H200 \\
GPU memory & 143771 MiB (approximately 140.4 GiB) \\
Host RAM & 1.5 TiB \\
\bottomrule
\end{tabular}
\end{table}
\FloatBarrier

\end{document}